%% file: main.tex
\documentclass[10pt, logo, copyright]{nvidiatechreport}

\usepackage[utf8]{inputenc}
\usepackage[T1]{fontenc}
\usepackage{amsfonts,amsmath,amssymb}
\usepackage{nicefrac}
\usepackage{microtype}
\usepackage[dvipsnames]{xcolor}
\usepackage{graphicx}
\usepackage[numbers,sort&compress]{natbib}
\usepackage{xspace}
\usepackage{booktabs}
\usepackage{array}
\usepackage{enumitem}
\usepackage{tikz}
\usepackage{adjustbox}
\usepackage{wrapfig}
\usepackage{placeins}
\usepackage{fontawesome5}
\newcommand{\frozenicon}{{\color{cyan!60!black}\faSnowflake}}
\newcommand{\trainicon}{{\color{orange!90!red}\faFire}}
\usetikzlibrary{positioning,arrows.meta,calc}
\input{math_commands.tex}

\usepackage{hyperref}
\usepackage{url}
\usepackage[normalem]{ulem}

\setlist{nosep, leftmargin=1.2em}
\newcommand{\METHOD}{SoloSpec\xspace}
\newcommand{\BL}{B}
\hypersetup{allcolors=black}

\title{\METHOD: Turning Any LLM into Its Own Diffusion Drafter}

\author{NVIDIA {\normalfont\footnotesize (see \hyperref[sec:contributors]{Contributors})}}
\correspondingauthor{}

\definecolor{nvgreen}{HTML}{76B900}
\newmdenv[backgroundcolor=nvgreen!7, linecolor=nvgreen, linewidth=2.2pt, topline=false, bottomline=false,
  rightline=false, innerleftmargin=7pt, innerrightmargin=7pt, innertopmargin=3pt, innerbottommargin=3pt,
  skipabove=4pt, skipbelow=2pt]{takeaway}
\makeatletter
\renewcommand{\abscontent}{%
  \begin{mdframed}[backgroundcolor=nvgreen!7, linecolor=nvgreen, linewidth=2.2pt, topline=false, bottomline=false,
    rightline=false, leftline=true, innerleftmargin=11pt, innerrightmargin=11pt, innertopmargin=8pt,
    innerbottommargin=8pt, skipabove=0pt, skipbelow=0pt]%
  \absfont\noindent{\bfseries\color{nvgreen!60!black}Abstract:}\enspace\theabstract
  \end{mdframed}%
  \@ifundefined{@keywords}{}{\vskip1em \noindent \keywordsfont Keywords: \@keywords}}
\makeatother

\begin{abstract}
We show that a frozen autoregressive (AR) model can serve as its own speculative drafter. \METHOD trains only a LoRA on the attention layers: with it on, the model drafts a block bidirectionally in one forward pass; with it off, the same weights verify the block causally, preserving the output distribution. It needs no separate draft model, no extra KV cache (reuses from verifier), and adds up to 19$\times$ fewer parameters than released external drafters.
\METHOD introduces (1) a prediction carry that seeds each draft with the verifier's distributions on rejected tokens, (2) a new training objective that maximizes the expected accepted length, (3) LiteTree, a learned head that re-scores draft candidates for tree verification, (4) lossy drafting (lower precision, fewer experts, sparse attention) under exact verification, and (5) a one-pass variant that verifies one block while drafting the next in a single forward pass.
Across seven dense, MoE, hybrid, looped, and diffusion-trained targets and three GPUs, it accepts 1.3--2.3$\times$ as many tokens per verification as the fastest released drafter and, at batch size one, is up to 3.7$\times$ as fast as AR and 1.5$\times$ as fast as DFlash.

\end{abstract}

\begin{document}
\maketitle

\begin{center}
{\small\sffamily\bfseries
  \setlength{\fboxsep}{4pt}%
  \fcolorbox{nvgreen!55}{nvgreen!5}{%
    \enspace
    \href{https://huggingface.co/collections/nvidia/solospec}{%
      \raisebox{-0.25em}{\includegraphics[height=1.3em]{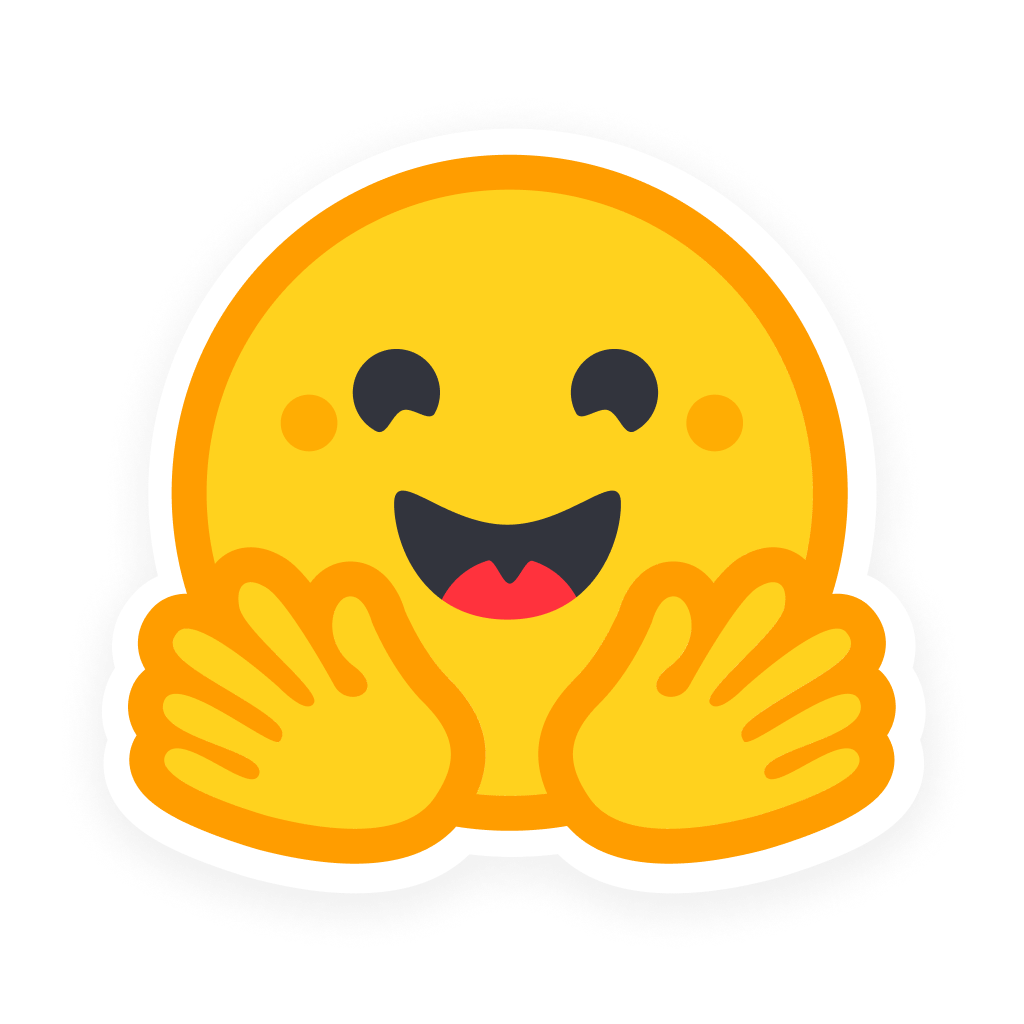}}%
      \enspace Hugging Face collection}%
    \qquad
    \href{https://nvlabs.github.io/SoloSpec/}{%
      \textcolor{nvgreen!60!black}{\faGlobe}\enspace Project page}%
    \enspace
  }%
}\par\nobreak\smallskip
\input{Figure/teaser.tex}
\vspace{-0.2em}
\captionof{figure}{Overview of \METHOD. \emph{Left:} the two-pass schedule. The frozen LLM drafts a block with the LoRA on and a bidirectional attention mask, then verifies it causally with the LoRA off. \emph{Middle:} the one-pass schedule (Sec.~\ref{sec:onepass}). One forward pass verifies the proposal $V$ causally with the LoRA off and re-drafts it in the rows $D$ with the LoRA on for the next iteration. \emph{Right:} drafter parameters, accepted length, and speedup over AR (RTX PRO~6000, T=1, mixed entropy data, ISL up to 191K, SGLang). 
}
\label{fig:teaser}
\end{center}
\vspace{-0.8em}

\section{Introduction}
\label{sec:intro}

At small batch sizes, autoregressive (AR) decoding is memory-bandwidth bound. Generating each token requires reading the active model weights and key--value (KV) cache, so a forward pass over $\BL$ positions is cheaper than $\BL$ sequential decode steps~\cite{leviathan2023fast,liu2025tidar}. Speculative decoding exploits this difference by verifying a drafter's proposals in a single forward pass~\cite{leviathan2023fast,chen2023accelerating}. Common drafters include multi-token prediction (MTP) heads~\cite{gloeckle2024better,deepseekai2024deepseekv3technicalreport}, Medusa~\cite{cai2024medusa}, EAGLE~\cite{li2024eagle,li2024eagle2,li2025eagle}, DFlash~\cite{chen2026dflash}, and DSpark~\cite{cheng2026dspark}. These auxiliary modules add weights and kernels to the serving stack, often require a separate KV cache, and can have limited acceptance on long prompts (Sec.~\ref{sec:results}). Using the target itself as the drafter can avoid the cost of serving a separate drafting model and KV cache.

Diffusion language models can serve as their own drafters by predicting several tokens in parallel~\cite{fu2026nld,nie2025large,ye2025dream,arriola2025block}. The challenge is to commit multiple tokens per pass without the quality loss that can result from directly sampling a block from the factorized distribution. In \emph{self-speculation}, the same model addresses this by verifying its parallel proposals left to right. TiDAR~\cite{liu2025tidar} performs diffusion drafting and causal verification in a single forward pass. Nemotron-Labs-Diffusion (NLD)~\cite{fu2026nld} jointly pretrains a model for both modes and identifies self-speculation as an effective use of this parallelism with current samplers. It is also the first to show that adding a LoRA to the drafting pathway increases the number of tokens accepted per verification; \METHOD builds on this finding and removes the need for diffusion pretraining.

\METHOD lets a pretrained AR model draft for itself by training only LoRA adapters~\cite{hu2022lora} on its frozen weights: on the attention projections and, in hybrid models, the recurrent-layer projections. With the adapters on, the model drafts a block in one pass with bidirectional attention inside the block, and is trained to reproduce the frozen model's causal predictions. With the adapters off, the same model verifies the block causally, so the output distribution is unchanged. Both passes share the base weights, the prefix KV cache, and any recurrent state.

Other self-speculative drafters reuse the target's weights by skipping layers~\cite{zhang2023draft,elhoushi2024layerskip,liu2024kangaroo} or by evaluating a gated multi-token LoRA within the verifier's forward pass~\cite{samragh2025your}. Two closely related approaches learn drafting pathways on frozen AR models. Orthrus~\cite{nguyen2026orthrus}, concurrent with NLD, learns separate query, key, and value projections and shares the target's KV cache. Uno~\cite{sahoo2026uno}, concurrent with our work, uses a gated LoRA on every weight matrix to draft a block from uniform noise in one forward pass, then verifies with the unmodified model. \METHOD merges its adapters into copies of the adapted projections and uses the verifier's distributions to seed subsequent drafts when available (Sec.~\ref{sec:carry}, Table~\ref{tab:features}). Related work on auxiliary drafters has explored carrying verifier hidden states across blocks~\cite{zhang2026dflow} and verifying alternative continuations with a draft tree~\cite{ringel2026block}.

Our contributions are as follows:
\begin{itemize}
    \item \textbf{\METHOD}: lossless LoRA self-speculation for off-the-shelf AR models, with no second model, extra KV cache, or recurrent state; the adapter has 92M to 402M parameters as served.
    \item \textbf{Carry and trees}: carrying the verifier's distributions across blocks raises accepted length by 2 to 4\%, and verifying a tree of draft candidates raises it by 3 to 17\%.
    \item \textbf{LiteTree}: we introduce LiteTree, a learned 2-gram tree head (3.5M to 8.7M parameters) with a hedge; it re-ranks draft candidates by their parent token, raising decoding speed by 2 to 11\% across five targets and by 5 to 12\% on agentic prompts at 128K.
    \item \textbf{Lossy drafting}: since only verification must be exact, the draft pass can use lower-precision weights (+5 to 12\% speed), block-shared expert routing (+13 to 17\%), and sparse attention (+8 to 35\% at 128K).
    \item \textbf{One-pass variant}: with an adapter trained for it, verifying one block while drafting the next in the same forward pass is up to 43\% faster than two passes (Secs.~\ref{sec:onepass} and~\ref{sec:results}).
    \item \textbf{Expected-length loss}: optimizing the expected accepted length directly raises it by 3\% over the TV loss.
    \item \textbf{Training recipe}: adapting all attention and recurrent-layer projections, not only the output projections, adds 2 to 12\% accepted length, and training at rank 512 then compressing by SVD beats training at the deployed rank.
    \item \textbf{Evaluation}: seven dense, MoE, hybrid, looped, and diffusion-trained targets of up to 35B parameters on three GPUs with full general, long-context, agentic, and reasoning sets, each method in its fastest exact configuration, and a comparison with the concurrent self-drafters Clover and Uno (1.29$\times$ and 1.32$\times$ faster, respectively). 
\end{itemize}

\section{Preliminaries}
\label{sec:prelim}

\noindent\textbf{Forward pass and KV cache.}
Let $F_\theta$ denote a decoder-only transformer with attention mask $M$. Given a prefix with cached keys and values $\mathcal{C}_{\le n}$, a forward pass over $m$ query positions returns the logits $z_{n+1:n+m} = F_\theta(x_{n+1:n+m} \mid \mathcal{C}_{\le n}; M)$ and extends the cache. At batch size one its time $t(m)$ is dominated by reading $\theta$ and $\mathcal{C}$, so $t(m) \approx t(1)$ up to a device-dependent width; $c(m) = t(m)/t(1)$ is the step cost in AR steps.

\noindent\textbf{Speculative decoding.}
For each query position $j \in \{ n+1, \ldots, n+\BL\}$, a drafter proposes tokens $\hat{x}_{j}$ with distributions $q_j$ over the vocabulary, and the target scores them in one causal pass, yielding $p_j$. Position $j$ is accepted with probability $\min(1, p_j(\hat{x}_{j})/q_j(\hat{x}_{j}))$; at the first rejection a token is resampled from the residual $\max(0, p_j - q_j)$, and a fully accepted block earns a bonus token, so the output is distributed exactly as under the target~\cite{leviathan2023fast,chen2023accelerating}. The acceptance probability is $\alpha_j = \sum_v \min(p_j(v), q_j(v)) = 1 - \mathrm{TV}(p_j, q_j)$. For a deterministic proposal ($q_j$ one-hot at $\hat{x}_{j}$) the rule accepts with probability $p_j(\hat{x}_{j})$: the verifier samples from $p_j$ and accepts if the sample equals the proposal, which we call sample-and-match. We report the accepted length (AL, tokens committed per verifier call) and the measured speedup over AR decoding, for which $\mathrm{AL}/c$, with $c$ the cost of a block in AR steps, serves as the cost model.

\noindent\textbf{Block diffusion and self-speculation.}
Block diffusion~\cite{arriola2025block,wu2025fast2,fu2025efficient} splits a sequence into blocks of length $\BL$, corrupts the current block at noise level $t \sim \mathcal{U}[0,1]$, and trains the model to denoise it bidirectionally given the clean prefix.
Attention is bidirectional within each block and causal across blocks, allowing the prefix KV cache to be reused. Linear self-speculation~\cite{fu2026nld} proposes a single chain of tokens: it appends $\BL$ mask tokens to the prefix, predicts their values in one bidirectional draft pass, and verifies the proposals in one causal pass. Each iteration commits between one and $\BL{+}1$ tokens, including a resampled or bonus token. NLD learns its bidirectional drafting mode through joint AR and diffusion pretraining; \METHOD learns it through a LoRA on a frozen model, without requiring diffusion pretraining.

\noindent\textbf{LoRA.}
LoRA~\cite{hu2022lora} reparameterizes a linear layer as $W + \tfrac{\alpha}{r} B A$ with $A \in \mathbb{R}^{r \times d_{\text{in}}}$, $B \in \mathbb{R}^{d_{\text{out}} \times r}$, and trains only $A$ and $B$. For serving, the adapter is either applied at runtime or merged into a second copy $W + \tfrac{\alpha}{r} BA$ selected per pass; with the adapter disabled the verify pass reads the unmodified base weights, so the committed tokens follow the target distribution exactly.

\section{Method}
\label{sec:method}

\METHOD uses a LoRA adapter to draft with the target model, then turns the adapter off to verify the draft (Sec.~\ref{sec:onemodel}). We improve acceptance by carrying verifier predictions into the next drafting block (Sec.~\ref{sec:carry}) and verifying a tree of candidates ranked by LiteTree (Sec.~\ref{sec:head}). We train the drafter to directly maximize the expected accepted length (Sec.~\ref{sec:training}), and propose a lossy draft pass with exact verification for further speedup (Sec.~\ref{sec:lossy}) and a one-pass schedule that verifies one block while drafting the next (Sec.~\ref{sec:onepass}).

\subsection{One model for drafting and verification}
\label{sec:onemodel}
\begin{figure}[t]
\centering
\begin{adjustbox}{max width=\linewidth}\input{Figure/method_tikz.tex}\end{adjustbox}
\caption{\METHOD: only a LoRA on the attention (and SSM) projections of the frozen target (\frozenicon) and the LiteTree head (Sec.~\ref{sec:head}) are trained (\trainicon). Both run only in the draft pass, which reads the block bidirectionally; the verify pass reads it causally. Both passes share all weights and the KV cache.}
\label{fig:method}
\end{figure}
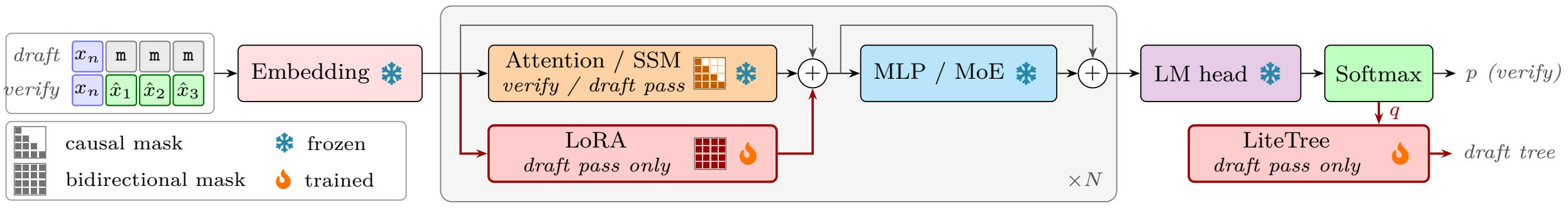
\METHOD freezes the pretrained weights $\theta$ and trains a LoRA adapter $\phi$ on selected attention and recurrent-layer projections. On Gemma-4, we adapt $W_q, W_k, W_v,$ and $W_o$. On the hybrid targets, we adapt $W_o$ and the gated-delta-net (GDN) output projection on Qwen3.8; all four attention projections and all GDN projections on Qwen3.6; and all four attention projections and the Mamba input and output projections on Nemotron-3.5. Experts, routers, MLPs, embeddings, and the LM head remain unchanged. App.~\ref{app:config} lists the adapter configurations, and Fig.~\ref{fig:method} illustrates their placement. Given the committed prefix cache $\mathcal{C}_{<n}$ and the pending token $x_n$---the previous block's bonus token---the draft and verification passes are:
\begin{align}
\text{draft:}\quad & q_{1:\BL} = \mathrm{softmax}\, F_{\theta+\phi}\big(x_n, \tilde{x}_{1:\BL-1} \,\big|\, \mathcal{C}_{<n};\, M_{\text{bidir}}\big), \nonumber\\
\text{verify:}\quad & p_{1:\BL} = \mathrm{softmax}\, F_{\theta}\big(x_n, \hat{x}_{1:\BL-1} \,\big|\, \mathcal{C}_{<n};\, M_{\text{causal}}\big),
\label{eq:passes}
\end{align}
where the draft inputs $\tilde{x}$ are mask tokens or the carry of Sec.~\ref{sec:carry}, $\hat{x}_j = \arg\max_v q_j(v)$ is the proposal, and $M_{\text{bidir}}$ is causal over the prefix and fully bidirectional inside the $\BL$-token block. From here on, a block of $\BL$ positions holds the pending token and $\BL{-}1$ draft positions. Both passes share the same prefix KV cache. The draft pass writes its block's keys and values into cache slots that the verification pass subsequently overwrites, requiring no separate draft cache. On hybrid targets, it also leaves the committed recurrent state unchanged. Most external drafters maintain their own KV cache, whose memory footprint grows with context length (Table~\ref{tab:features}, App.~\ref{app:compare}). Adapting only the output projections is sufficient to produce a working drafter. Adapting all attention and recurrent-layer projections increases accepted length by a further 2--12\% at the same LoRA rank, with the largest gains at lower ranks (Sec.~\ref{sec:train_abl}).

\subsection{Tree verification}
\label{sec:tree}
Rather than proposing only the top-1 token at each position, we construct a tree of $N$ nodes by best-first expansion over the per-position top-$K$ candidates. Depending on the target, we use $N\in[8,32]$ nodes, with $K\in[4,9]$ candidates per position without LiteTree and $K\in[8,20]$ with it (Sec.~\ref{sec:head}, App.~\ref{app:config}). A single verification pass scores the tree using an ancestry mask: each node attends only to the committed prefix and its ancestors. We then traverse the tree, in parallel, and select an accepted path by matching verifier-sampled tokens to the tree's proposed children. At each node, we sample from the verifier's distribution $p$. If the sampled token matches a child, we commit it and descend to that child; otherwise, we commit it as the bonus token and end the iteration. Every committed token is thus sampled from the target distribution, regardless of how the tree was constructed.

Sampling children from $q$ and using a multi-draft rejection rule~\cite{miao2024specinfer} instead reduced accepted length by 1--12\% on Qwen3.8-27B. Tree verification allows alternative candidates to be accepted when the top-1 proposal does not match the verifier's sample. At a fixed block size, it increases accepted length by 3\% with 8 nodes and 17\% with 32 nodes, with little additional cost while verification remains bandwidth-bound (Sec.~\ref{sec:infer_abl}).

\subsubsection{LiteTree}
\label{sec:head}
A single draft pass yields one marginal distribution per position, so every node at depth $j$ in the tree of Sec.~\ref{sec:tree} has the same children with the same scores. These scores ignore the parent token, on which the verifier's next sample depends under sample-and-match. On logged Qwen3.8-27B and Gemma-4-31B trees, an oracle that re-ranks the drafter's own top-20 candidates given their parent increases the accepted length by 9--14\% at the same number of nodes.

LiteTree recovers part of this gain with a tree head and a hedge. The head $g_\psi$ (2.5--8.7M parameters, alongside the adapter) is a learned 2-gram model. At position $j$, it scores each top-20 candidate $c$ of $q_j$ given the parent's rank $s$ among the candidates at position $j{-}1$, from the two draft distributions, the drafter's final hidden state $h_j$, and the target's input embeddings $E$. The best-first tree grows on the sum of these scores along each path:
\begin{equation}
S_j(c \mid s) = \log \mathrm{softmax}_c\, g_\psi\big(q_j, q_{j-1}, h_j, E[x_s], E[c]\big), \qquad \sigma(u) = \sigma(\mathrm{pa}(u)) + S_{d(u)}\big(x_u \mid s_{\mathrm{pa}(u)}\big).
\label{eq:head}
\end{equation}
The head adjusts the drafter's log-probabilities through a learned temperature, a parent-conditioned MLP bias, and a bilinear interaction between parent and candidate embeddings. At initialization, it preserves the drafter's ranking. Training uses trees logged while serving \METHOD on the adapter's training corpora, excluding benchmark prompts. At each served node, cross-entropy matches the verifier's distribution, weighted by the probability that sample-and-match reaches that node. App.~\ref{app:head_form} provides an example (Fig.~\ref{fig:head}), the scoring function (Eq.~\ref{eq:head_full}), the training loss (Eq.~\ref{eq:headloss}), and how the Qwen3.8 one-pass head differs.

The \emph{hedge} further guides tree construction using the verifier's sampling noise. The verifier samples via $\arg\max_v[\log p(v)+G_v]$, where the Gumbel noise is keyed by request seed, position, and token. Because the drafter can compute the same noise, it can prioritize candidates favored by the verifier's upcoming sample. On the drafter's nucleus, the hedge replaces the head's distribution $\pi=\exp S$ with $(1-w)\pi+w\,\mathrm{softmax}(\log\pi+G)$, using $w=0.5$. Both the head and hedge change only the proposals, preserving exact verification.

\subsection{Prediction carry: information flow between blocks}
\label{sec:carry}
Drafters such as MTP heads and DFlash discard the proposed tokens after the first rejection, leading to wasted compute. \METHOD reuses information from this rejected suffix by initializing the next draft with the verifier's \emph{soft} predictions. We shift these distributions by the number of committed tokens $a$ to align them with the next block (Fig.~\ref{fig:teaser}, left; Fig.~\ref{fig:loop}). The draft inputs of Eq.~\ref{eq:passes} become:
\begin{equation}
\tilde{x}_j = \begin{cases} \sum_{v} \pi_{a+j}(v)\, E[v], & 1 \le j < \BL - a,\\ \texttt{m}, & \text{otherwise}, \end{cases} \qquad \pi_{a+j} = \text{top-}k\big(p_{a+j}\big),
\label{eq:carry}
\end{equation}
where $E$ is the embedding matrix and $\pi_{a+j}$ retains and renormalizes the top-$k$ probabilities from the previous verifier pass at position $a+j$ where we use $k\in[8,10]$. Carrying the verifier's predictions increases accepted length by 2--4\%; carrying the drafter's predictions yields roughly half that gain (Sec.~\ref{sec:train_abl}).

\subsection{Training objective}
\label{sec:training}
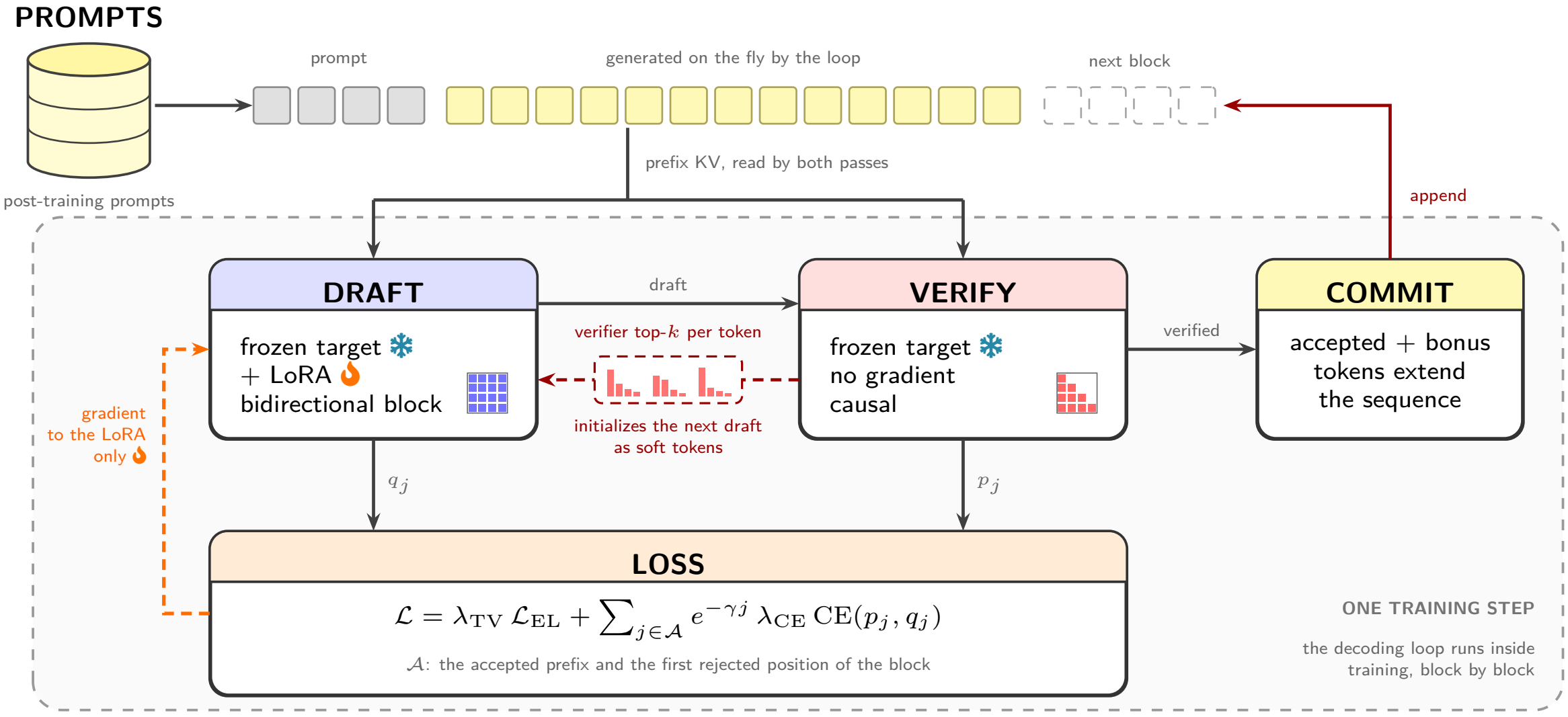
\begin{figure}[t]
\centering
\begin{adjustbox}{max width=\linewidth}\input{Figure/training_tikz.tex}\end{adjustbox}
\vspace{-0.4em}
\caption{Online training. Each step runs the inference loop: the drafter (LoRA on) drafts a block initialized with the verifier's top-$k$ of the previous block, the frozen target verifies it, and the accepted tokens are appended. The loss (Eqs.~\ref{eq:loss} and~\ref{eq:el}) matches $q_j$ to $p_j$, and only the LoRA is trained.}
\label{fig:train}
\vspace{-0.6em}
\end{figure}
The Qwen and Gemma-4 adapters are trained online (Fig.~\ref{fig:train}): the trainer runs the draft--verify loop of inference on post-training prompts, so every supervised position sees a context that the decoding loop produces.
With $p_j$ and $q_j$ the verifier's and the drafter's distributions over the vocabulary $\mathcal{V}$ at block position $j$ (both at temperature~1), the loss is
\begin{equation}
\mathcal{L}(\phi) = \sum_{j \in \mathcal{A}} e^{-\gamma j} \Big[ \lambda_{\mathrm{TV}}\, \mathrm{TV}(p_j, q_j) + \lambda_{\mathrm{CE}}\, \mathrm{CE}(p_j, q_j) \Big],
\label{eq:loss}
\end{equation}
where the active set $\mathcal{A}$ holds the accepted prefix and the first rejected position, $\mathrm{TV}(p_j, q_j) = \tfrac{1}{2}\lVert p_j - q_j \rVert_1$, $\mathrm{CE}(p_j, q_j) = -\log q_j(\arg\max\nolimits_v p_j(v))$, and no gradient flows through $p_j$. Under rejection sampling the acceptance probability is $1 - \mathrm{TV}(p_j, q_j)$ (Sec.~\ref{sec:prelim}), so minimizing TV raises the acceptance probability of every position~\cite{samarin2026lk}. We use $\lambda_{\mathrm{TV}}{=}2.7$ and $\lambda_{\mathrm{CE}}{=}0.3$; dropping either term reduces the accepted length by 4--6\% (Sec.~\ref{sec:train_abl}). The optional decay $\gamma \in \{0, 0.043\}$, set per adapter, weights earlier positions more, since a later token can be accepted only if all preceding ones are.

Unlike block diffusion training, the drafter denoises a fully masked block (except for the carried distributions) rather than a randomly corrupted one, learns from the frozen model's distributions $p_j$ rather than from data tokens, and supervises only $\mathcal{A}$. The expected number of accepted tokens in a block is $\sum_j \prod_{k \le j} \big(1-\mathrm{TV}(p_k,q_k)\big)$, and our expected-length (EL) loss replaces the TV term to maximize it directly:
\begin{equation}
\mathcal{L}_{\mathrm{EL}}(\phi) = 1 - \frac{1}{|\mathcal{A}|} \sum_{j \in \mathcal{A}} \prod_{k \in \mathcal{A},\, k \le j} \big(1 - \mathrm{TV}(p_k, q_k)\big).
\label{eq:el}
\end{equation}
Its gradient weights each position by the probability of reaching it and by the expected length that follows, so positions that are rarely reached matter little. The EL loss takes the weight $\lambda_{\mathrm{TV}}$, the decay applies to the CE term only, and at rank 512 it increases the accepted length by 3\% (Sec.~\ref{sec:train_abl}). App.~\ref{app:train_detail} gives the training data and hyperparameters.

\subsection{Lossy drafting, exact verification}
\label{sec:lossy}
\begin{figure}[t]
\centering
\includegraphics[width=\linewidth]{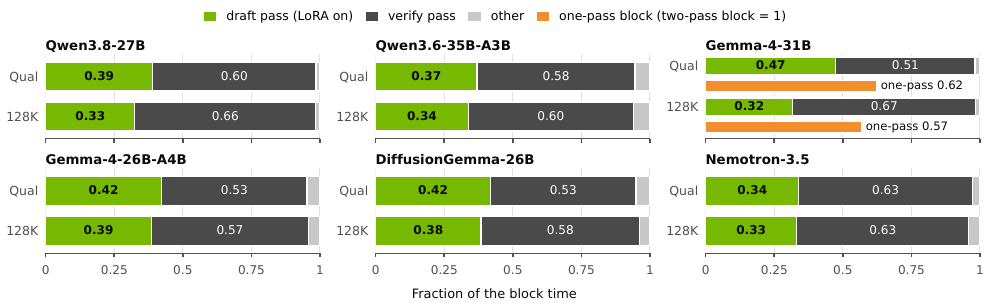}
\caption{Share of the block time in the draft pass (LoRA on), the verify pass, and other work (acceptance and commit) in our optimized SGLang-based runtime on RTX, on Qual and at 128K, with each target in its Table~\ref{tab:main} configuration without LiteTree (Qwen3.8: on FP8). Orange: the block time of the one-pass schedule on Gemma-4-31B (Sec.~\ref{sec:onepass}) relative to the two-pass block, from the full-set runs of both in the same session.}
\label{fig:block_cost}
\end{figure}

Only the verifier's distribution $p$ must be exact. Approximating the draft pass changes the proposal $q$ and the accepted length, but preserves the output distribution. External drafters reduce the cost of drafting by being small; \METHOD instead makes the full target cheaper to run during drafting. If $c_{\text{draft}}$ and $c_{\text{verify}}$ are the costs of drafting and verifying a block, measured in AR steps, the speedup at batch size one is approximately
\begin{equation}
\text{speedup} \approx \frac{\mathrm{AL}}{c_{\text{draft}} + c_{\text{verify}}},
\label{eq:cost}
\end{equation}
and every lever below makes the draft pass cheaper, which raises the speedup at a given AL. On RTX PRO~6000 (RTX) the draft pass takes 34--47\% of the block on short prompts and 32--39\% at prompts of length 128K tokens, where the verify pass reads the whole cache (Fig.~\ref{fig:block_cost}).
 Each lever below applies to the draft pass only and is kept on a target only if it makes decoding faster; Sec.~\ref{sec:infer_abl} measures them.
\begin{itemize}
  \item \textbf{Weight precision.} The adapted projections live in a second copy, which can be stored at a lower precision than the target. On the FP8 checkpoint of Qwen3.8-27B, the draft pass runs NVFP4 copies of every linear layer and the LM head with the LoRA folded in, while the verifier stays on FP8; without them decoding is 10\% slower.
  \item \textbf{Expert routing.} A block accesses the union of its tokens' selected experts, increasing weight reads relative to a single AR step. On Gemma-4-26B, a 32-token verification pass accesses 43 of 128 experts per layer, compared with 8 for one AR token. Routing each draft token to only its top-4 experts reduces this count to 22. Nemotron-3.5 and Qwen3.6 instead share one expert set across the draft block: six of 128 and eight of 256 experts per layer, respectively, selected using router probabilities pooled across block positions (Eq.~\ref{eq:shared}, App.~\ref{app:routing}). On Nemotron-3.5, per-token draft routing makes decoding 13 to 15\% slower. 
  \item \textbf{Sparse attention.} At long context the draft pass attends to a sink tile, the 64 to 128 key tiles that scored highest in a recent verify pass, and the last 2{,}048 tokens, about 6K keys at any prompt length, on the global-attention layers of Gemma-4 and the attention layers of the Qwen targets and Nemotron-3.5. The verify pass still reads the full cache, and its attention kernel also stores the largest logit of each 32-key tile; the next draft pass keeps the highest-scoring tiles, so the selection costs no extra pass and leaves the output exact. At 128K this makes decoding 8 to 35\% faster on six targets, for AL changes within 7\%; at 32K it is worth 5 to 10\% on the dense targets.
\end{itemize}

\noindent\textbf{Merged or runtime LoRA.}
At the same draft precision, a runtime adapter loses no speed on Qwen3.8, 2\% on Gemma-4-26B, and 3\% on Nemotron-3.5, so the choice is about memory. Without draft-only quantization, the runtime adapter adds only its factors (0.19~GiB on Qwen3.8). With it, the drafter needs a low-precision copy anyway, 13.6~GiB on Qwen3.8 (all linears and the LM head) and 4.4~GiB on Gemma-4-31B (attention only, MLPs are already NVFP4), and merging the adapter into it is free. 

\subsection{One-pass schedule}
\label{sec:onepass}
Two-pass \METHOD reads the weights twice per block. The one-pass schedule (Fig.~\ref{fig:teaser}, middle) packs the verification of one block and the drafting of the next into a single forward pass, as in TiDAR~\cite{liu2025tidar} but with the target frozen. The pending token $P$ and the current proposal $V$ run causally with the adapter off, while $\BL{-}1$ draft rows $D$ use the adapter and attend to $P$, $V$, and one another. The rows of $D$ beyond the committed prefix form the next proposal, which is therefore drafted before the verification of $V$ is known. Unlike MT-LoRA~\cite{samragh2025your}, which also verifies in the pass that computes its next drafts but decodes them token by token and needs $k$ masks after $k$ speculated tokens, $D$ drafts the whole next proposal in parallel.

The one-pass schedule can be served in two ways. The first reuses the adapter trained for the two-pass loop, without retraining: the carry (Sec.~\ref{sec:carry}) already trains it to draft from inputs that are not yet committed, and the rows $D$ draft from the unverified proposal $V$ in the same way. The second trains an adapter in the one-pass schedule itself, which is faster (Sec.~\ref{sec:results}).

\section{Results}
\label{sec:results}
\suppressfloats[t]

\noindent\textbf{Setup.}
We evaluate seven targets on RTX PRO~6000 (RTX), GB300, and DGX Spark: five dense, mixture-of-experts, and hybrid targets in this section, the diffusion-trained DiffusionGemma in Sec.~\ref{sec:diffusion}, and the looped Inkling-2-Mini in Sec.~\ref{sec:looped}. Every method is served in an SGLang-based runtime at batch size one. Exact methods use the same target weights as the AR baseline. Qwen3.8-27B is evaluated on its NVFP4 checkpoint; Figs.~\ref{fig:block_cost} and~\ref{fig:onepass_adapters}, the ablations of Sec.~\ref{sec:ablations}, the LiteTree comparison (App.~\ref{app:head}), and greedy decoding (App.~\ref{app:t0}) use its FP8 checkpoint. The serving configuration of every method and target, including its kernels, was optimized with Opus~5.5 in Claude Code, so that each method runs in its fastest exact setting on each set. We compare with the released MTP, DFlash (DFlash2 on Qwen3.8), and DSpark drafters, each also in its fastest setting per set, including the number of draft steps or the block width (App.~\ref{app:config} and the released configuration file). 

The main evaluation benchmarks are Qual, 16K, and 32K from SPEED-Bench~\cite{abramovich2026speed} and a 128K set of agentic coding sessions (131K--191K input tokens) from public DeepSWE~1.1~\cite{huang2026deepswe} and Terminal-Bench~2.0~\cite{merrill2026terminalbench} agent trajectories~\cite{kaitchup2026deepswetraj,yoonholee2026tbtraj}, all decoded at temperature~1 with thinking off; on DGX Spark, the coding split of Qual replaces Qual. GPQA-Diamond and LiveCodeBench run with thinking on. We report the accepted length (AL) and the speedup over AR in decode throughput, without prefill. On RTX, \METHOD drafts blocks of 32 tokens on Qwen3.8 and Gemma-4-31B (16 on Qwen3.8 at 128K), 16 on Qwen3.6 and Gemma-4-26B, and 8 on Nemotron-3.5, and verifies each as a tree of as many nodes. The one-pass schedule drafts 32 tokens and verifies a tree of 16, or of 32 on Qwen3.8 (all settings: App.~\ref{app:config} and the released configuration file). Per-set numbers for every method are in Table~\ref{tab:main} (App.~\ref{app:gpus}), and the protocol is in App.~\ref{app:eval_protocol}.

\noindent\textbf{Drafter size.}
Compared to the fastest released drafter, \METHOD requires up to 19$\times$ fewer drafter parameters (Fig.~\ref{fig:teaser}, right, and Table~\ref{tab:params} in App.~\ref{app:deploy}). With its LiteTree head, the drafter has 101M parameters on Qwen3.8 against 1.9B for DFlash2, 369M on Gemma-4-31B against 1.5B for DFlash ($4.2\times$ fewer), 264M on Qwen3.6 against 845M for MTP ($3.2\times$ fewer), and 173M on Inkling-2-Mini against 318M for DSpark ($1.8\times$ fewer). Its adapter alone is also smaller on Nemotron-3.5 (146M against 968M for DSpark) and Gemma-4-26B (92M against 430M for DFlash). The two-pass Qwen3.8 adapter acts only on the output projections of its attention and GDN layers: 92M parameters, against 380M for an adapter on all its projections at the same rank.

\begin{figure}[t]
\centering
\includegraphics[width=\linewidth]{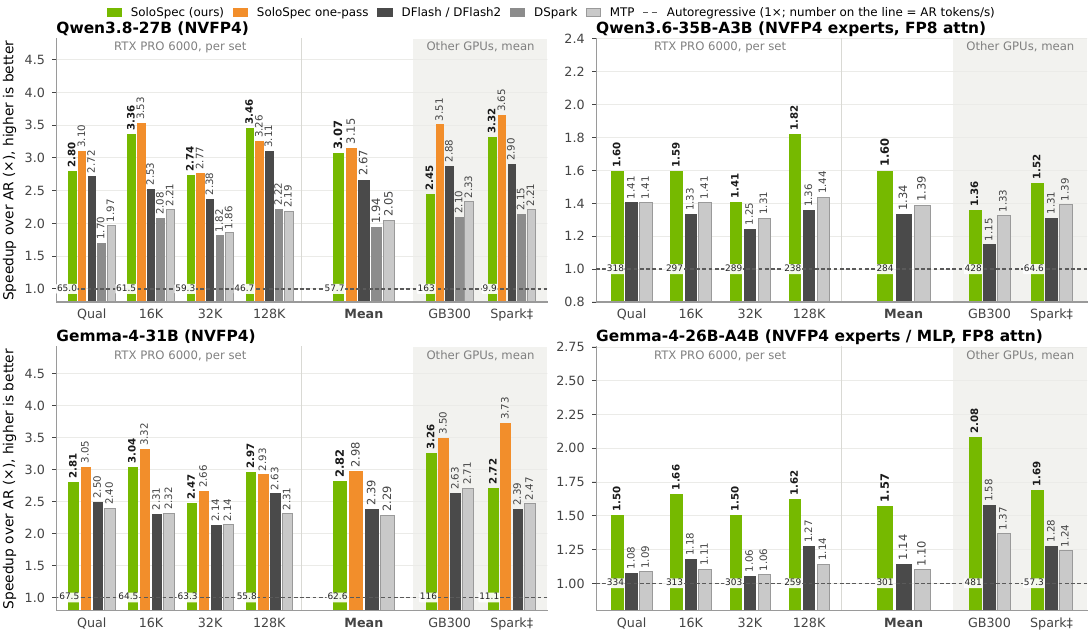}
\vspace{-0.4em}
\caption{Speedup over AR at temperature~1: RTX per set and as the geometric mean, then the GB300 and DGX Spark means (shaded). DiffusionGemma and Nemotron-3.5: Fig.~\ref{fig:main_all}. Dashed line: AR tokens/s; orange: one-pass on Qwen3.8 and Gemma-4-31B (Sec.~\ref{sec:onepass}).}
\label{fig:main}
\end{figure}

\noindent\textbf{Speed.}
Averaged over the four main sets (16K to 128K on DGX Spark), \METHOD is the fastest lossless method on every target and GPU (Fig.~\ref{fig:main}), with two qualifications on GB300: on Qwen3.6 it is level with MTP, and on Qwen3.8 it leads only with the one-pass schedule. On RTX, its mean speedup over AR ranges from $1.31\times$ on Nemotron-3.5 to $3.07\times$ on Qwen3.8, and it is $1.15$--$1.37\times$ as fast as the fastest released drafter across target models. The margin is $1.20$--$1.45\times$ on GB300 (Qwen3.6: $1.02\times$ of MTP; Qwen3.8: $0.85\times$ in two passes, $1.22\times$ in one) and $1.09$--$1.32\times$ on DGX Spark. With one-pass adapters, trained for Qwen3.8 and Gemma-4-31B (below), decoding is faster still: $3.15\times$ and $2.98\times$ AR on RTX, $3.65\times$ and $3.73\times$ on DGX Spark, and $3.51\times$ and $3.50\times$ on GB300.

\noindent\textbf{One pass.}
The one-pass schedule (Sec.~\ref{sec:onepass}) can be served in two ways. With the adapter trained for the two-pass loop, unchanged, it runs at 0.72 to 1.04 times the two-pass speed (Fig.~\ref{fig:onepass_adapters}, App.~\ref{app:onepass}): as fast as two passes on Gemma-4-31B, 7 to 13\% slower on the Qwen targets, and 27 to 28\% slower on the Gemma-4 MoE targets. With an adapter trained in the one-pass schedule, it is faster: on Gemma-4-31B such an adapter makes one-pass decoding 15 to 21\% faster per set than the two-pass adapter in the same schedule (Fig.~\ref{fig:onepass_adapters}). We train such adapters for two targets, Gemma-4-31B and Qwen3.8-27B. Averaged over the main sets, they are 6, 7, and 34\% faster than two passes on Gemma-4-31B and 3, 43, and 10\% faster on Qwen3.8-27B (RTX, GB300, and DGX Spark; Table~\ref{tab:onepass}). At 128K on RTX the two schedules are level on Gemma-4-31B, and two passes are 6\% faster on Qwen3.8. A one-pass block accepts fewer tokens but costs 0.44 to 0.77 of a two-pass block (Eq.~\ref{eq:cost}), since drafting and verification share one read of the weights. We serve the Gemma-4-31B adapter at rank 128 (trained at rank 160) and the Qwen3.8 adapter at its trained rank 336; one-pass adapters for the other targets are left to future work.

\input{tables/tab_onepass.tex}

\begin{takeaway}
\textbf{One forward pass per block.} With an adapter trained for it, verifying a block and drafting the next in one pass is up to 43\% faster than two passes, averaged over the main sets (Gemma-4-31B and Qwen3.8-27B on three GPUs).
\end{takeaway}

\begin{figure}[!tb]
\centering
\includegraphics[width=\linewidth]{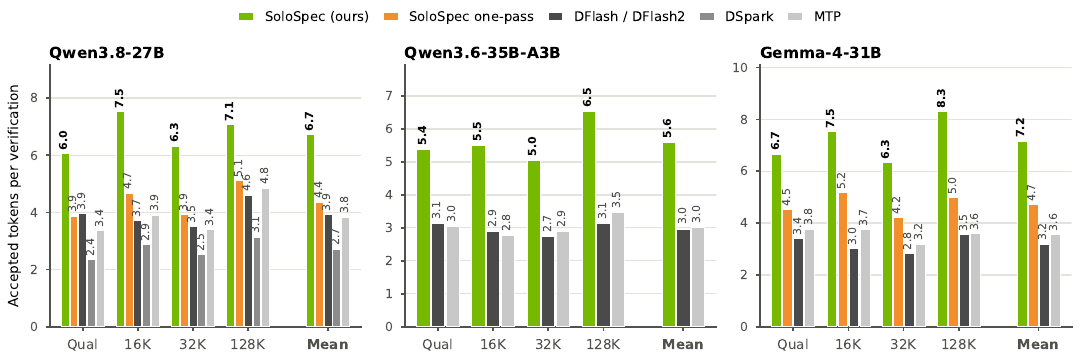}
\vspace{-0.4em}
\caption{Accepted length per set and as the geometric mean for Qwen3.8-27B, Qwen3.6-35B-A3B, and Gemma-4-31B (RTX, temperature~1; the other targets: Fig.~\ref{fig:main_al_all}); orange: the one-pass schedule on Qwen3.8 and Gemma-4-31B (Sec.~\ref{sec:onepass}).}
\label{fig:main_al}
\end{figure}

\noindent\textbf{Acceptance and block cost.}
\METHOD trades a more expensive block for higher acceptance (Eq.~\ref{eq:cost}). With the target as its own drafter, it accepts $1.3$--$2.3\times$ as many tokens per verification as the best released drafter (Fig.~\ref{fig:main_al}): 6.0--8.3 on the non-MoE targets, against 2.8--4.6 for DFlash2 and DFlash. Its block costs 2.0--2.8 AR steps on the non-MoE targets (DFlash2 and DFlash: 1.3--1.5) and 3.2--3.7 on the MoE targets (DFlash and DSpark: 2.2--2.7), where a block reads the union of the experts its tokens select; this is why the draft pass shares experts (Sec.~\ref{sec:lossy}). With the same configuration, AL hardly changes across GPUs, but block cost does: on Qual, Gemma-4-31B accepts 6.66 tokens on both RTX and GB300, while its block falls from 2.37 to 2.08 AR steps (Nemotron-3.5: AL 4.24 and 4.22, block 3.30 and 2.27). The advantage holds at long context on RTX: on the 128K agentic set, Qwen3.8, Qwen3.6, Gemma-4-31B, and Gemma-4-26B accept 5.7--8.3 tokens, $1.5$--$2.3\times$ the best released drafter, for 11--27\% more throughput and without a drafter KV cache.

\noindent\textbf{Reasoning.} \looseness=-1
With thinking on, the released drafters accept more and the gap narrows. On RTX, \METHOD is close to DFlash2 on Qwen3.8 in two passes and 8--9\% faster in one, is 1--4\% faster than DFlash on Gemma-4-31B, and splits with DSpark on Nemotron-3.5, which runs without LiteTree ($1.37\times$ vs.\ $1.35\times$ on GPQA, $1.31\times$ vs.\ $1.32\times$ on LCB). On Gemma-4-26B it leads by 10--12\%, and on Qwen3.6 by 5--9\%. Results for greedy decoding are in App.~\ref{app:t0}. In our training ablation, reasoning traces raise the accepted length with thinking on by 3.5\% (Sec.~\ref{sec:train_abl}). 

\begin{takeaway}
\textbf{Fastest lossless decoding on every target and GPU.} Averaged over the main sets, \METHOD is up to 45$\%$ faster than the fastest released drafter (one-pass for Qwen3.8 on GB300; level with MTP for Qwen3.6 on GB300), accepts 1.3--2.3$\times$ as many tokens per verification, and adds up to 19$\times$ fewer drafter parameters.
\end{takeaway}

\FloatBarrier
\section{Comparison with other self-drafting models}
\label{sec:selfdraft}

We compare with two self-drafting models with released weights. Clover~\cite{diffuspace2026clover} fine-tunes all weights of Qwen3.6-35B-A3B, using one non-causal pass to draft top-1 tokens and one causal pass to verify them. Its top-1 matching rule is exact only at temperature~0, and its outputs follow the fine-tuned model rather than the original Qwen3.6. Its training data and budget are not reported. Uno~\cite{sahoo2026uno} freezes Qwen3-8B and trains a gated LoRA on all projections for three epochs on OpenThoughts3-1.2M, totaling 14.7B training tokens. \METHOD trains on target-generated continuations: 204M tokens from 96K prompts over 30K steps for Qwen3.6 (this comparison uses the 30K-step checkpoint, at rank 128), and 71M tokens from 65K prompts over 25K steps for Qwen3-8B, both with the expected-length loss (Eq.~\ref{eq:el}). The Qwen3-8B adapter uses $\approx 200\times$ fewer training tokens than Uno.

\begin{figure}[!t]
\centering
\includegraphics[width=\linewidth]{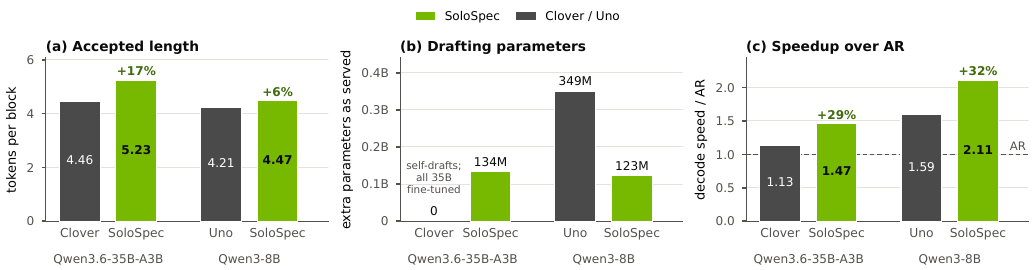}
\caption{\METHOD against Clover (Qwen3.6-35B-A3B) and Uno (Qwen3-8B) on RTX at temperature~1; labels: gain of \METHOD over the other method (temperature~0: Table~\ref{tab:selfdraft}). (a)~Accepted tokens per block. (b)~Drafting parameters as served; \METHOD serves rank-128 adapters obtained by SVD from rank 512, with the LiteTree head on Qwen3.6. (c)~Speedup over AR. (a, c)~Geometric means over Qual, 16K, 32K, and 128K for Qwen3.6 (128K: the 11 prompts that fit Clover's context) and over Qual, 16K, and 32K for Qwen3-8B.}
\label{fig:selfdraft}
\end{figure}

Both comparisons use the main sets and protocol of Sec.~\ref{sec:results}, without the prompts on which either method loops, and on Qwen3.6 \METHOD verifies a 16-node tree with LiteTree, as in Sec.~\ref{sec:results}. \METHOD is faster than both (Fig.~\ref{fig:selfdraft}; per set in Table~\ref{tab:selfdraft}). On Qwen3.6, it accepts 5.23 tokens per block against 4.46 for Clover and decodes 1.29$\times$ as fast, with a speedup over AR of 1.47 against 1.13, while it trains 0.52B parameters instead of all 35B and serves 0.13B; Clover's top-1 drafts lose a quarter of their accepted length from temperature~0 to~1. On Qwen3-8B, \METHOD verifies a chain without LiteTree and still accepts 4.47 tokens against 4.21 for Uno with a third of its drafting parameters; its NVFP4 draft pass is also cheaper than Uno's full-precision pass, so it decodes 1.32 times as fast, with a speedup over AR of 2.11 against 1.59. 

\begin{takeaway}
\textbf{No need to fine-tune the target.} With the target frozen, \METHOD decodes 1.29 times as fast as Clover, which fine-tunes all 35B weights, and 1.32 times as fast as Uno with about 200 times fewer training tokens. The 260K-step Qwen3.6 adapter (about 4.4B tokens) is 1.36 times as fast as Clover.
\end{takeaway}

\section{Comparison with diffusion decoding}
\label{sec:diffusion}
DiffusionGemma~\cite{diffusiongemma2026} is a block diffusion model finetuned from Gemma-4-26B-A4B. Its native decoder commits many tokens per denoising pass, but it does not reproduce causal decoding, so its outputs differ from those of the same model run autoregressively. We train a \METHOD adapter on the frozen model, which then verifies its own drafts causally, so its outputs follow its AR distribution exactly.

\noindent\textbf{AR mode is more accurate.} Diffusion pretraining costs accuracy: on GPQA-Diamond without thinking, the original Gemma-4-26B answers 73.7\% of the questions correctly, DiffusionGemma decoded natively 64.6\%, and DiffusionGemma in AR mode 67.2\%~\cite{diffusiongemma2026}; with thinking, the three score 82.3\%, 73.2\%, and 79.8\%. \METHOD samples exactly from this AR distribution and therefore has the same accuracy.

\begin{figure}[t]
\centering
\includegraphics[width=\linewidth]{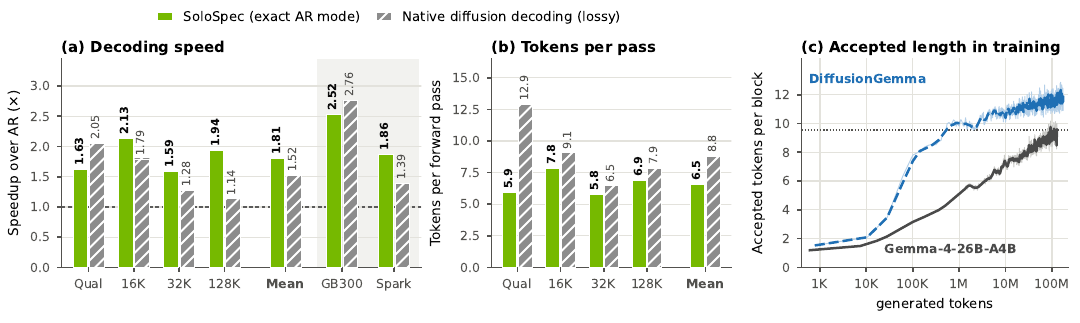}
\vspace{-0.4em}
\caption{DiffusionGemma-26B-A4B. (a) Speedup over AR on RTX per set and as the geometric mean, then the GB300 and DGX Spark means (shaded). (b) \METHOD's accepted length per verification and the native decoder's tokens per denoising pass. (c) Accepted length in the training loop of the same adapter recipe on DiffusionGemma and on Gemma-4-26B-A4B (dotted: the final value on Gemma-4-26B-A4B).}
\label{fig:diffusion}
\end{figure}

\noindent\textbf{\METHOD is faster at long context.} The native decoder commits 12.9 tokens per pass on Qual and leads there (2.05 against 1.63 times AR), but its tokens per pass fall to 6.5 to 9.1 on the long-context sets, where \METHOD is 1.2 to 1.7 times as fast (Fig.~\ref{fig:diffusion}a, b). Averaged over the four main sets, \METHOD reaches 1.81 times AR against 1.52 on RTX and 1.86 against 1.39 on DGX Spark. With thinking on, the native decoder commits 15 to 17 tokens per pass and is faster on both reasoning sets on RTX (2.28 and 2.52, compared with 1.98 and 2.24). On GB300 it stays ahead on the mean (2.76 vs.\ 2.52) and on both reasoning sets (4.47 and 4.93 vs.\ 2.92 and 3.42), while \METHOD leads on the mean at temperature~0 (2.87 vs.\ 2.67).

\noindent\textbf{Diffusion pretraining speeds up drafter training.}
\label{sec:diffinit}
We train the same adapter on DiffusionGemma and on Gemma-4-26B-A4B and compare the accepted length in the training loop, each against its own target (Fig.~\ref{fig:diffusion}c). Both drafters start near one token per block, but DiffusionGemma's reaches 8 tokens per block after 0.14M generated tokens, against 31M for Gemma-4-26B-A4B, stays above the final value of Gemma-4-26B-A4B (9.5) from 0.55M tokens on, despite a three times lower learning rate, and ends at 11.7. For comparison, DFlash~\cite{chen2026dflash} and DSpark~\cite{cheng2026dspark} train their external drafters on 9 to 25 times as many prompts, each seen six to ten times. Diffusion pretraining thus leaves the adapter only the alignment of an existing bidirectional mode with the model's causal predictions and with \METHOD's draft inputs, which takes hundreds of thousands of generated tokens instead of tens of millions.

\begin{takeaway}
\textbf{Diffusion pretraining boosts self-speculation.} With the same adapter recipe, DiffusionGemma reaches 8 accepted tokens per block after about 220 times fewer generated tokens than Gemma-4-26B-A4B and ends 23\% higher (11.7 against 9.5).
\end{takeaway}
\section{Self-speculation for looped models}
\label{sec:looped}
Looped models apply a block of layers several times per token, adding depth without adding parameters. Inkling-2-Mini~\cite{inkling2mini} runs its 12 core layers three times, so every token passes through 48 layers of a 24-layer NVFP4 mixture-of-experts model, and it ships with DSpark~\cite{cheng2026dspark}. We train a \METHOD adapter on the frozen model (rank 768 on the seven attention projections, served at rank 256), which adds 171M parameters, about half as many as DSpark's 318M. 
Verification is unchanged: the verifier runs all three loops, so the outputs follow the model's AR distribution exactly.

\noindent\textbf{The loop is a natural axis for compressing the draft.} The draft pass runs the looped core once instead of three times, reading the key-value and convolution states that the verifier wrote in its last loop, which halves the layer visits per draft. Its 16 rows share one set of top-8 experts, and at long context its global-attention layers use the sparse attention of Sec.~\ref{sec:lossy}; the verifier checks a 12-node tree ranked by LiteTree (Sec.~\ref{sec:head}). On RTX, a draft pass takes 2.5~ms per block on Qual, against 11.5~ms for verification and acceptance.

\begin{figure}[t]
\centering
\includegraphics[width=\linewidth]{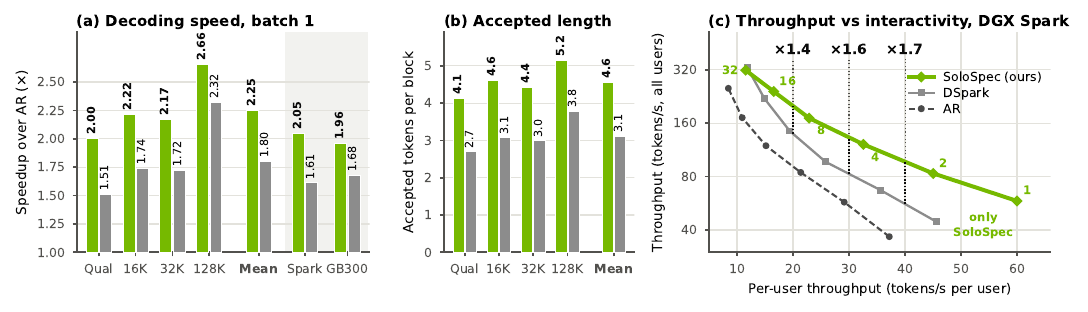}
\vspace{-0.4em}
\caption{Inkling-2-Mini (NVFP4, three loops). (a) Speedup over AR at batch~1 and temperature~1 on RTX per set and as the geometric mean, then the DGX Spark and GB300 means (shaded). (b) Accepted tokens per block on RTX. (c) Total against per-user throughput on Qual on DGX Spark, one point per number of concurrent requests (1 to 32), with the throughput gain of \METHOD at equal per-user throughput on top.}
\label{fig:looped}
\end{figure}

\noindent\textbf{\METHOD is faster at batch~1.} \METHOD accepts about 1.45 times as many tokens per block as DSpark on every GPU (geometric mean over the four main sets: 4.6 against 3.1 on RTX and DGX Spark, 4.5 against 3.2 on GB300; Fig.~\ref{fig:looped}b), since the adapter and the tree are the same everywhere. Its block costs 1.15 to 1.24 times as much as DSpark's, because its draft pass runs the model's 24 layers once rather than a three-layer drafter, so its lead in speed is smaller than in accepted length. Averaged over the four main sets, \METHOD decodes 2.25 times as fast as AR on RTX, compared with 1.80 for DSpark (1.25 times as fast); on DGX Spark the two reach 2.05 and 1.61 (1.27 times), and on GB300 1.96 and 1.68 (1.16 times; Fig.~\ref{fig:looped}a). At 128K the lead narrows, since DSpark's accepted length rises there and, on GB300, \METHOD's block grows with the full cache that its tree verification reads.

\noindent\textbf{Batched inference: \METHOD serves more throughput at the same interactivity.} With the draft narrowed as the batch grows, \METHOD delivers up to 1.7 times the total throughput of DSpark at equal per-user throughput on DGX Spark, and only \METHOD exceeds 46 tokens/s per user (Fig.~\ref{fig:looped}c); at 32 concurrent requests, DSpark's three-layer drafter is slightly ahead.

\begin{takeaway}
\textbf{One loop is enough to draft a looped model.} Drafting with a single pass of the looped core, \METHOD decodes Inkling-2-Mini 2.25 times as fast as AR on RTX, 1.25 times as fast as DSpark.
\end{takeaway}
\section{Ablations}
\label{sec:ablations}
We isolate the sources of \METHOD's gains by changing one training choice at a time on Qwen3.5-9B (Sec.~\ref{sec:train_abl}) and one serving choice at a time on Qwen3.8 and Nemotron-3.5 (Sec.~\ref{sec:infer_abl}). Unless noted otherwise, we evaluate on the 71 coding prompts of Qual (Coding) and on the 16K set and pair every ratio per prompt; App.~\ref{app:ablations} gives the tables and further details.

\input{sec_train_abl.tex}

\input{sec_infer_abl.tex}

\FloatBarrier

\section{Conclusion}
\label{sec:conclusion}
In this work, we showed that a LoRA is enough to turn a frozen AR model into its own lossless drafter, from dense to mixture-of-experts, hybrid, looped, and diffusion-trained targets. Since the drafter is the target itself, it accepts more tokens per verification than the released external drafters, most of all at long context, where it also needs no drafter KV cache, and it improves with the size of the target at no change to the recipe. Since only the verifier has to be exact, the draft pass can be made cheap with low-precision weight copies, block-shared experts, and sparse attention, none of which changes the output distribution, and LiteTree, a small head with a hedge that re-ranks the tree's candidates given their parent, makes decoding 2--11\% faster on five target models. Our ablations further show that the placement of the adapter matters more than its size, and that an adapter trained at rank 512 and compressed by SVD to rank 128 or 256 loses little acceptance and beats one trained at that rank. At batch size one, this makes \METHOD the fastest lossless method we measured on every target and GPU (for Qwen3.8 on GB300, in one pass; for Qwen3.6 on GB300, level with MTP), with a LoRA and a LiteTree head of a few million parameters on a single frozen model as the only additions. With an adapter trained for it, a one-pass schedule that verifies one block and drafts the next in the same forward pass is faster still, by up to 43\% (Sec.~\ref{sec:results}). The main directions for future work are preserving the speed advantage at larger batch sizes and training one-pass adapters for the remaining targets. At larger batches, the full-model draft pass becomes increasingly compute-bound, limiting the current approach.

\phantomsection\label{sec:contributors}
\section*{Contributors}
Pavlo Molchanov$^*$, Ali Taghibakhshi$^*$, Gongfan Fang$^*$, Yonggan Fu$^*$, Shih-Yang Liu$^*$,  Jindong Jiang$^*$, Lexington Whalen, Ruisi Cai, Marianne Arriola, Pin-Jui Ku, Hao Guo, Chenhan Yu, Nicolai Oswald, Andrii Skliar, and Jan Kautz. $^*$Core contributors.

\section*{Acknowledgments}

We would like to thank Maor Ashkenazi, Peter Belcak, Omer Belhasin, Benjamin Chislett, Michael Elad, Greg Heinrich, Ante Jukic, Maksim Khadkevich, Volodymyr Kuleshov, Morteza Mardani, Saurav Muralidharan, Rui Pan, Arash Vahdat, and Ran Zilberstein for helpful discussions, feedback, and suggestions.

\FloatBarrier
{\small
\bibliographystyle{unsrt}
\bibliography{ref}
}

\appendix
\input{appendix_extra.tex}
\end{document}

%% file: math_commands.tex
\usepackage{amsmath,amsfonts,bm}

\def\eqref#1{equation~\ref{#1}}

\def\1{\bm{1}}

\def\vv{{\bm{v}}}

\DeclareMathAlphabet{\mathsfit}{\encodingdefault}{\sfdefault}{m}{sl}
\SetMathAlphabet{\mathsfit}{bold}{\encodingdefault}{\sfdefault}{bx}{n}

%% file: Figure/teaser.tex
\begin{minipage}{16.6cm}
\centering
\begin{minipage}[c]{0.285\linewidth}\centering
\input{Figure/mini_twopass_tikz.tex}%
\end{minipage}\hfill
\begin{minipage}[c]{0.285\linewidth}\centering
\input{Figure/mini_onepass_tikz.tex}%
\end{minipage}\hfill
\begin{minipage}[c]{0.405\linewidth}\centering
{\sffamily\small\textbf{Against the fastest released drafter}}\par\vspace{0.15em}
\includegraphics{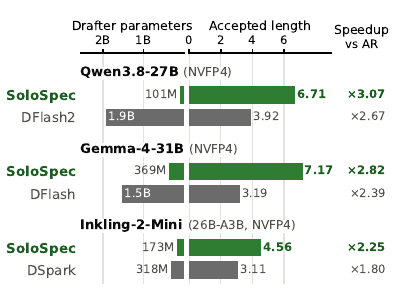}%
\end{minipage}\par\smallskip
{\sffamily\small Lossless, one model drafts and verifies with a LoRA; no drafter KV cache.}
\end{minipage}

%% file: Figure/mini_twopass_tikz.tex
\providecommand{\frozenicon}{{\color{cyan!60!black}\faSnowflake}}%
\providecommand{\trainicon}{{\color{orange!90!red}\faFire}}%
\providecommand{\METHOD}{SoloSpec}%
\def\tMask#1#2#3{%
  \begin{scope}[shift={($(#1)+(-4.4pt,-4.4pt)$)}, x=2.2pt, y=2.2pt]%
    \foreach \r in {0,...,3} {\foreach \c in {0,...,3} {%
      \pgfmathtruncatemacro{\on}{(#2==1) || (\c<=\r)}%
      \ifnum\on=1 \fill[#3] (\c+0.12,3-\r+0.12) rectangle ++(0.76,0.76);%
      \else \fill[white] (\c+0.12,3-\r+0.12) rectangle ++(0.76,0.76);\fi
    }}%
    \draw[black!60, line width=0.3pt] (0,0) rectangle (4,4);%
  \end{scope}}%
\def\tLLM#1#2#3{%
  \draw[black!45, fill=black!5, rounded corners=3pt, line width=0.6pt] (0.45,{#1-0.38}) rectangle (3.05,{#1+0.38});%
  \node[font=\sffamily\tiny\bfseries, text=black!70, align=center] at (0.8,#1) {LLM\\[-1pt]\frozenicon};%
  \node[draw=black!70, fill=orange!35, rounded corners=1.5pt, minimum width=1.75cm, minimum height=0.42cm, inner sep=0pt,
        font=\sffamily\tiny] (att) at (2.07,#1) {};%
  \node[font=\sffamily\tiny, align=center, inner sep=0pt] at (1.86,#1) {Attention\\[-1.5pt]$\times N$};%
  \coordinate (am) at (2.69,#1);%
  \tMask{am}{#2}{#3}%
}%
\begin{tikzpicture}[
  font=\sffamily\scriptsize,
  >={Stealth[length=4pt]},
  tok/.style={draw, rounded corners=1pt, minimum size=0.34cm, inner sep=0pt, line width=0.5pt, font=\sffamily\tiny\bfseries},
  tpend/.style={tok, draw=blue!55, fill=blue!12},
  tsoft/.style={tok, draw=red!60!black, dashed, fill=white},
  tmask/.style={tok, draw=green!45!black, fill=green!5},
  tacc/.style={tok, draw=green!45!black, fill=green!40},
  trej/.style={tok, draw=red!70, dashed, fill=red!8},
  note/.style={font=\sffamily\tiny, text=black!60},
  pass/.style={font=\sffamily\tiny\bfseries, rotate=90},
]
\node[font=\sffamily\footnotesize\bfseries] at (2.35,6.85) {Two-pass \METHOD};
\node[note, anchor=south] at (1.75,6.36) {pending, carry, mask};
\node[tpend] (i0) at (1.15,6.15) {P};
\node[tsoft] (i1) at (1.55,6.15) {};
\node[tsoft] (i2) at (1.95,6.15) {};
\node[tmask] (i3) at (2.35,6.15) {M};
\foreach \k in {i1, i2} {\foreach \h [count=\i from 0] in {0.2,0.12,0.06} {\fill[red!55] ($(\k.south west)+(0.06+\i*0.085,0.05)$) rectangle ++(0.055,\h);}}
\draw[->, line width=0.8pt, black!70] (1.75,5.96) -- (1.75,5.58);
\tLLM{5.2}{1}{red!60!black}
\node[draw=red!60!black, fill=red!20, rounded corners=1.5pt, minimum width=0.95cm, minimum height=0.36cm, inner sep=0pt,
      font=\sffamily\tiny, line width=0.6pt] (lo) at (3.75,5.2) {LoRA \trainicon};
\draw[->, red!60!black, line width=0.7pt] (lo.west) -- (2.98,5.2);
\node[pass, text=red!60!black] at (0.22,5.2) {draft};
\draw[->, line width=0.8pt, black!70] (1.75,4.82) -- node[note, right] {proposal} (1.75,4.38);
\tLLM{4.0}{0}{orange!75!black}
\node[draw=black!35, dashed, fill=white, rounded corners=1.5pt, minimum width=0.95cm, minimum height=0.36cm, inner sep=0pt,
      font=\sffamily\tiny, text=black!45, line width=0.6pt] at (3.75,4.0) {LoRA off};
\node[pass, text=orange!60!black] at (0.22,4.0) {verify};
\draw[->, line width=0.8pt, black!70] (1.75,3.62) -- (1.75,3.28);
\node[tacc] (a1) at (1.15,3.1) {};
\node[tacc] (a2) at (1.55,3.1) {};
\node[tpend] (p1) at (1.95,3.1) {P};
\node[trej] (r2) at (2.35,3.1) {};
\node[note, anchor=north, align=center] at ($(a2.south)+(0,-0.02)$) {accepted,\\[-1pt]then pending};
\node[note, anchor=north, text=red!60!black] at ($(r2.south)+(0.05,-0.02)$) {rejected};
\draw[->, line width=0.8pt, red!60!black, densely dashed, rounded corners=2pt] (r2.east) -- (4.5,3.1) -- (4.5,5.78) -- (i2.south |- 0,5.78) -- (i2.south);
\node[note, text=red!60!black, rotate=90, anchor=south] at (4.5,4.2) {carry top-$k$};
\path (1.75,2.3262);%
\end{tikzpicture}

%% file: Figure/mini_onepass_tikz.tex
\providecommand{\frozenicon}{{\color{cyan!60!black}\faSnowflake}}%
\providecommand{\trainicon}{{\color{orange!90!red}\faFire}}%
\providecommand{\METHOD}{SoloSpec}%
\def\tPVD#1{%
  \begin{scope}[shift={($(#1)+(-7pt,-7pt)$)}, x=2pt, y=2pt]%
    \foreach \r in {0,...,6} {\foreach \c in {0,...,6} {%
      \def\cc{white}%
      \pgfmathtruncatemacro{\pp}{\c==0}%
      \pgfmathtruncatemacro{\vv}{(\r>0) && (\r<4) && (\c>0) && (\c<4) && (\c<=\r)}%
      \pgfmathtruncatemacro{\dv}{(\r>3) && (\c>0) && (\c<4)}%
      \pgfmathtruncatemacro{\dd}{(\r>3) && (\c>3)}%
      \ifnum\pp=1 \def\cc{orange!75!black}\fi
      \ifnum\vv=1 \def\cc{orange!75!black}\fi
      \ifnum\dv=1 \def\cc{red!60!black!28}\fi
      \ifnum\dd=1 \def\cc{red!60!black}\fi
      \fill[\cc] (\c+0.1,6-\r+0.1) rectangle ++(0.8,0.8);%
    }}%
    \draw[black!60, line width=0.3pt] (0,0) rectangle (7,7);%
    \draw[black!60, line width=0.25pt] (4,0) -- (4,7) (0,3) -- (7,3);%
  \end{scope}}%
\begin{tikzpicture}[
  font=\sffamily\scriptsize,
  >={Stealth[length=4pt]},
  tok/.style={draw, rounded corners=1pt, minimum size=0.34cm, inner sep=0pt, line width=0.5pt, font=\sffamily\tiny\bfseries},
  tpend/.style={tok, draw=blue!55, fill=blue!12},
  tdraft/.style={tok, draw=green!45!black, fill=green!20},
  tacc/.style={tok, draw=green!45!black, fill=green!40},
  trej/.style={tok, draw=red!70, dashed, fill=red!8},
  note/.style={font=\sffamily\tiny, text=black!60},
  pass/.style={font=\sffamily\tiny\bfseries, rotate=90},
]
\node[font=\sffamily\footnotesize\bfseries] at (2.35,6.85) {One-pass \METHOD};
\begin{scope}[yshift=-0.55cm]
\node[tpend] (p0) at (0.75,6.15) {P};
\foreach \i/\x in {1/1.22, 2/1.6, 3/1.98} {\node[tdraft] (v\i) at (\x,6.15) {};}
\foreach \i/\x in {1/2.45, 2/2.83, 3/3.21} {\node[tdraft] (d\i) at (\x,6.15) {};}
\draw[orange!75!black, line width=0.6pt, rounded corners=2pt] ($(v1.south west)+(-0.05,-0.05)$) rectangle ($(v3.north east)+(0.05,0.05)$);
\draw[red!60!black, line width=0.6pt, rounded corners=2pt] ($(d1.south west)+(-0.05,-0.05)$) rectangle ($(d3.north east)+(0.05,0.05)$);
\node[note, anchor=base] at (v2 |- 0,6.51) {V: proposal};
\node[note, anchor=base] at (d2 |- 0,6.51) {D: re-draft};
\draw[->, line width=0.8pt, black!70] (1.6,5.91) -- (1.6,5.6);
\draw[black!45, fill=black!5, rounded corners=3pt, line width=0.6pt] (0.45,4.8) rectangle (3.05,5.6);
\node[font=\sffamily\tiny\bfseries, text=black!70, align=center] at (0.8,5.2) {LLM\\[-1pt]\frozenicon};
\node[draw=black!70, fill=orange!35, rounded corners=1.5pt, minimum width=1.75cm, minimum height=0.6cm, inner sep=0pt,
      font=\sffamily\tiny] (att) at (2.07,5.2) {};
\node[font=\sffamily\tiny, align=center, inner sep=0pt] at (1.77,5.2) {Attention\\[-1.5pt]$\times N$};
\coordinate (am) at (2.62,5.2);
\tPVD{am}
\node[note, anchor=north, text=red!60!black, align=center] at (3.75,4.9) {light cells:\\[-1pt]optional};
\node[draw=red!60!black, fill=red!20, rounded corners=1.5pt, minimum width=0.95cm, minimum height=0.5cm, inner sep=0pt,
      font=\sffamily\tiny, line width=0.6pt, align=center] (lo) at (3.75,5.2) {LoRA \trainicon\\[-1pt]D rows};
\draw[->, red!60!black, line width=0.7pt] (lo.west) -- (2.98,5.2);
\draw[->, line width=0.8pt, black!70] (1.6,4.8) -- (1.6,4.38);
\draw[->, line width=0.8pt, black!70] (2.83,4.8) -- (2.83,4.38);
\node[tacc] (a1) at (1.22,4.2) {};
\node[tpend] (a2) at (1.6,4.2) {P};
\node[trej] (a3) at (1.98,4.2) {};
\foreach \i/\x in {1/2.45, 2/2.83, 3/3.21} {\node[tdraft] (o\i) at (\x,4.2) {};}
\node[note, anchor=north, align=center] at ($(a2.south)+(0,-0.02)$) {accepted,\\[-1pt]then pending};
\node[note, anchor=north] at ($(o2.south)+(0.05,-0.02)$) {refined};
\draw[->, line width=0.8pt, red!60!black, densely dashed, rounded corners=2pt] (o3.east) -- (4.5,4.2) -- (4.5,5.78) -- (v3.south |- 0,5.78) -- ($(v3.south)+(0,-0.05)$);
\draw[->, line width=0.8pt, red!60!black, densely dashed] (d3.south |- 0,5.78) -- ($(d3.south)+(0,-0.05)$);
\node[note, text=red!60!black, rotate=90, anchor=north, align=center] at (4.5,5.0) {next canvas\\[-1.5pt]with top-k};
\end{scope}
\path (1.75,2.3262);%
\end{tikzpicture}

%% file: Figure/method_tikz.tex
\providecommand{\frozenicon}{{\color{cyan!60!black}\faSnowflake}}%
\providecommand{\trainicon}{{\color{orange!90!red}\faFire}}%
\def\soloMask#1#2#3{%
  \begin{scope}[shift={($(#1)+(-5.6pt,-5.6pt)$)}, x=2.8pt, y=2.8pt]%
    \foreach \r in {0,...,3} {\foreach \c in {0,...,3} {%
      \pgfmathtruncatemacro{\on}{(#2==1) || (\c<=\r)}%
      \ifnum\on=1 \fill[#3] (\c+0.12,3-\r+0.12) rectangle ++(0.76,0.76);%
      \else \fill[white] (\c+0.12,3-\r+0.12) rectangle ++(0.76,0.76);\fi%
    }}%
    \draw[black!60, line width=0.3pt] (0,0) rectangle (4,4);%
  \end{scope}}%
\begin{tikzpicture}[
  font=\footnotesize,
  >={Stealth[length=4pt]},
  box/.style={draw, rounded corners=2pt, minimum height=20pt, inner sep=3pt, align=center},
  emb/.style={box, fill=pink!50},
  attn/.style={box, fill=orange!35},
  mlp/.style={box, fill=cyan!25},
  head/.style={box, fill=violet!20},
  soft/.style={box, fill=green!25},
  lora/.style={draw=red!60!black, thick, rounded corners=2pt, fill=red!20, minimum height=20pt, inner sep=2pt,
               align=center},
  sum/.style={draw, circle, inner sep=0.8pt, fill=white, font=\scriptsize},
  blockbg/.style={draw=black!50, rounded corners=4pt, fill=gray!8},
  lab/.style={font=\scriptsize\itshape, text=black!70, align=center},
  key/.style={draw=black!40, rounded corners=2pt, fill=white},
  tok/.style={draw, rounded corners=1pt, minimum size=0.38cm, inner sep=0pt, line width=0.5pt, font=\scriptsize},
  tpend/.style={tok, draw=blue!55, fill=blue!12},
  tmask/.style={tok, draw=black!45, fill=black!8},
  tdraft/.style={tok, draw=green!45!black, fill=green!20},
  flow/.style={->},
  res/.style={->, black!70},
  lflow/.style={->, thick, red!60!black},
]
\draw[blockbg] (5.38,-1.6) rectangle (13.83,0.84);
\node[lab, anchor=south east] at (13.79,-1.56) {$\times N$};
\draw[key] (-0.05,-0.5) rectangle (2.55,0.5);
\node[lab, anchor=east] at (0.74,0.21) {draft};
\node[lab, anchor=east] at (0.74,-0.21) {verify};
\node[tpend] at (0.97,0.21) {$x_n$};
\foreach \i in {1,2,3} {\node[tmask] at ({0.97+0.42*\i},0.21) {\texttt{m}};}
\node[tpend] at (0.97,-0.21) {$x_n$};
\foreach \i in {1,2,3} {\node[tdraft] at ({0.97+0.42*\i},-0.21) {$\hat{x}_{\i}$};}
\coordinate (in) at (2.55,0);
\node[emb, minimum width=2.3cm] (emb) at (4.0,0) {};
\node at ($(emb.center)+(-7pt,0)$) {Embedding};
\coordinate (b0) at (5.63,0);
\node[attn, minimum width=3.6cm] (att) at (7.78,0) {};
\node[align=center] at ($(att.center)+(-14pt,0)$) {Attention / SSM\\[-1pt]{\scriptsize\itshape verify / draft pass}};
\coordinate (attm) at ($(att.east)+(-24pt,0)$);
\soloMask{attm}{0}{orange!75!black}
\node[sum] (s1) at (10.03,0) {$+$};
\coordinate (b1) at (10.38,0);
\node[mlp, minimum width=2.45cm] (mlp) at (11.855,0) {};
\node at ($(mlp.center)+(-7pt,0)$) {MLP / MoE};
\node[sum] (s2) at (13.53,0) {$+$};
\node[head, minimum width=2.0cm] (head) at (15.13,0) {};
\node at ($(head.center)+(-7pt,0)$) {LM head};
\node[soft, minimum width=1.35cm] (sm) at (17.105,0) {Softmax};
\node[lab, anchor=west] (out) at ($(sm.east)+(8pt,0)$) {$p$ (verify)};
\draw[flow] (in) -- (emb.west);
\draw[flow] (emb.east) -- (att.west);
\draw[flow] (att.east) -- (s1.west);
\draw[flow] (s1.east) -- (mlp.west);
\draw[flow] (mlp.east) -- (s2.west);
\draw[flow] (s2.east) -- (head.west);
\draw[flow] (head.east) -- (sm.west);
\draw[flow] (sm.east) -- (out.west);
\draw[res] (b0) -- ++(0,0.6) -| (s1.north);
\draw[res] (b1) -- ++(0,0.6) -| (s2.north);
\foreach \b in {emb, att, mlp, head} {\node[anchor=east] at ($(\b.east)+(-4pt,0)$) {\frozenicon};}
\node[lora, minimum width=3.6cm] (lo) at (7.78,-1.0) {};
\node[align=center] at ($(lo.center)+(-13pt,0)$) {LoRA\\[-1pt]{\scriptsize\itshape draft pass only}};
\node[anchor=east] at ($(lo.east)+(-4pt,0)$) {\trainicon};
\coordinate (lom) at ($(lo.east)+(-24pt,0)$);
\soloMask{lom}{1}{red!60!black}
\draw[lflow] (b0) |- (lo.west);
\draw[lflow] (lo.east) -| (s1.south);
\node[lora, minimum width=3.0cm] (tr) at (16.23,-1.0) {};
\node[align=center] at ($(tr.center)+(-8pt,0)$) {LiteTree\\[-1pt]{\scriptsize\itshape draft pass only}};
\node[anchor=east] at ($(tr.east)+(-4pt,0)$) {\trainicon};
\draw[lflow] (sm.south) -- node[lab, right, text=red!60!black] {$q$} (sm.south |- tr.north);
\node[lab, anchor=west] (tro) at ($(tr.east)+(8pt,0)$) {draft tree};
\draw[lflow] (tr.east) -- (tro.west);
\draw[key] (-0.05,-1.58) rectangle (4.95,-0.6);
\coordinate (kc) at (0.25,-0.86);
\soloMask{kc}{0}{black!55}
\node[anchor=west, font=\scriptsize] at ($(kc)+(9pt,0)$) {causal mask};
\coordinate (kb) at (0.25,-1.32);
\soloMask{kb}{1}{black!55}
\node[anchor=west, font=\scriptsize] at ($(kb)+(9pt,0)$) {bidirectional mask};
\node[anchor=west, font=\scriptsize] at (3.2,-0.86) {\frozenicon\; frozen};
\node[anchor=west, font=\scriptsize] at (3.2,-1.32) {\trainicon\; trained};
\end{tikzpicture}

%% file: Figure/training_tikz.tex
\providecommand{\frozenicon}{{\color{cyan!60!black}\faSnowflake}}%
\providecommand{\trainicon}{{\color{orange!90!red}\faFire}}%
\def\trMask#1#2#3{%
  \begin{scope}[shift={($(#1)+(-5.6pt,-5.6pt)$)}, x=2.8pt, y=2.8pt]%
    \foreach \r in {0,...,3} {\foreach \c in {0,...,3} {%
      \pgfmathtruncatemacro{\on}{(#2==1) || (\c<=\r)}%
      \ifnum\on=1 \fill[#3] (\c+0.12,3-\r+0.12) rectangle ++(0.76,0.76);%
      \else \fill[white] (\c+0.12,3-\r+0.12) rectangle ++(0.76,0.76);\fi%
    }}%
    \draw[black!60, line width=0.3pt] (0,0) rectangle (4,4);%
  \end{scope}}%
\begin{tikzpicture}[
  font=\sffamily\footnotesize,
  >={Stealth[length=5pt]},
  card/.style={draw=black!80, line width=0.7pt, rounded corners=5pt, fill=white},
  title/.style={font=\sffamily\footnotesize\bfseries, anchor=north},
  body/.style={font=\sffamily\scriptsize, align=center},
  note/.style={font=\sffamily\tiny, text=black!60, align=center},
  tok/.style={draw, rounded corners=1pt, minimum size=0.36cm, inner sep=0pt, line width=0.5pt},
  tprompt/.style={tok, draw=black!45, fill=black!12},
  tgen/.style={tok, draw=yellow!60!black, fill=yellow!35},
  tpend/.style={tok, draw=blue!55, fill=blue!12},
  tdraft/.style={tok, draw=green!45!black, fill=green!20},
  tnext/.style={tok, draw=black!35, dashed, fill=white},
  flowarrow/.style={->, line width=0.9pt, black!75},
  grad/.style={->, line width=1pt, orange!85!red, densely dashed},
]
\def\topk#1#2#3#4#5#6{%
  \foreach \h [count=\i from 0] in {#3,#4,#5,#6} {\fill[red!55] ($(cg)+({#1+\i*0.085-0.15},#2)$) rectangle ++(0.065,\h);}}
\def\hdr#1#2{%
  \begin{scope}
    \clip[rounded corners=5pt] (#1.south west) rectangle (#1.north east);
    \fill[#2] ($(#1.north west)+(0,-0.5cm)$) rectangle (#1.north east);
  \end{scope}
  \draw[black!80, line width=0.7pt] ($(#1.north west)+(0,-0.5cm)$) -- ($(#1.north east)+(0,-0.5cm)$);
  \draw[black!80, line width=0.7pt, rounded corners=5pt] (#1.south west) rectangle (#1.north east);}
\draw[black!40, dashed, line width=0.7pt, rounded corners=8pt, fill=black!2] (0.2,-0.4) rectangle (15.25,4.45);
\node[font=\sffamily\tiny\bfseries, text=black!55, anchor=south east] at (15.1,0.42) {ONE TRAINING STEP};
\node[note, anchor=north east, align=right] at (15.1,0.4) {the decoding loop runs inside\\training, block by block};
\begin{scope}[shift={(0.75,5.55)}]
  \fill[yellow!22] (-0.6,-0.55) rectangle (0.6,0.45);
  \fill[yellow!22] (0,-0.55) ellipse (0.6 and 0.16);
  \draw[black!75, line width=0.7pt] (-0.6,0.45) -- (-0.6,-0.55) arc (180:360:0.6 and 0.16) -- (0.6,0.45);
  \draw[black!75, line width=0.5pt] (-0.6,0.12) arc (180:360:0.6 and 0.16);
  \draw[black!75, line width=0.5pt] (-0.6,-0.21) arc (180:360:0.6 and 0.16);
  \draw[black!75, line width=0.7pt, fill=yellow!45] (0,0.45) ellipse (0.6 and 0.16);
\end{scope}
\node[font=\sffamily\footnotesize\bfseries, anchor=south] at (0.75,6.2) {PROMPTS};
\node[note, anchor=north] at (0.75,4.8) {post-training prompts};
\foreach \i in {0,...,3} {\node[tprompt] (p\i) at ({2.55+0.44*\i},5.55) {};}
\foreach \i in {0,...,12} {\node[tgen] (g\i) at ({4.45+0.44*\i},5.55) {};}
\foreach \i in {0,...,3} {\node[tnext] (n\i) at ({10.33+0.44*\i},5.55) {};}
\node[note, anchor=south] at ($(p0.north)!0.5!(p3.north)+(0,2pt)$) {prompt};
\node[note, anchor=south] at ($(g0.north)!0.5!(g12.north)+(0,2pt)$) {generated on the fly by the loop};
\node[note, anchor=south] at ($(n0.north)!0.5!(n3.north)+(0,2pt)$) {next block};
\draw[flowarrow] (1.4,5.55) -- (p0.west);
\node[card, minimum width=3.2cm, minimum height=1.75cm] (dr) at (3.55,3.15) {};
\hdr{dr}{blue!13}
\node[title] at ($(dr.north)+(0,-3pt)$) {DRAFT};
\node[body, anchor=north west, align=left] at ($(dr.north west)+(5pt,-0.6cm)$) {frozen target \frozenicon\\+ LoRA \trainicon\\bidirectional block};
\coordinate (drm) at ($(dr.south east)+(-14pt,13pt)$);
\trMask{drm}{1}{blue!55}
\node[card, minimum width=3.2cm, minimum height=1.75cm] (vf) at (9.35,3.15) {};
\hdr{vf}{red!13}
\node[title] at ($(vf.north)+(0,-3pt)$) {VERIFY};
\node[body, anchor=north west, align=left] at ($(vf.north west)+(5pt,-0.6cm)$) {frozen target \frozenicon\\no gradient\\causal};
\coordinate (vfm) at ($(vf.south east)+(-14pt,13pt)$);
\trMask{vfm}{0}{red!60}
\node[card, minimum width=2.6cm, minimum height=1.75cm] (cm) at (13.55,3.15) {};
\hdr{cm}{yellow!35}
\node[title] at ($(cm.north)+(0,-3pt)$) {COMMIT};
\node[body, anchor=north] at ($(cm.north)+(0,-0.6cm)$) {accepted + bonus\\tokens extend\\the sequence};
\draw[black!75, line width=0.9pt] (6.05,5.33) -- (6.05,4.62);
\draw[black!75, line width=0.9pt] (dr.north |- 0,4.62) -- (vf.north |- 0,4.62);
\draw[flowarrow] (dr.north |- 0,4.62) -- (dr.north);
\draw[flowarrow] (vf.north |- 0,4.62) -- (vf.north);
\node[note, anchor=west] at (6.1,4.98) {prefix KV, read by both passes};
\draw[->, line width=0.9pt, red!60!black] (cm.north) |- ($(n3.east)+(2pt,0)$);
\node[note, text=red!60!black, anchor=west] at ($(cm.north)+(2pt,0.62)$) {append};
\draw[flowarrow] ($(dr.east)+(0,0.45)$) -- node[note, above] {draft} ($(vf.west)+(0,0.45)$);
\draw[->, line width=0.9pt, red!60!black, densely dashed] ($(vf.west)+(0,-0.3)$) -- ($(dr.east)+(0,-0.3)$);
\coordinate (cg) at ($(dr.east)!0.5!(vf.west)+(0,-0.3)$);
\node[draw=red!60!black, densely dashed, fill=white, rounded corners=2pt, minimum width=1.45cm, minimum height=0.46cm,
      line width=0.6pt] at (cg) {};
\topk{-0.45}{-0.16}{0.26}{0.12}{0.07}{0.04}
\topk{0}{-0.16}{0.20}{0.16}{0.06}{0.03}
\topk{0.45}{-0.16}{0.28}{0.08}{0.05}{0.03}
\node[note, text=red!60!black, anchor=south] at ($(cg)+(0,0.26)$) {verifier top-$k$ per token};
\node[note, text=red!60!black, anchor=north] at ($(cg)+(0,-0.26)$) {initializes the next draft\\as soft tokens};
\draw[flowarrow] (vf.east) -- node[note, above] {verified} (cm.west);
\node[card, minimum width=9.0cm, minimum height=1.6cm] (ls) at (6.45,0.55) {};
\hdr{ls}{orange!16}
\node[title] at ($(ls.north)+(0,-3pt)$) {LOSS};
\node[font=\scriptsize, anchor=north] at ($(ls.north)+(0,-0.55cm)$)
  {$\mathcal{L} = \lambda_{\mathrm{TV}}\, \mathcal{L}_{\mathrm{EL}} + \sum_{j \in \mathcal{A}} e^{-\gamma j}\, \lambda_{\mathrm{CE}}\, \mathrm{CE}(p_j, q_j)$};
\node[note, anchor=north] at ($(ls.north)+(0,-1.12cm)$) {$\mathcal{A}$: the accepted prefix and the first rejected position of the block};
\draw[flowarrow] (dr.south) -- node[note, right] {$q_j$} (dr.south |- ls.north);
\draw[flowarrow] (vf.south) -- node[note, right] {$p_j$} (vf.south |- ls.north);
\draw[grad] (ls.west) -| ($(dr.west)+(-0.45,0)$) -- (dr.west);
\node[note, anchor=east, text=orange!75!red, align=right] at ($(dr.west)+(-0.5,-0.85)$) {gradient\\to the LoRA\\only \trainicon};
\end{tikzpicture}

%% file: tables/tab_onepass.tex
\begin{table}[!htb]
\centering
\caption{One-pass against two-pass \METHOD at temperature~1 for the two targets with an adapter trained in the one-pass schedule: mean speedup over AR on the main sets (DGX Spark: 16K, 32K, and 128K) and the ratio of the two. Per-set values are in Tables~\ref{tab:main}, \ref{tab:gb300}, and~\ref{tab:spark}. Gemma-4-31B on DGX Spark: both schedules without LiteTree, so its one-pass mean differs from Table~\ref{tab:spark}.}
\label{tab:onepass}
\footnotesize
\begin{tabular}{@{}llccc@{}}
\toprule
Target & GPU & Two-pass & One-pass & One-pass / two-pass \\
\midrule
Qwen3.8-27B & RTX & 3.07 & 3.15 & 1.03 \\
 & GB300 & 2.45 & 3.51 & 1.43 \\
 & DGX Spark & 3.32 & 3.65 & 1.10 \\
\midrule
Gemma-4-31B & RTX & 2.82 & 2.98 & 1.06 \\
 & GB300 & 3.26 & 3.50 & 1.07 \\
 & DGX Spark & 2.72 & 3.66 & 1.34 \\
\bottomrule
\end{tabular}
\end{table}

%% file: sec_train_abl.tex
\subsection{Training recipe}
\label{sec:train_abl}

\begin{figure}[t]
\centering
\includegraphics[width=\linewidth]{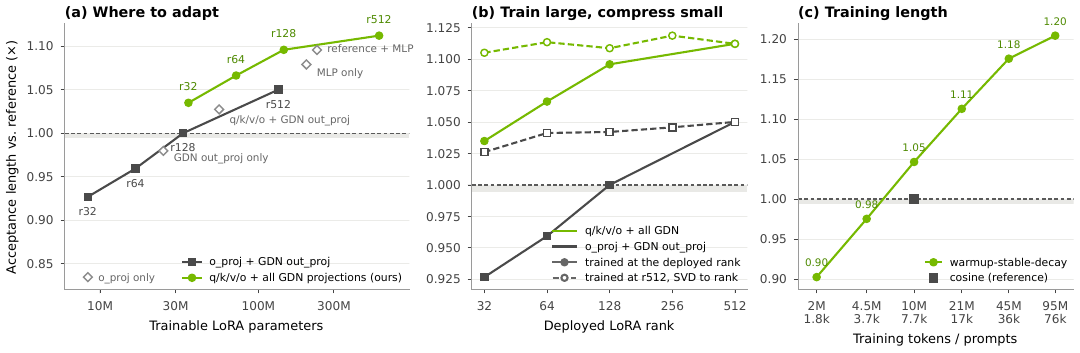}
\vspace{-0.4em}
\caption{Training ablations on Qwen3.5-9B, pooled over Coding and 16K, both temperatures, and both thinking modes: paired geometric-mean accepted length relative to the reference recipe ($W_o$ and the GDN output projection at rank 128, TV + CE, verifier carry, 4K steps); shaded: three reference seeds. (a) Placement and rank. (b) Training at rank 512 and compressing by SVD. (c) Training length in generated tokens (second line: prompts), each point fully decayed.}
\label{fig:train_abl}
\end{figure}

\noindent\textbf{Setup.}
Each ablation changes a single factor of a reference recipe on Qwen3.5-9B; we report the paired geometric-mean ratio of the per-prompt accepted length against the reference, whose three seeds agree to within 1.1\%, and report a difference only when it leaves this band (details: App.~\ref{app:train_abl}).

\noindent\textbf{Where to adapt.}
Placement is the largest single factor (Fig.~\ref{fig:train_abl}a). Adapting all attention and GDN projections improves acceptance by 9.6\% over the reference placement at the same rank, and at rank 32 (36M parameters) it already gains 3.5\%, close to quadrupling the rank of the reference placement (134M parameters, +5.0\%): where the adapter sits matters more than how many parameters it has.

\noindent\textbf{Train large, compress small.}
Training at rank 512 and truncating each update by SVD beats training at the deployed rank at every rank, most at the smallest ones (Fig.~\ref{fig:train_abl}b): at rank 32 the compressed wide adapter retains +10.5\%, against +3.5\% when trained at rank 32. The served rank can therefore be chosen by draft cost alone; Qwen3.8 and Gemma-4-26B keep their speed within 1\% at rank 128 (App.~\ref{app:deploy}).

\noindent\textbf{Training objective design.}
TV and CE training objectives are complementary (CE alone $-$5.4\%, TV alone $-$5.1\%), the EL loss improves on their combination by 2.9\% in the full recipe, KL-based objectives remain 3.4\% to 9.6\% behind, and supervising the rejected tail of each block costs 27.8\% (Table~\ref{tab:train_abl}). Carrying the verifier's soft top-8 predictions into the next block adds 3.3\%, reasoning traces add 3.5\% when thinking is enabled, and greedy verifier continuations add 2.5\% over temperature-1 ones.

\noindent\textbf{Training length.}
Eight times the reference budget yields +20.4\% (Fig.~\ref{fig:train_abl}c), and at equal length a warmup-stable-decay schedule beats cosine decay by 4.6\%.

%% file: sec_infer_abl.tex
\subsection{Inference and serving}
\label{sec:infer_abl}

\begin{figure}[!t]
\centering
\includegraphics[width=\linewidth]{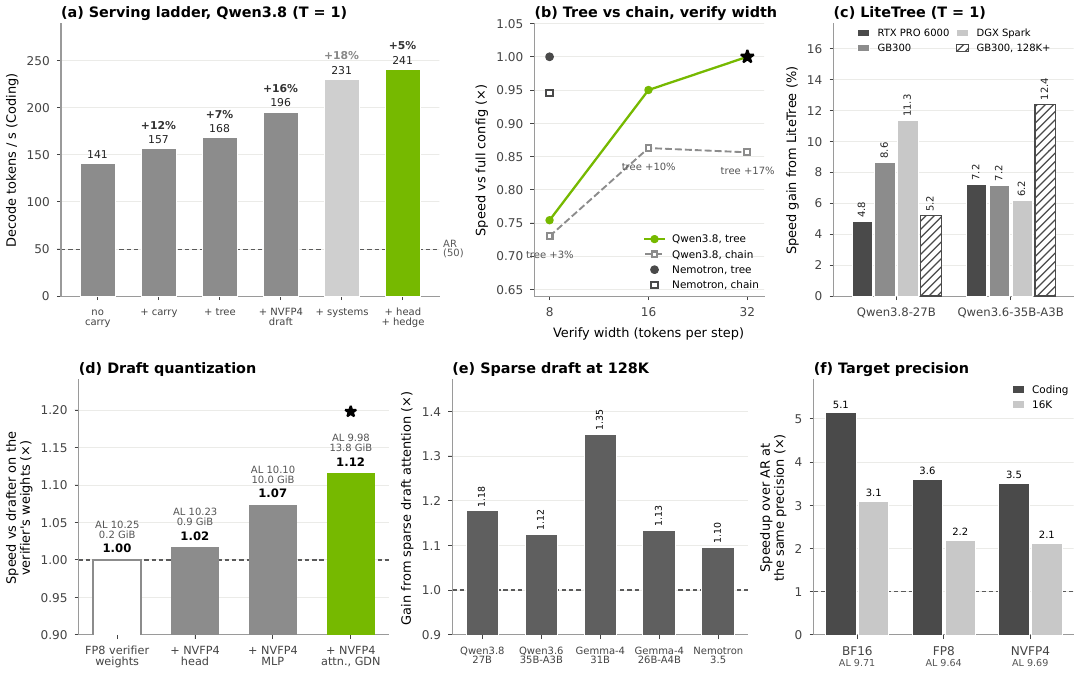}
\vspace{-0.4em}
\caption{Inference ablations on RTX (greedy unless noted; Qwen3.8 on its FP8 checkpoint; green and stars: the configuration of Table~\ref{tab:main}). (a) Qwen3.8 decode speed on Coding at temperature~1 as the components are added one at a time (light gray: systems optimizations; dashed: AR). (b) Tree against chain over the verification width. (c) Speed gained by LiteTree at temperature~1 (hatched: 150 prompts of 131K to 191K tokens). (d) Draft-only NVFP4 copies (labels: AL, draft memory). (e) Sparse draft attention at 128K. (f) Target precision with one adapter (GB300).}
\label{fig:infer_abl}
\end{figure}

We disable the serving choices of \METHOD one at a time in the Table~\ref{tab:main} configuration without LiteTree, decoding Coding and 16K greedily on RTX, on Qwen3.8 (dense, hybrid GDN attention, FP8) and Nemotron-3.5 (hybrid Mamba with MoE layers) (Fig.~\ref{fig:infer_abl}; all results: Table~\ref{tab:infer_abl}, App.~\ref{app:infer_abl}). Fig.~\ref{fig:infer_abl}a instead adds the components one at a time on Qwen3.8 at temperature~1. A plain 32-token chain without carry reaches 58\% of the speed of the full configuration on Coding. On this chain, the verifier's carry adds 12\%; the tree then adds 7\%, the NVFP4 draft copies 16\%, systems optimizations that leave the output unchanged (fused draft kernels, faster tree convolutions, pipelining the two passes) 18\%, and LiteTree (the tree head with its hedge) 5\%.

\noindent\textbf{Tree verification.}
At the same verification width, a tree is faster than a chain by 3\% at 8 tokens, 10\% at 16, and 17\% at 32 (Fig.~\ref{fig:infer_abl}b), since a wider tree spends its additional tokens on alternatives near the root; for Nemotron-3.5, an 8-node tree adds 6\% over an 8-token chain.

\input{sec_head_abl.tex}

\noindent\textbf{Draft and target precision.}
Since the drafter shares the weights of the verifier, its linear layers can read separate low-precision copies while verification stays exact: draft-only NVFP4 copies make FP8 Qwen3.8 12\% faster for 13.6 GiB of memory (Fig.~\ref{fig:infer_abl}d), and FP8 copies of the draft attention make Nemotron-3.5, whose draft cost is dominated by expert reads, 5\% faster. Applying the adapter at runtime instead of merging it costs no speed on Qwen3.8 and 3\% on Nemotron-3.5. The same adapter keeps its accepted length when Qwen3.8 is served at BF16, FP8, or NVFP4, while its speedup over AR grows from 2.72 at NVFP4 to 3.99 at BF16 (Fig.~\ref{fig:infer_abl}f), because AR decoding slows with the bytes it reads per token far more than \METHOD does.

\noindent\textbf{Long context.}
At 128K, restricting the draft attention to a sparse subset of the prefix raises throughput on six targets, from 8\% on DiffusionGemma to 35\% on Gemma-4-31B (Fig.~\ref{fig:infer_abl}e); at 32K it is worth 5\% on Qwen3.8 and 10\% on Gemma-4-31B, and less than 2\% on the four MoE targets.

\noindent\textbf{Carry, routing, and systems.}
Carrying the verifier's soft top-8 distribution into the next block adds 2 to 3\% to the accepted length, and sharing one top-6 expert set per block in the MoE drafter of Nemotron-3.5 is a net gain of 17\% (Table~\ref{tab:infer_abl}). Systems optimizations that leave the output unchanged, such as preparing the next draft while the current block is verified, add a further 6 to 24\%. Every method in Table~\ref{tab:main} uses its faster lossless rule: sample-and-match is 2 to 5\% faster than rejection sampling for \METHOD on Qwen3.8, whereas rejection sampling is 9\% faster for DFlash2.

%% file: sec_head_abl.tex
\noindent\textbf{LiteTree.}\label{sec:head_abl}
LiteTree (Sec.~\ref{sec:head}) is measured on five targets and three GPUs at temperature~1 (Fig.~\ref{fig:infer_abl}c; per GPU in App.~\ref{app:head}). Averaged over the main sets, it raises the accepted length of the two-pass targets by 1 to 12\% and their decode speed by 2 to 11\%, since it changes only which nodes are verified; it also makes the reasoning cells (GPQA, LCB) 3 to 13\% faster and agentic prompts of 131K to 191K tokens 5 to 12\% faster.

%% file: appendix_extra.tex
\makeatletter
\setlength{\@fptop}{0pt}\setlength{\@fpsep}{14pt plus 4pt}\setlength{\@fpbot}{0pt plus 1fil}\renewcommand{\floatpagefraction}{0.8}
\makeatother

\section{Method details}
\label{app:method}

\subsection{Two-pass decoding schedule}
\label{app:schedules}

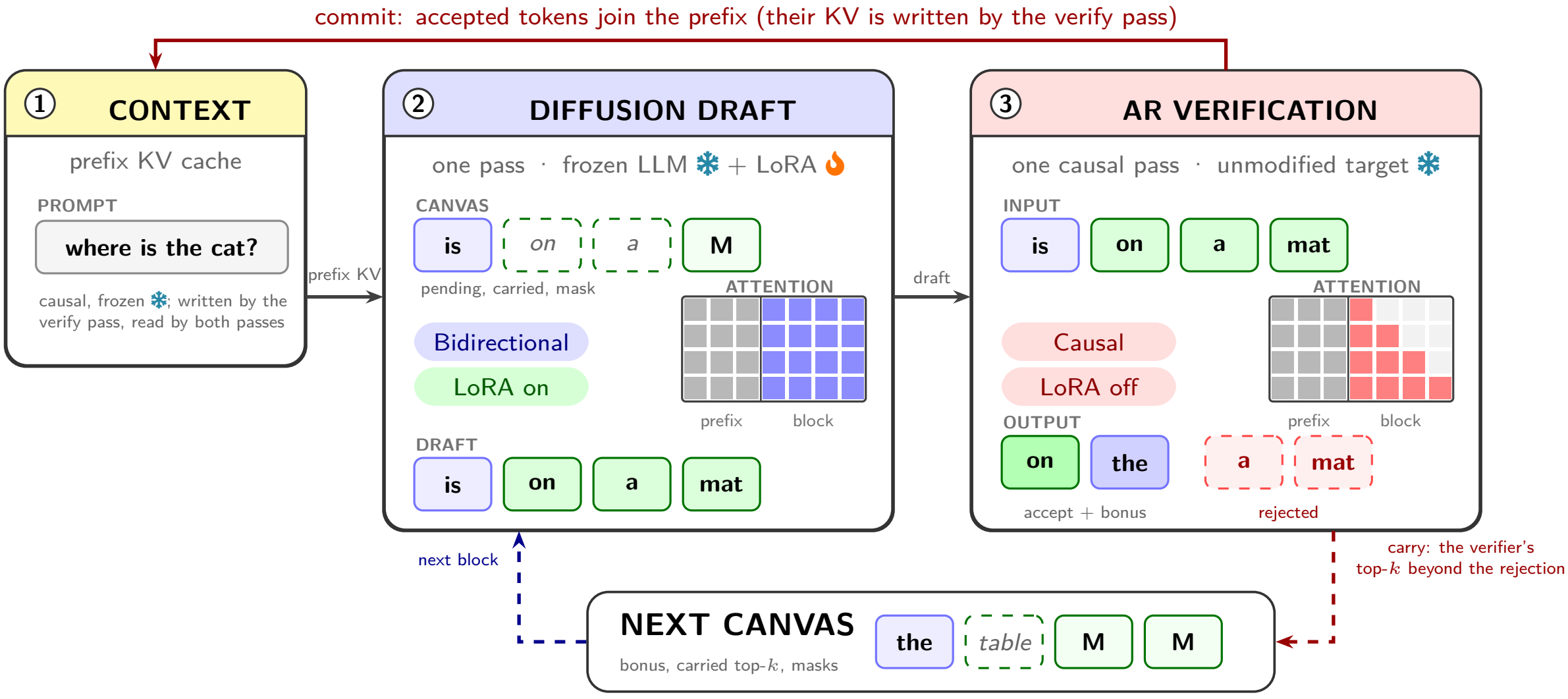
\begin{figure}[!htb]
\centering
\begin{adjustbox}{max width=\linewidth}\input{Figure/diffusion_loop_tikz.tex}\end{adjustbox}
\vspace{-0.4em}
\caption{Two-pass decoding loop. (1)~Both passes read the prefix KV cache. (2)~The draft pass (LoRA on) denoises the pending token, the carried soft tokens, and mask tokens bidirectionally. (3)~The target verifies the draft causally, commits the accepted prefix and a bonus token, and its top-$k$ beyond the rejection seeds the next draft.}
\label{fig:loop}
\vspace{-0.6em}
\end{figure}

Figure~\ref{fig:loop} shows the two-pass schedule of Fig.~\ref{fig:teaser} on an example.

\subsection{LiteTree: tree head and hedge}
\label{app:head_form}
\begin{figure}[!htb]
\centering
\begin{adjustbox}{max width=\linewidth}\input{Figure/tree_head_tikz.tex}\end{adjustbox}
\vspace{-0.4em}
\caption{LiteTree on an illustrative example (depth $j$: the $j$-th token after the pending token). (1)~One draft pass gives one candidate list per depth. (2)~The head re-ranks it per parent (Eq.~\ref{eq:head}). (3)~The hedge mixes in a copy tilted by the verifier's sampling noise. (4)~A best-first tree on the hedged scores is verified by sample-and-match, so the output stays exact.}
\label{fig:head}
\vspace{-0.6em}
\end{figure}
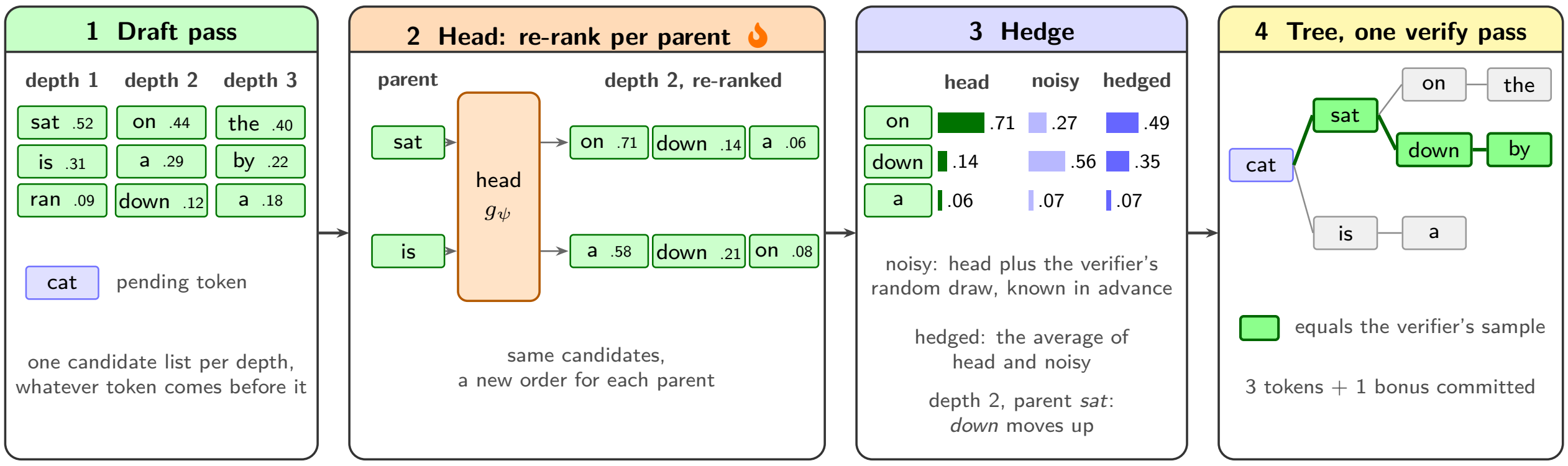

All heads share the form below (Fig.~\ref{fig:head}). The one-pass Qwen3.8 head differs in three points: it ranks 8 candidates, uses a rank-256 match, and is trained jointly with its adapter.

\input{sec_head_form.tex}

\noindent\textbf{Training the head.} The head is trained on trees logged while serving \METHOD at batch size one and temperature~1 on the adapter's training prompts and, for most heads, on prompts of 16K to 128K tokens from the same corpora, never on benchmark prompts. For every draft step the logs keep the drafter's top-20 candidates and log-probabilities at every position, its final hidden states, the served tree, and the verifier's top-64 log-probabilities at every node. The loss weights each served node $n$ by the probability that sample-and-match reaches it:
\begin{equation}
\mathcal{L}_{\text{head}}(\psi) = \frac{\sum_n w_n\, \mathrm{CE}\big(p_n, \exp S_{d(n)+1}(\cdot \mid s_n)\big)}{\sum_n w_n}, \qquad w_n = \prod_{k \in \mathrm{path}(n)} p_{\mathrm{pa}(k)}(x_k).
\label{eq:headloss}
\end{equation}
where the target $p_n$ is the distribution that sample-and-match draws from (the verifier's top-$k$ 20 and top-$p$ 0.95, renormalized), restricted to the 20 candidates of the next position, with one class for the mass outside them. Every node of the served tree is supervised, not only the accepted path. Table~\ref{tab:head_train} lists the terms of Eq.~\ref{eq:head_full} and the training settings.

\begin{table}[!htb]
\centering
\footnotesize
\caption{LiteTree head: terms of Eq.~\ref{eq:head_full} and training settings.}
\label{tab:head_train}
\begin{tabular}{@{}lp{0.74\linewidth}@{}}
\toprule
Bias $b$ & one-hidden-layer MLP (width 512) over the log-probabilities of positions $j$ and $j{-}1$, the depth, the rank of the parent and its position among the candidates, and a 32-dimensional projection of $h_j$ \\
Match $m$ & rank-512 bilinear term between the embeddings of the parent and of the candidate $c$, modulated by $h_j$; smaller per-token terms are added to the score \\
Initialization & every learned term starts at zero, so the untrained head reproduces the drafter's ranking \\
Optimizer & AdamW, $\beta = (0.9, 0.98)$, weight decay 0.03, weight averaging \\
Learning rate & $3{\times}10^{-4}$ ($6{\times}10^{-5}$ for the projections of $h_j$ and of the embeddings), 500 warm-up steps, cosine schedule \\
Batch and data & batches of 128 logged draft steps; 131K to 400K logged draft steps in total \\
Stopping & early stopping on the accepted length that a replay of held-out logs reaches with the head's trees; 5 to 12 epochs, 8 to 20 minutes on one GPU \\
\bottomrule
\end{tabular}
\end{table}

\subsection{Block-shared expert routing}
\label{app:routing}
With native routing every row of a draft block picks its own top-$k$ experts, and the layer reads their union. With block-shared routing the drafter instead passes each MoE layer with one set $\mathcal{S}$ of $K_e$ experts for all rows of the block. With $\rho_{i,e}$ the router probability of expert $e$ at row $i$ and $b_e$ the router's bias,
\begin{equation}
s_e = \frac{\sum_{i} \nu_i\, \rho_{i,e}}{\sum_{i} \nu_i} + b_e + \delta_e, \qquad
\mathcal{S} = \operatorname*{top\text{-}\mathit{K_e}}_{e}\; s_e, \qquad
\tilde\rho_{i,e} = \frac{\rho_{i,e}^{\,\eta}}{\sum_{e' \in \mathcal{S}} \rho_{i,e'}^{\,\eta}} \quad (e \in \mathcal{S}),
\label{eq:shared}
\end{equation}
and row $i$ mixes the experts of $\mathcal{S}$ with the gates $\tilde\rho_{i,e}$ ($\eta{=}0.8$); the bias enters the selection only. The weights $\nu_i$ fall with the depth of the row (for a block of 8: 0 for the pending token, then 10, 8, 7, 6, 5, 4, and 3 for the seven draft rows), since acceptance is prefix-cumulative and an early row is worth more than a late one. The reserve $\delta_e$ lets the first rows keep their own experts whatever the pool prefers: the top-2 experts of the first draft row, the top-2 of the pending token, and the top-1 of the second and of the third draft row enter $\mathcal{S}$ first, and the pool fills the places that remain. With $K_e{=}6$, a block of 8 rows reads as many experts as one AR step (cost and gain: App.~\ref{app:infer_abl}).

\subsection{Comparison of drafting methods}
\label{app:compare}
Table~\ref{tab:features} compares what each method adds to the target and which acceptance levers it has.

\begin{table}[!tb]
\centering
\scriptsize
\setlength{\tabcolsep}{3pt}
\caption{Drafting methods. Extra state: cache or recurrent state kept for the drafter; passes: forward passes per block (drafter + verifier). All are exact except Medusa with typical acceptance and TiDAR when it verifies against its diffusion logits. $\dagger$: measured by us.}
\label{tab:features}
\newcolumntype{L}[1]{>{\raggedright\arraybackslash}p{#1}}
\begin{tabular}{@{}L{1.8cm}L{6.4cm}L{1.6cm}L{1.5cm}L{1.6cm}L{2.5cm}@{}}
\toprule
Method & Drafter and added parameters & Extra state & Passes / block & Carry / tree & Targets shown \\
\midrule
Medusa~\cite{cai2024medusa} & $k$ prediction heads on the last hidden state; heads only & none & 1 & no / yes & dense $\le$33B \\
EAGLE-3~\cite{li2025eagle} & one-layer AR drafter fed with fused target features; 0.4--1.6B (released drafters) & own KV & $K$ + 1 & no / yes & dense $\le$70B \\
MTP~\cite{gloeckle2024better,deepseekai2024deepseekv3technicalreport} & one MTP layer reused for every draft step (Qwen; DeepSeek-V3 trains one per future token); for Gemma-4 a 4-layer assistant drafter, 420M$^\dagger$ for Gemma-4-26B & own KV (Gemma-4: the target's) & $K$ + 1 & no / no & dense, MoE \\
DFlash~\cite{chen2026dflash} & 5-layer block-diffusion drafter on target features; 430M$^\dagger$ for Gemma-4-26B & own KV & 1 + 1 & no / via~\cite{ringel2026block} & dense, MoE, hybrid $\le$120B \\
DSpark~\cite{cheng2026dspark} & DFlash backbone (5 layers; 6 in the Nemotron-3.5 release) with a low-rank Markov head and confidence-scheduled verification; 968M$^\dagger$ for Nemotron-3.5 & own KV & 1 + 1 & no / no & dense $\le$14B, MoE (DeepSeek-V4) \\
DFlow~\cite{zhang2026dflow} & block-diffusion drafter that carries the verifier's hidden states of the rejected suffix & own KV & 1 + 1 & yes (external) / no & dense $\le$8B \\
Gated MT-LoRA~\cite{samragh2025your} & gated LoRA, mask tokens, and a sampler head on the target; LoRA kept live & none & 1 + $K$ sampler steps & no / no & dense 8B \\
Uno~\cite{sahoo2026uno} & diffusion-distilled gated LoRA (rank 128) on every weight matrix of a frozen AR model; 0.35B on Qwen3-8B & none & 1 + 1 & no / yes & dense 8B \\
Orthrus~\cite{nguyen2026orthrus} & second set of query, key, and value projections per layer; 16\% of the model & none (shared KV) & 1 + 1 & no / no & dense $\le$8B \\
TiDAR~\cite{liu2025tidar} & diffusion drafting and AR verification in one model; all weights trained & none & 1 (draft + verify) & no / no & dense 1.5--8B \\
NLD~\cite{fu2026nld} & joint AR+diffusion pretraining; optional drafting LoRA (rank 128 on $W_o$) & none & 1 + 1, or 1 (quadratic) & no / no & dense 3--14B \\
\midrule
\METHOD (ours) & LoRA on the attention and recurrent-layer projections of the frozen target (92--402M as served, rank 128 to 336), baked or applied at runtime; lossy draft pass & none & 1 + 1, or 1 (one-pass) & yes (verifier) / yes & dense $\le$31B, MoE $\le$35B, hybrid (GDN, Mamba), looped, diffusion-trained \\
\bottomrule
\end{tabular}
\end{table}

\FloatBarrier
\section{Evaluation protocol}
\label{app:eval_protocol}

\noindent\textbf{Targets and hardware.}
Six of the seven targets span dense, mixture-of-experts (MoE), hybrid, and
diffusion-trained architectures~\cite{yang2025qwen3,gemma2026gemma4,diffusiongemma2026,nvidia2025nemotron3nano}.
Qwen3.8-27B has 16 attention and 48 GDN layers. Qwen3.6-35B-A3B has
10 attention and 30 GDN layers and routes each token to 8 of 256 experts.
The Gemma targets are the dense Gemma-4-31B, Gemma-4-26B-A4B, and its
diffusion-trained counterpart, DiffusionGemma-26B-A4B. Gemma-4-26B-A4B
routes to 8 of 128 experts alongside a dense MLP. Nemotron-3.5-Lightning-30B-A3B
is a Mamba--attention hybrid with top-6 routing over 128 experts and a
shared expert. Table~\ref{tab:main} gives the target precisions, including
NVFP4 weights for Qwen3.8 and Gemma-4-31B, and NVFP4 experts
for the MoE targets. We benchmark an RTX PRO~6000 Blackwell Max-Q, one
GB300 GPU in a DGX Station, and a DGX Spark (GB10). AR throughput ranges
from 10 to 710 tokens/s across the evaluated targets and platforms. The seventh target, the looped Inkling-2-Mini~\cite{inkling2mini}, is described in Sec.~\ref{sec:looped}.

\noindent\textbf{Datasets and sampling.}
Qual contains 713 single-turn prompts across 11 categories from the
SPEED-Bench qualitative split~\cite{abramovich2026speed}. The 16K and 32K
sets contain 72 and 150 prompts, respectively, from its throughput split,
with equal representation of low-, mixed-, and high-entropy categories.
The 128K set contains 30 agentic coding sessions from
DeepSWE~1.1~\cite{huang2026deepswe} (23) and Terminal-Bench~2.0~\cite{merrill2026terminalbench} (7),
taken from public agent trajectories~\cite{kaitchup2026deepswetraj,yoonholee2026tbtraj} and
truncated before a held-out step, with 131K--191K input tokens. The
reasoning sets are GPQA-Diamond~\cite{rein2023gpqa} (198 questions) and
LiveCodeBench~v6~\cite{jain2024livecodebench} (175 problems from
January--April 2025). Output limits are 1,024 tokens by default, 4,096
on 16K, and 8,192 with thinking enabled. We run each prompt once with
top-$p$ 0.95, top-$k$ 20, and seed 1234; a few cells pool two or three seeds, and AR is measured on a subset of the prompts of each set (2 to 30).

\noindent\textbf{Baselines and measurements.}
MTP uses the built-in Qwen layer or Google's Gemma-4 assistant drafter, which reads the target's KV cache. The native DiffusionGemma decoder samples from a different distribution than causal decoding. \METHOD verifies with the unmodified target and samples from the same distribution as the corresponding reference implementation. We compute throughput as generated tokens divided by decode time, excluding prefill, and speedup against AR on the same target, GPU, and dataset, and report geometric means over the main benchmark sets, excluding Qual on DGX Spark. Appendix~\ref{app:config} gives the SGLang~\cite{zheng2024sglang} serving configurations.

\FloatBarrier
\section{Detailed results}
\label{app:gpus}

\begin{figure}[!htb]
\centering
\includegraphics[width=0.9\linewidth]{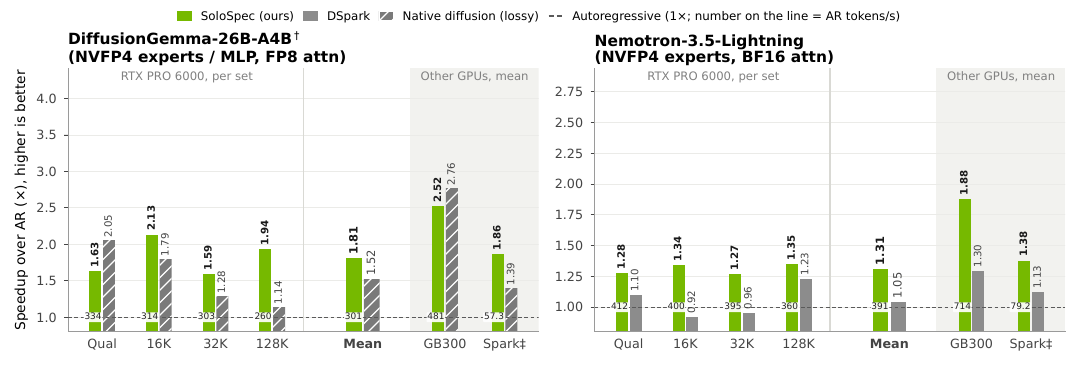}
\vspace{-0.4em}
\caption{Speedup over AR at temperature~1 for DiffusionGemma and Nemotron-3.5, as in Fig.~\ref{fig:main}: RTX per set and the geometric mean, then the GB300 and DGX Spark means (shaded). Hatched: DiffusionGemma's native, lossy decoder.}
\label{fig:main_all}
\end{figure}

\begin{figure}[!htb]
\centering
\includegraphics[width=\linewidth]{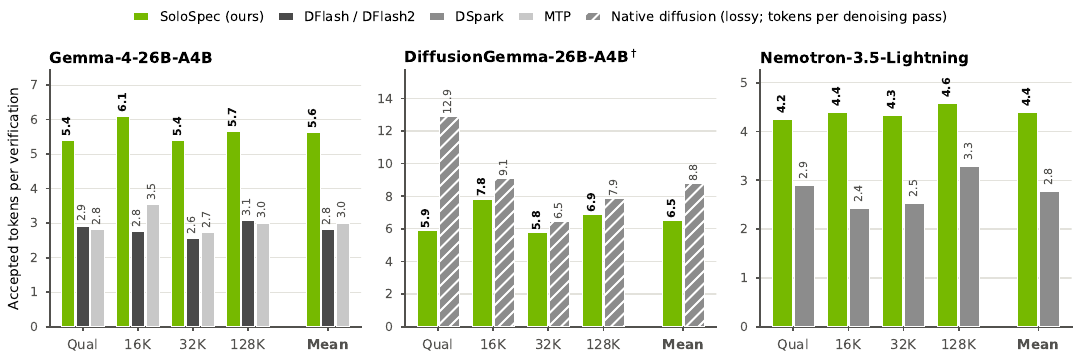}
\vspace{-0.4em}
\caption{Accepted length for Gemma-4-26B, DiffusionGemma, and Nemotron-3.5, as in Fig.~\ref{fig:main_al} (RTX, temperature~1). Hatched: DiffusionGemma's native decoder, in tokens per denoising pass.}
\label{fig:main_al_all}
\end{figure}

Table~\ref{tab:main} gives every method's speedup over AR per set on RTX, with the GB300 and DGX Spark means. Tables~\ref{tab:gb300} and~\ref{tab:spark} show the GB300 and DGX Spark cells behind those means, and Figs.~\ref{fig:main_all} and~\ref{fig:main_al_all} show the targets that Figs.~\ref{fig:main} and~\ref{fig:main_al} leave out.

\input{tables/tab_main.tex}
\input{tables/tab_gb300.tex}
\input{tables/tab_spark.tex}

\FloatBarrier
\subsection{Greedy decoding}
\label{app:t0}
With greedy decoding, \METHOD has the highest mean speedup of all methods on every target except Qwen3.6 on GB300, where MTP is close (1.51 against 1.46) (Table~\ref{tab:t0}). For Qwen3.8 the greedy cells use its FP8 checkpoint.

\input{tables/tab_t0.tex}

\FloatBarrier
\subsection{LiteTree gains per GPU}
\label{app:head}

Table~\ref{tab:head_abl} gives the change of decode speed and accepted length when LiteTree is added to the \METHOD configuration of each GPU, on the same sets, prompts, and seed (Fig.~\ref{fig:infer_abl}c plots the Qwen targets). The cells with LiteTree are those of Tables~\ref{tab:main}, \ref{tab:gb300}, and~\ref{tab:spark}; for Qwen3.8 both cells run its FP8 checkpoint, which those tables do not show, and for Qwen3.6 on RTX at 32K and 128K both cells run the earlier launch, without the kernel settings added for Table~\ref{tab:main}. Except for Qwen3.6, the two cells were measured in separate sessions, so the speed ratios include a session-to-session drift of about 2\%; the accepted lengths and the same-session 128K run do not.

\input{tables/tab_head_abl.tex}

Averaged over the main sets, the head also makes the one-pass schedule 1 to 3\% faster, and the hedge adds up to 3\% on top of the head where it is used (App.~\ref{app:config}). Trained at temperature~1, the head makes greedy decoding 7.6\% faster on Qwen3.8 (FP8) and 5.3\% faster on Gemma-4-31B (first 160 Qual prompts).

\subsection{Self-drafting models per set}
\label{app:selfdraft_sets}
Table~\ref{tab:selfdraft} lists the per-set results of the comparison with Clover and Uno (Sec.~\ref{sec:selfdraft}).

\input{tables/tab_selfdraft.tex}

\section{Adapters, training, and serving}
\label{app:config}
\label{app:train_detail}

\noindent\textbf{Training details.}
Online training supervises only the active set of Eq.~\ref{eq:loss}, the accepted prefix and the first rejected position, since later positions are conditioned on a continuation that the deployed loop never sees. Training uses blocks of $\BL{=}32$, a learning rate of $3{\times}10^{-5}$ to $10^{-4}$, and 10K to 70K steps (Qwen3.6: 260K, the last 71K with blocks of 16); Table~\ref{tab:adapters} lists the adapters. The Gemma-4-26B and Qwen3.6 adapters are trained under their served draft routing (Table~\ref{tab:config}), and no adapter sees the draft-only weight copies of Sec.~\ref{sec:lossy} during training. The verifier decodes the training continuations greedily, which our training study prefers to temperature-1 continuations (Table~\ref{tab:train_abl}); it uses temperature~0.6 only for targets whose greedy continuations fall into loops. Training prompts come from the Nemotron post-training dataset~\cite{nvidia2025nemotronpt2} and the Nemotron-Cascade-2 data~\cite{nvidia2026cascade2}, and the think-mix adapters enable thinking for half of the prompts.

\noindent\textbf{Deployment.}\label{app:deploy}
We serve each adapter merged into a second copy of the adapted projections, so the draft pass adds no FLOPs; the copy also carries the lower draft precision of Sec.~\ref{sec:lossy} (for the Gemma-4 MoE, the merged FP8 copy costs 1.13~GB, 5.9\% of the weights). Adapters trained at rank 512 ($\alpha{=}1024$) are compressed for serving by an SVD of their dense update, to the ranks of Table~\ref{tab:params}; this changes speed and accepted length by about 1\% or less at temperature~1 on Qual, 16K, and 32K (2\% for Qwen3.6). Qwen3.6 and Nemotron-3.5 are served at rank 256, since rank 128 would cost Qwen3.6 a further 2.5 to 3.4\% of speed and Nemotron-3.5 up to 4\% of its accepted length on 16K. All drafter sizes in the paper refer to the served ranks, and applying the adapter at runtime instead of merging it costs at most 3\% of decode speed (Sec.~\ref{sec:infer_abl}).

\input{tables/tab_params.tex}

\input{tables/tab_config.tex}

\FloatBarrier
\section{Ablation details}
\label{app:ablations}
Unless noted otherwise, the ablations evaluate the 71 coding prompts of Qual (Coding) and the 16K set, and every ratio is paired per prompt.

\subsection{Training recipe}
\label{app:train_abl}

\noindent\textbf{Setup.} \looseness=-1
Each arm is trained for 4,000 steps with 512 prompts in flight and evaluated on Coding and 16K under greedy and temperature-1 decoding, with thinking both enabled and disabled. We report the paired geometric-mean ratio of the per-prompt accepted length against the reference together with a 95\% bootstrap interval; three seeds of the reference agree to within 1.1\%, and we report a difference only when it leaves this band.

\input{tables/tab_train_abl_v2.tex}

\noindent\textbf{Placement.}
Adapting only the attention output projection loses 16.6\%. The wide placement helps most when the adapter is small: +11.7\% at rank 32, +9.6\% at rank 128, and +5.9\% at rank 512 (on Qwen3.8-27B, +2.4\% at rank 128). Its lead holds after SVD: at about 35M deployed parameters it reaches +10.5\%, against +4.2\% for the narrow placement.

\noindent\textbf{Training length.}
Each doubling of the training budget adds 5.6\%--6.4\% up to 45M tokens and 2.4\% from 45M to 95M (Fig.~\ref{fig:train_abl}c); the eightfold budget is 95M instead of 10M tokens, or 76K instead of 7.7K prompts.

\FloatBarrier
\subsection{Inference and serving}
\label{app:infer_abl}
\input{tables/tab_infer_abl_v2.tex}

Table~\ref{tab:infer_abl} lists every serving ablation of Sec.~\ref{sec:infer_abl}. All runs decode greedily over Coding and 16K with answers capped at 1,024 tokens, and every ratio is paired per prompt on the same GPU.

\noindent\textbf{Details.}
On Qwen3.8 (FP8 checkpoint; Fig.~\ref{fig:infer_abl}d), the draft-only NVFP4 copies add 2\% for the LM head, 6\% for the MLP, and 4\% for the attention and GDN projections, at 0.7, 9.1, and 3.8~GiB; on Nemotron-3.5, NVFP4 copies of the attention or of the Mamba projections lower the accepted length by 3\% each on Coding and gain nothing. At 128K, the gain of the sparse draft comes from the block cost, which falls by 9--22\% across the targets while the accepted length changes by at most 7\%. The systems step of Fig.~\ref{fig:infer_abl}a combines the fused GDN draft kernels, faster tree convolutions, and pipelining (+7, +2, and +6\% as geometric means over Coding and 16K, at temperature~1); within its last step, the hedge alone is within noise.

\FloatBarrier
\subsection{One-pass schedule with two-pass adapters}
\label{app:onepass}
\begin{figure}[!htb]
\centering
\includegraphics[width=0.82\linewidth]{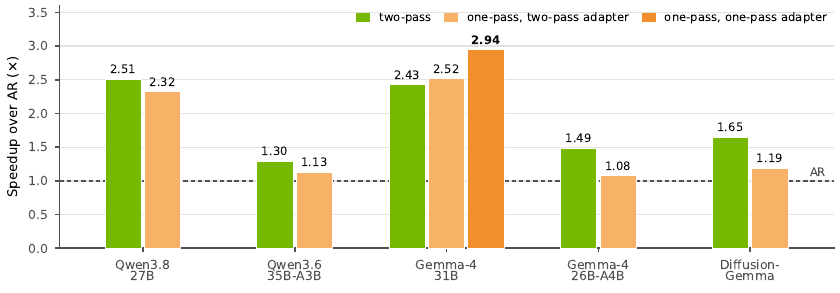}
\vspace{-0.4em}
\caption{Speedup over AR on RTX at temperature~1 (geometric mean over Qual, 16K, 32K, and 128K; no LiteTree): two-pass \METHOD, the one-pass schedule with the same two-pass adapter, and on Gemma-4-31B the one-pass schedule with the adapter trained in it.}
\label{fig:onepass_adapters}
\end{figure}

Figure~\ref{fig:onepass_adapters} runs the one-pass schedule of Sec.~\ref{sec:onepass} with the adapters trained for the two-pass loop and compares it with two-pass \METHOD with the same adapter, on RTX at temperature~1 over the full Qual, 16K, 32K, and 128K sets; neither schedule uses LiteTree. On Gemma-4-31B it also shows the adapter trained in the one-pass schedule (47.5K steps, without LiteTree), which is 15, 15, 17, and 21\% faster than the two-pass adapter in the same schedule on Qual, 16K, 32K, and 128K. For Qwen3.8-27B, the adapter trained in the one-pass schedule is compared with two passes in Table~\ref{tab:onepass}.

%% file: Figure/diffusion_loop_tikz.tex
\providecommand{\frozenicon}{{\color{cyan!60!black}\faSnowflake}}%
\providecommand{\trainicon}{{\color{orange!90!red}\faFire}}%
\def\soloMap#1#2{%
  \begin{scope}[shift={(#1)}, x=7.5pt, y=7.5pt]%
    \fill[white] (0,0) rectangle (7,4);%
    \foreach \r in {0,...,3} {\foreach \c in {0,...,6} {%
      \pgfmathtruncatemacro{\on}{(\c<3) || (#2==1) || (\c-3<=\r)}%
      \pgfmathtruncatemacro{\pre}{\c<3}%
      \ifnum\on=1%
        \ifnum\pre=1 \def\cc{black!28}\else\ifnum#2=1 \def\cc{blue!45}\else\def\cc{red!50}\fi\fi%
      \else \def\cc{black!5}\fi%
      \fill[\cc] (\c+0.08,3-\r+0.08) rectangle ++(0.84,0.84);%
    }}%
    \draw[black!75, line width=0.6pt, rounded corners=1pt] (0,0) rectangle (7,4);%
    \draw[black!75, line width=0.5pt] (3,0) -- (3,4);%
    \node[font=\sffamily\tiny, text=black!55, anchor=north] at (1.5,0) {prefix};%
    \node[font=\sffamily\tiny, text=black!55, anchor=north] at (5,0) {block};%
  \end{scope}}%
\begin{tikzpicture}[
  font=\sffamily\footnotesize,
  >={Stealth[length=5pt]},
  card/.style={draw=black!80, line width=0.7pt, rounded corners=6pt, fill=white},
  title/.style={font=\sffamily\footnotesize\bfseries, anchor=north},
  sub/.style={font=\sffamily\scriptsize, text=black!60, anchor=north},
  seclab/.style={font=\sffamily\tiny\bfseries, text=black!55, anchor=west},
  chip/.style={draw, rounded corners=2.5pt, minimum width=22pt, minimum height=15pt, inner sep=1pt,
               font=\sffamily\bfseries\scriptsize, line width=0.6pt},
  pend/.style={chip, draw=blue!55, fill=blue!7},
  mask/.style={chip, draw=green!45!black, fill=green!5},
  soft/.style={chip, draw=green!45!black, dashed, fill=white, font=\sffamily\itshape\scriptsize, text=black!60},
  drft/.style={chip, draw=green!45!black, fill=green!14},
  acc/.style={chip, draw=green!45!black, fill=green!30},
  rej/.style={chip, draw=red!70, dashed, fill=red!6, text=red!60!black},
  bonus/.style={chip, draw=blue!55, fill=blue!18},
  pill/.style={rounded corners=6pt, minimum height=11pt, minimum width=50pt, inner sep=2pt, font=\sffamily\scriptsize},
  num/.style={draw=black!80, fill=white, circle, inner sep=0.8pt, font=\sffamily\scriptsize\bfseries, line width=0.6pt},
  note/.style={font=\sffamily\tiny, text=black!60, align=center},
  flowarrow/.style={->, line width=1pt, black!75},
]
\def\hdr#1#2{%
  \begin{scope}
    \clip[rounded corners=6pt] (#1.south west) rectangle (#1.north east);
    \fill[#2] ($(#1.north west)+(0,-0.66cm)$) rectangle (#1.north east);
  \end{scope}
  \draw[black!80, line width=0.7pt] ($(#1.north west)+(0,-0.66cm)$) -- ($(#1.north east)+(0,-0.66cm)$);
  \draw[black!80, line width=0.7pt, rounded corners=6pt] (#1.south west) rectangle (#1.north east);}
\node[card, minimum width=3.0cm, minimum height=2.95cm, anchor=south west] (ctx) at (0,1.9) {};
\hdr{ctx}{yellow!35}
\node[title] at ($(ctx.north)+(7pt,-5pt)$) {CONTEXT};
\node[num] at ($(ctx.north west)+(10pt,-9.5pt)$) {1};
\node[sub] at ($(ctx.north)+(0,-0.69cm)$) {prefix KV cache};
\node[seclab] at (0.2,3.52) {PROMPT};
\node[chip, draw=black!45, fill=black!4, minimum width=72pt, anchor=west] (pr) at (0.3,3.1) {where is the cat?};
\node[note, anchor=north west, align=left] at (0.22,2.78) {causal, frozen \frozenicon; written by the\\verify pass, read by both passes};
\node[card, minimum width=5.1cm, minimum height=4.6cm, anchor=south west] (dr) at (3.80,0.25) {};
\hdr{dr}{blue!13}
\node[title] at ($(dr.north)+(7pt,-5pt)$) {DIFFUSION DRAFT};
\node[num] at ($(dr.north west)+(10pt,-9.5pt)$) {2};
\node[sub] at ($(dr.north)+(0,-0.69cm)$) {one pass \textperiodcentered\ frozen LLM \frozenicon\ + LoRA \trainicon};
\node[seclab] at (4.00,3.52) {CANVAS};
\node[pend, anchor=west] (k0) at (4.10,3.12) {is};
\node[soft, anchor=west] (k1) at ($(k0.east)+(3pt,0)$) {on};
\node[soft, anchor=west] (k2) at ($(k1.east)+(3pt,0)$) {a};
\node[mask, anchor=west] (k3) at ($(k2.east)+(3pt,0)$) {M};
\node[note, anchor=north west, align=left] at (4.05,2.88) {pending, carried, mask};
\node[pill, fill=blue!13, text=blue!50!black, anchor=west] at (4.10,2.15) {Bidirectional};
\node[pill, fill=green!16, text=green!35!black, anchor=west] at (4.10,1.7) {LoRA on};
\soloMap{6.80,1.55}{1}
\node[seclab, anchor=south] at (7.78,2.52) {ATTENTION};
\node[seclab] at (4.00,1.12) {DRAFT};
\node[pend, anchor=west] (o0) at (4.10,0.72) {is};
\node[drft, anchor=west] (o1) at ($(o0.east)+(3pt,0)$) {on};
\node[drft, anchor=west] (o2) at ($(o1.east)+(3pt,0)$) {a};
\node[drft, anchor=west] (o3) at ($(o2.east)+(3pt,0)$) {mat};
\node[card, minimum width=5.1cm, minimum height=4.6cm, anchor=south west] (vf) at (9.70,0.25) {};
\hdr{vf}{red!13}
\node[title] at ($(vf.north)+(7pt,-5pt)$) {AR VERIFICATION};
\node[num] at ($(vf.north west)+(10pt,-9.5pt)$) {3};
\node[sub] at ($(vf.north)+(0,-0.69cm)$) {one causal pass \textperiodcentered\ unmodified target \frozenicon};
\node[seclab] at (9.90,3.52) {INPUT};
\node[pend, anchor=west] (v0) at (10.00,3.12) {is};
\node[drft, anchor=west] (v1) at ($(v0.east)+(3pt,0)$) {on};
\node[drft, anchor=west] (v2) at ($(v1.east)+(3pt,0)$) {a};
\node[drft, anchor=west] (v3) at ($(v2.east)+(3pt,0)$) {mat};
\node[pill, fill=red!13, text=red!55!black, anchor=west] at (10.00,2.15) {Causal};
\node[pill, fill=red!13, text=red!55!black, anchor=west] at (10.00,1.7) {LoRA off};
\soloMap{12.70,1.55}{0}
\node[seclab, anchor=south] at (13.68,2.52) {ATTENTION};
\node[seclab] at (9.90,1.34) {OUTPUT};
\node[acc, anchor=west] (a1) at (10.00,0.94) {on};
\node[bonus, anchor=west] (a2) at ($(a1.east)+(3pt,0)$) {the};
\node[rej, anchor=west] (r1) at ($(a2.east)+(10pt,0)$) {a};
\node[rej, anchor=west] (r2) at ($(r1.east)+(3pt,0)$) {mat};
\node[note, anchor=north] at ($(a1.south)!0.5!(a2.south)+(0,-1pt)$) {accept + bonus};
\node[note, anchor=north, text=red!60!black] at ($(r1.south)!0.5!(r2.south)+(0,-1pt)$) {rejected};
\node[card, minimum width=6.9cm, minimum height=1.0cm, anchor=north] (nx) at (9.3,-0.35) {};
\node[font=\sffamily\small\bfseries, anchor=west] at ($(nx.west)+(6pt,5pt)$) {NEXT CANVAS};
\node[note, anchor=west] at ($(nx.west)+(6pt,-7pt)$) {bonus, carried top-$k$, masks};
\node[pend, anchor=west] (n0) at ($(nx.west)+(2.9cm,0)$) {the};
\node[soft, anchor=west] (n1) at ($(n0.east)+(3pt,0)$) {table};
\node[mask, anchor=west] (n2) at ($(n1.east)+(3pt,0)$) {M};
\node[mask, anchor=west] (n3) at ($(n2.east)+(3pt,0)$) {M};
\draw[flowarrow] (ctx.east |- 0,2.6) -- node[note, above] {prefix KV} (dr.west |- 0,2.6);
\draw[flowarrow] (dr.east |- 0,2.6) -- node[note, above] {draft} (vf.west |- 0,2.6);
\draw[->, line width=1pt, red!60!black] (vf.north) -- ++(0,0.3) -| (ctx.north);
\node[note, text=red!60!black, font=\sffamily\scriptsize, anchor=south] at (7.45,5.15)
     {commit: accepted tokens join the prefix (their KV is written by the verify pass)};
\draw[->, line width=1pt, red!60!black, dashed] (vf.south -| r2.center) |- (nx.east);
\node[note, text=red!60!black, anchor=west] at ($(vf.south -| r2.center)+(3pt,-0.28cm)$) {carry: the verifier's\\top-$k$ beyond the rejection};
\draw[->, line width=1pt, blue!55!black, dashed] (nx.west) -| ($(dr.south)+(-1.2cm,0)$);
\node[note, text=blue!55!black, anchor=east] at ($(dr.south)+(-1.28cm,-0.28cm)$) {next block};
\end{tikzpicture}

%% file: Figure/tree_head_tikz.tex
\providecommand{\trainicon}{{\color{orange!90!red}\faFire}}%
\begin{tikzpicture}[
  font=\sffamily\footnotesize,
  >={Stealth[length=4pt]},
  title/.style={font=\sffamily\footnotesize\bfseries, anchor=north},
  body/.style={font=\sffamily\scriptsize, align=center},
  note/.style={font=\sffamily\fontsize{6.6}{7.8}\selectfont, text=black!70, align=center},
  colh/.style={font=\sffamily\fontsize{6.6}{7.8}\selectfont\bfseries, text=black!75},
  num/.style={font=\sffamily\fontsize{6.2}{7}\selectfont, inner sep=1pt},
  tok/.style={draw, rounded corners=1pt, minimum height=0.36cm, minimum width=0.98cm, inner sep=1pt, line width=0.5pt,
              font=\sffamily\scriptsize},
  tdraft/.style={tok, draw=green!45!black, fill=green!20},
  tplain/.style={tok, draw=black!40, fill=black!6},
  tpend/.style={tok, draw=blue!55, fill=blue!12},
  tacc/.style={tok, draw=green!40!black, fill=green!45, line width=0.8pt},
  inp/.style={draw=black!45, fill=black!5, rounded corners=4pt, minimum height=0.4cm, minimum width=1.25cm, inner sep=1.5pt,
              font=\sffamily\scriptsize, line width=0.5pt},
  term/.style={draw=orange!70!black, fill=orange!20, rounded corners=2pt, minimum height=0.5cm, minimum width=2.05cm,
               inner sep=2pt, font=\sffamily\scriptsize, line width=0.6pt},
  flowarrow/.style={->, line width=0.9pt, black!75},
  thinarrow/.style={->, line width=0.5pt, black!60},
]
\def\thCard#1#2#3#4#5{%
  \begin{scope}
    \clip[rounded corners=5pt] (#2,0) rectangle (#3,5.0);
    \fill[white] (#2,0) rectangle (#3,5.0);
    \fill[#4] (#2,4.5) rectangle (#3,5.0);
  \end{scope}
  \draw[black!80, line width=0.7pt] (#2,4.5) -- (#3,4.5);
  \draw[black!80, line width=0.7pt, rounded corners=5pt] (#2,0) rectangle (#3,5.0);
  \node[title] at ({(#2+#3)/2},4.95) {#5};
  \coordinate (#1 west) at (#2,2.5);
  \coordinate (#1 east) at (#3,2.5);}
\thCard{A}{0}{3.45}{green!22}{1\; Draft pass}
\thCard{B}{3.8}{9.05}{orange!28}{2\; Head: re-rank per parent\; \trainicon}
\thCard{C}{9.4}{13.05}{blue!14}{3\; Hedge}
\thCard{D}{13.4}{17.2}{yellow!38}{4\; Tree, one verify pass}
\draw[flowarrow] (A east) -- (B west);
\draw[flowarrow] (B east) -- (C west);
\draw[flowarrow] (C east) -- (D west);

\foreach \x/\d in {0.63/1, 1.725/2, 2.82/3} {\node[colh] at (\x,4.17) {depth \d};}
\foreach \y/\a/\b/\c in {3.72/{sat \,{\tiny .52}}/{on \,{\tiny .44}}/{the \,{\tiny .40}},
                         3.29/{is \,{\tiny .31}}/{a \,{\tiny .29}}/{by \,{\tiny .22}},
                         2.86/{ran \,{\tiny .09}}/{down \,{\tiny .12}}/{a \,{\tiny .18}}} {
  \node[tdraft] at (0.63,\y) {\a};
  \node[tdraft] at (1.725,\y) {\b};
  \node[tdraft] at (2.82,\y) {\c};}
\node[tpend, minimum width=0.8cm] (pend) at (0.63,1.95) {cat};
\node[note, anchor=west] at (1.1,1.95) {pending token};
\node[note] at (1.725,0.95) {one candidate list per depth,\\ whatever token comes before it};

\node[colh] at (4.45,4.17) {parent};
\node[colh] at (7.6,4.17) {depth 2, re-ranked};
\node[tdraft, minimum width=0.8cm] (pa) at (4.45,3.5) {sat};
\node[tdraft, minimum width=0.8cm] (pb) at (4.45,2.3) {is};
\node[draw=orange!70!black, fill=orange!22, rounded corners=3pt, line width=0.7pt, minimum width=0.9cm, minimum height=2.3cm,
      font=\sffamily\scriptsize, align=center] (hd) at (5.45,2.9) {head\\[1pt] $g_\psi$};
\draw[thinarrow] (pa.east) -- (pa.east -| hd.west);
\draw[thinarrow] (pb.east) -- (pb.east -| hd.west);
\foreach \x/\w/\a in {6.67/0.86/{on \,{\tiny .71}}, 7.66/1.02/{down \,{\tiny .14}}, 8.6/0.76/{a \,{\tiny .06}}} {\node[tdraft, minimum width=\w cm] at (\x,3.5) {\a};}
\foreach \x/\w/\a in {6.67/0.86/{a \,{\tiny .58}}, 7.66/1.02/{down \,{\tiny .21}}, 8.6/0.76/{on \,{\tiny .08}}} {\node[tdraft, minimum width=\w cm] at (\x,2.3) {\a};}
\draw[thinarrow] (hd.east |- pa.east) -- (6.22,3.5);
\draw[thinarrow] (hd.east |- pb.east) -- (6.22,2.3);
\node[note] at (6.42,1.0) {same candidates,\\ a new order for each parent};

\node[colh] at (10.62,4.17) {head};
\node[colh] at (11.6,4.17) {noisy};
\node[colh] at (12.5,4.17) {hedged};
\foreach \y/\t/\p/\q/\h/\pl/\ql/\hl in {3.72/on/0.71/0.27/0.49/.71/.27/.49, 3.29/down/0.14/0.56/0.35/.14/.56/.35, 2.86/a/0.06/0.07/0.07/.06/.07/.07} {
  \node[tdraft, minimum width=0.74cm] at (9.86,\y) {\t};
  \fill[green!45!black] (10.3,\y-0.11) rectangle ++(\p*0.72,0.22);
  \node[num, anchor=west] at (10.31+\p*0.72,\y) {\pl};
  \fill[blue!28] (11.3,\y-0.11) rectangle ++(\q*0.72,0.22);
  \node[num, anchor=west] at (11.31+\q*0.72,\y) {\ql};
  \fill[blue!60] (12.16,\y-0.11) rectangle ++(\h*0.72,0.22);
  \node[num, anchor=west] at (12.17+\h*0.72,\y) {\hl};}
\node[note] at (11.225,2.02) {noisy: head plus the verifier's\\ random draw, known in advance};
\node[note] at (11.225,1.2) {hedged: the average of\\ head and noisy};
\node[note] at (11.225,0.5) {depth 2, parent \emph{sat}:\\ \emph{down} moves up};

\node[tpend, minimum width=0.7cm] (r) at (13.87,3.25) {cat};
\node[tacc, minimum width=0.7cm] (n1) at (14.8,3.8) {sat};
\node[tplain, minimum width=0.7cm] (n2) at (14.8,2.5) {is};
\node[tplain, minimum width=0.7cm] (n3) at (15.78,4.14) {on};
\node[tacc, minimum width=0.82cm] (n4) at (15.78,3.42) {down};
\node[tplain, minimum width=0.7cm] (n5) at (15.78,2.5) {a};
\node[tplain, minimum width=0.7cm] (n6) at (16.72,4.14) {the};
\node[tacc, minimum width=0.7cm] (n7) at (16.72,3.42) {by};
\foreach \a/\b in {r/n2, n1/n3, n2/n5, n3/n6} {\draw[black!45, line width=0.5pt] (\a.east) -- (\b.west);}
\foreach \a/\b in {r/n1, n1/n4, n4/n7} {\draw[green!40!black, line width=1.1pt] (\a.east) -- (\b.west);}
\node[tacc, minimum width=0.42cm, minimum height=0.26cm] at (13.85,1.45) {};
\node[note, anchor=west] at (14.12,1.45) {equals the verifier's sample};
\node[note] at (15.3,0.8) {3 tokens + 1 bonus committed};
\end{tikzpicture}

%% file: sec_head_form.tex
\noindent\textbf{Scores.}
For each draft depth $j$ the head re-scores the drafter's 20 most probable tokens $c$, once for every parent $s$ (a candidate of depth $j{-}1$, or the pending token):
\begin{equation}
S_j(c \mid s) = \log \mathrm{softmax}_c \big[\, \tau_{j,s}\, \ell_{j,c} + b_{j,s,c} + m_j(x_s, c) \,\big],
\label{eq:head_full}
\end{equation}
where $\ell_{j,c}$ is the drafter's log-probability, $\tau$ a learned temperature, $b$ the bias of a small MLP, and $m$ a match between the embeddings of the parent $x_s$ and of the candidate, modulated by the drafter's hidden state (their inputs are listed under Training below). One more class holds the verifier's mass outside the 20 candidates.

\noindent\textbf{Hedge and tree.}
The hedge (Sec.~\ref{sec:head}) acts within the drafter's nucleus, with a weight $w$ selected on held-out logs for each target. It is active only at temperature~1, where every step is verified by sample-and-match, since a ratio test would reuse the same noise. The tree grows best-first on the summed log-scores of a path, and each new node offers the candidates of the next depth, scored under their own parent.

%% file: tables/tab_main.tex
\begin{table}[p]
\centering
\caption{Speedup over autoregressive decoding at temperature~1 (RTX in detail, the other GPUs as means).}
\label{tab:main}
\footnotesize
\setlength{\tabcolsep}{3.6pt}\renewcommand{\arraystretch}{0.91}
\begin{tabular}{@{}lrrrrrrrrr@{}}
\toprule
 & \multicolumn{5}{c}{RTX} & \multicolumn{2}{c}{thinking on} & \multicolumn{2}{c}{mean} \\
\cmidrule(lr){2-6}\cmidrule(lr){7-8}\cmidrule(l){9-10}
Method & Qual & 16K & 32K & 128K & Mean & GPQA & LCB & GB300 & Spark$^\ddagger$ \\
\midrule
\multicolumn{10}{@{}l}{\textbf{Qwen3.8-27B} {\scriptsize (NVFP4; AR 57.7 tok/s; DGX Spark one-pass: earlier checkpoint)}} \\
MTP & 1.97\,{\scriptsize\color{black!55}3.4} & 2.21\,{\scriptsize\color{black!55}3.9} & 1.86\,{\scriptsize\color{black!55}3.4} & 2.19\,{\scriptsize\color{black!55}4.8} & 2.05 & 1.90\,{\scriptsize\color{black!55}2.9} & 1.72\,{\scriptsize\color{black!55}2.4} & 2.33 & 2.21 \\
DFlash2 & 2.72\,{\scriptsize\color{black!55}3.9} & 2.53\,{\scriptsize\color{black!55}3.7} & 2.38\,{\scriptsize\color{black!55}3.5} & 3.11\,{\scriptsize\color{black!55}4.6} & 2.67 & 2.50\,{\scriptsize\color{black!55}3.7} & 2.26\,{\scriptsize\color{black!55}3.3} & 2.88 & 2.90 \\
DSpark & 1.70\,{\scriptsize\color{black!55}2.4} & 2.08\,{\scriptsize\color{black!55}2.9} & 1.82\,{\scriptsize\color{black!55}2.5} & 2.22\,{\scriptsize\color{black!55}3.1} & 1.94 & 2.00\,{\scriptsize\color{black!55}2.7} & 1.83\,{\scriptsize\color{black!55}2.5} & 2.10 & 2.15 \\
\METHOD (ours) & 2.80\,{\scriptsize\color{black!55}6.0} & 3.36\,{\scriptsize\color{black!55}7.5} & 2.74\,{\scriptsize\color{black!55}6.3} & \textbf{3.46}\,{\scriptsize\color{black!55}7.1} & 3.07 & 2.45\,{\scriptsize\color{black!55}5.5} & 2.23\,{\scriptsize\color{black!55}5.0} & 2.45 & 3.32 \\
\METHOD one-pass & \textbf{3.10}\,{\scriptsize\color{black!55}3.9} & \textbf{3.53}\,{\scriptsize\color{black!55}4.7} & \textbf{2.77}\,{\scriptsize\color{black!55}3.9} & 3.26\,{\scriptsize\color{black!55}5.1} & \textbf{3.15} & \textbf{2.73}\,{\scriptsize\color{black!55}3.4} & \textbf{2.43}\,{\scriptsize\color{black!55}3.0} & \textbf{3.51} & \textbf{3.65} \\
\midrule
\multicolumn{10}{@{}l}{\textbf{Qwen3.6-35B-A3B} {\scriptsize (NVFP4 experts, FP8 attention; AR 284 tok/s)}} \\
MTP & 1.41\,{\scriptsize\color{black!55}3.0} & 1.41\,{\scriptsize\color{black!55}2.8} & 1.31\,{\scriptsize\color{black!55}2.9} & 1.44\,{\scriptsize\color{black!55}3.5} & 1.39 & 1.60\,{\scriptsize\color{black!55}3.5} & 1.54\,{\scriptsize\color{black!55}3.4} & 1.33 & 1.39 \\
DFlash & 1.41\,{\scriptsize\color{black!55}3.1} & 1.33\,{\scriptsize\color{black!55}2.9} & 1.25\,{\scriptsize\color{black!55}2.7} & 1.36\,{\scriptsize\color{black!55}3.1} & 1.34 & 1.75\,{\scriptsize\color{black!55}4.1} & 1.79\,{\scriptsize\color{black!55}4.1} & 1.15 & 1.31 \\
\METHOD (ours) & \textbf{1.60}\,{\scriptsize\color{black!55}5.4} & \textbf{1.59}\,{\scriptsize\color{black!55}5.5} & \textbf{1.41}\,{\scriptsize\color{black!55}5.0} & \textbf{1.82}\,{\scriptsize\color{black!55}6.5} & \textbf{1.60} & \textbf{1.90}\,{\scriptsize\color{black!55}6.8} & \textbf{1.87}\,{\scriptsize\color{black!55}6.7} & \textbf{1.36} & \textbf{1.52} \\
\midrule
\multicolumn{10}{@{}l}{\textbf{Gemma-4-31B} {\scriptsize (NVFP4; AR 62.6 tok/s)}} \\
MTP & 2.40\,{\scriptsize\color{black!55}3.8} & 2.32\,{\scriptsize\color{black!55}3.7} & 2.14\,{\scriptsize\color{black!55}3.2} & 2.31\,{\scriptsize\color{black!55}3.6} & 2.29 & 3.15\,{\scriptsize\color{black!55}4.9} & 3.30\,{\scriptsize\color{black!55}5.2} & 2.71 & 2.47 \\
DFlash & 2.50\,{\scriptsize\color{black!55}3.4} & 2.31\,{\scriptsize\color{black!55}3.0} & 2.14\,{\scriptsize\color{black!55}2.8} & 2.63\,{\scriptsize\color{black!55}3.5} & 2.39 & 3.78\,{\scriptsize\color{black!55}5.2} & 4.25\,{\scriptsize\color{black!55}5.8} & 2.63 & 2.39 \\
\METHOD (ours) & 2.81\,{\scriptsize\color{black!55}6.7} & 3.04\,{\scriptsize\color{black!55}7.5} & 2.47\,{\scriptsize\color{black!55}6.3} & \textbf{2.97}\,{\scriptsize\color{black!55}8.3} & 2.82 & \textbf{3.91}\,{\scriptsize\color{black!55}9.3} & \textbf{4.29}\,{\scriptsize\color{black!55}10.3} & 3.26 & 2.72$^\circ$ \\
\METHOD one-pass & \textbf{3.05}\,{\scriptsize\color{black!55}4.5} & \textbf{3.32}\,{\scriptsize\color{black!55}5.2} & \textbf{2.66}\,{\scriptsize\color{black!55}4.2} & 2.93\,{\scriptsize\color{black!55}5.0} & \textbf{2.98} & 3.71\,{\scriptsize\color{black!55}5.6} & 4.14\,{\scriptsize\color{black!55}6.1} & \textbf{3.50} & \textbf{3.73} \\
\midrule
\multicolumn{10}{@{}l}{\textbf{Gemma-4-26B-A4B} {\scriptsize (NVFP4 experts and MLP, FP8 attention; AR 301 tok/s)}} \\
MTP & 1.09\,{\scriptsize\color{black!55}2.8} & 1.11\,{\scriptsize\color{black!55}3.5} & 1.06\,{\scriptsize\color{black!55}2.7} & 1.14\,{\scriptsize\color{black!55}3.0} & 1.10 & 1.24\,{\scriptsize\color{black!55}4.1} & 1.30\,{\scriptsize\color{black!55}4.3} & 1.37 & 1.24 \\
DFlash & 1.08\,{\scriptsize\color{black!55}2.9} & 1.18\,{\scriptsize\color{black!55}2.8} & 1.06\,{\scriptsize\color{black!55}2.6} & 1.27\,{\scriptsize\color{black!55}3.1} & 1.14 & 1.65\,{\scriptsize\color{black!55}4.5} & 1.82\,{\scriptsize\color{black!55}5.0} & 1.58 & 1.28 \\
\METHOD (ours) & \textbf{1.50}\,{\scriptsize\color{black!55}5.4} & \textbf{1.66}\,{\scriptsize\color{black!55}6.1} & \textbf{1.50}\,{\scriptsize\color{black!55}5.4} & \textbf{1.62}\,{\scriptsize\color{black!55}5.7} & \textbf{1.57} & \textbf{1.84}\,{\scriptsize\color{black!55}6.9} & \textbf{2.00}\,{\scriptsize\color{black!55}7.6} & \textbf{2.08} & \textbf{1.69} \\
\midrule
\multicolumn{10}{@{}l}{\textbf{DiffusionGemma-26B-A4B$^\dagger$} {\scriptsize (NVFP4 experts and MLP, FP8 attention; AR 301 tok/s)}} \\
Native diffusion (lossy) & \textbf{2.05}\,{\scriptsize\color{black!55}12.9} & 1.79\,{\scriptsize\color{black!55}9.1} & 1.28\,{\scriptsize\color{black!55}6.5} & 1.14\,{\scriptsize\color{black!55}7.9} & 1.52 & \textbf{2.28}\,{\scriptsize\color{black!55}15.2} & \textbf{2.52}\,{\scriptsize\color{black!55}17.1} & \textbf{2.76} & 1.39 \\
\METHOD (ours) & 1.63\,{\scriptsize\color{black!55}5.9} & \textbf{2.13}\,{\scriptsize\color{black!55}7.8} & \textbf{1.59}\,{\scriptsize\color{black!55}5.8} & \textbf{1.94}\,{\scriptsize\color{black!55}6.9} & \textbf{1.81} & 1.98\,{\scriptsize\color{black!55}7.5} & 2.24\,{\scriptsize\color{black!55}8.5} & 2.52 & \textbf{1.86} \\
\midrule
\multicolumn{10}{@{}l}{\textbf{Nemotron-3.5-Lightning} {\scriptsize (NVFP4 experts, BF16 attention; AR 391 tok/s)}} \\
DSpark & 1.10\,{\scriptsize\color{black!55}2.9} & 0.92\,{\scriptsize\color{black!55}2.4} & 0.96\,{\scriptsize\color{black!55}2.5} & 1.23\,{\scriptsize\color{black!55}3.3} & 1.05 & \textbf{1.35}\,{\scriptsize\color{black!55}3.6} & \textbf{1.32}\,{\scriptsize\color{black!55}3.6} & 1.30 & 1.13 \\
\METHOD (ours) & \textbf{1.28}\,{\scriptsize\color{black!55}4.2} & \textbf{1.34}\,{\scriptsize\color{black!55}4.4} & \textbf{1.27}\,{\scriptsize\color{black!55}4.3} & \textbf{1.35}\,{\scriptsize\color{black!55}4.6} & \textbf{1.31} & \textbf{1.37}\,{\scriptsize\color{black!55}4.5} & 1.31\,{\scriptsize\color{black!55}4.4} & \textbf{1.88} & \textbf{1.38} \\
\bottomrule
\end{tabular}
\par\smallskip\parbox{\linewidth}{\scriptsize Speedup over each GPU's fastest AR decoding of the same weights (batch 1, full sets; App.~\ref{app:eval_protocol}); grey: accepted length. Mean: geometric mean over Qual, 16K, 32K, and 128K ($^\ddagger$DGX Spark: 16K, 32K, and 128K). Bold: fastest per target; --: not run. $^\dagger$Diffusion-trained Gemma-4-26B-A4B over the Gemma-4-26B AR; its native decoder is lossy. Parentheses: target precision and AR tokens/s (geometric mean). \METHOD rows use LiteTree (Sec.~\ref{sec:head}; $^\circ$: without it); one-pass: Sec.~\ref{sec:onepass}. Configurations: App.~\ref{app:config}.}
\end{table}

%% file: tables/tab_gb300.tex
\begin{table}[p]
\centering
\caption{Speedup over AR at temperature~1 on GB300 (DGX Station, one GPU), per set; layout as Table~\ref{tab:main}.}
\label{tab:gb300}
\footnotesize
\setlength{\tabcolsep}{3.6pt}\renewcommand{\arraystretch}{0.90}
\begin{tabular}{@{}lrrrrrrr@{}}
\toprule
 & \multicolumn{5}{c}{GB300} & \multicolumn{2}{c}{thinking on} \\
\cmidrule(lr){2-6}\cmidrule(lr){7-8}
Method & Qual & 16K & 32K & 128K & Mean & GPQA & LCB \\
\midrule
\multicolumn{8}{@{}l}{\textbf{Qwen3.8-27B} {\scriptsize (NVFP4; AR 163 tok/s)}} \\
MTP & 1.93\,{\scriptsize\color{black!55}3.5} & 2.36\,{\scriptsize\color{black!55}3.5} & 2.17\,{\scriptsize\color{black!55}3.1} & 2.98\,{\scriptsize\color{black!55}4.2} & 2.33 & -- & -- \\
DFlash2 & 2.80\,{\scriptsize\color{black!55}3.9} & 2.71\,{\scriptsize\color{black!55}3.5} & 2.61\,{\scriptsize\color{black!55}3.3} & 3.47\,{\scriptsize\color{black!55}4.2} & 2.88 & -- & -- \\
DSpark & 1.80\,{\scriptsize\color{black!55}2.4} & 2.21\,{\scriptsize\color{black!55}2.9} & 1.98\,{\scriptsize\color{black!55}2.6} & 2.48\,{\scriptsize\color{black!55}3.2} & 2.10 & -- & -- \\
\METHOD (ours) & 2.34\,{\scriptsize\color{black!55}5.5} & 2.70\,{\scriptsize\color{black!55}7.5} & 2.05\,{\scriptsize\color{black!55}5.6} & 2.78\,{\scriptsize\color{black!55}7.2} & 2.45 & -- & -- \\
\METHOD one-pass & \textbf{3.18}\,{\scriptsize\color{black!55}3.9} & \textbf{3.71}\,{\scriptsize\color{black!55}4.5} & \textbf{3.16}\,{\scriptsize\color{black!55}3.9} & \textbf{4.07}\,{\scriptsize\color{black!55}5.4} & \textbf{3.51} & -- & -- \\
\midrule
\multicolumn{8}{@{}l}{\textbf{Qwen3.6-35B-A3B} {\scriptsize (NVFP4 experts, FP8 attention; AR 428 tok/s)}} \\
MTP & 1.22\,{\scriptsize\color{black!55}3.4} & 1.33\,{\scriptsize\color{black!55}3.4} & 1.15\,{\scriptsize\color{black!55}3.1} & \textbf{1.65}\,{\scriptsize\color{black!55}4.4} & 1.33 & 1.17\,{\scriptsize\color{black!55}4.2} & 1.41\,{\scriptsize\color{black!55}4.0} \\
DFlash & 1.20\,{\scriptsize\color{black!55}3.1} & 1.14\,{\scriptsize\color{black!55}2.9} & 1.11\,{\scriptsize\color{black!55}2.8} & 1.15\,{\scriptsize\color{black!55}3.3} & 1.15 & 1.57\,{\scriptsize\color{black!55}4.5} & 1.67\,{\scriptsize\color{black!55}4.6} \\
\METHOD (ours) & \textbf{1.39}\,{\scriptsize\color{black!55}5.4} & \textbf{1.41}\,{\scriptsize\color{black!55}5.3} & \textbf{1.24}\,{\scriptsize\color{black!55}5.0} & 1.39\,{\scriptsize\color{black!55}6.5} & \textbf{1.36} & \textbf{1.72}\,{\scriptsize\color{black!55}6.8} & \textbf{1.70}\,{\scriptsize\color{black!55}6.6} \\
\midrule
\multicolumn{8}{@{}l}{\textbf{Gemma-4-31B} {\scriptsize (NVFP4 MLP, BF16 attention; AR 116 tok/s)}} \\
MTP & 2.73\,{\scriptsize\color{black!55}3.8} & 2.73\,{\scriptsize\color{black!55}3.9} & 2.37\,{\scriptsize\color{black!55}3.4} & 3.06\,{\scriptsize\color{black!55}4.5} & 2.71 & 3.46\,{\scriptsize\color{black!55}4.8} & 3.66\,{\scriptsize\color{black!55}5.1} \\
DFlash & 2.78\,{\scriptsize\color{black!55}3.4} & 2.55\,{\scriptsize\color{black!55}3.2} & 2.32\,{\scriptsize\color{black!55}2.9} & 2.91\,{\scriptsize\color{black!55}3.7} & 2.63 & 4.08\,{\scriptsize\color{black!55}5.1} & 4.54\,{\scriptsize\color{black!55}5.7} \\
\METHOD (ours) & 3.20\,{\scriptsize\color{black!55}6.7} & 3.45\,{\scriptsize\color{black!55}7.5} & 2.82\,{\scriptsize\color{black!55}6.3} & 3.65\,{\scriptsize\color{black!55}8.3} & 3.26 & \textbf{4.29}\,{\scriptsize\color{black!55}9.2} & \textbf{4.79}\,{\scriptsize\color{black!55}10.2} \\
\METHOD one-pass & \textbf{3.47}\,{\scriptsize\color{black!55}4.9} & \textbf{3.61}\,{\scriptsize\color{black!55}5.6} & \textbf{3.03}\,{\scriptsize\color{black!55}4.6} & \textbf{3.96}\,{\scriptsize\color{black!55}5.7} & \textbf{3.50} & -- & -- \\
\midrule
\multicolumn{8}{@{}l}{\textbf{Gemma-4-26B-A4B} {\scriptsize (NVFP4 experts, FP8 attention and MLP; AR 481 tok/s)}} \\
MTP & 1.38\,{\scriptsize\color{black!55}3.3} & 1.43\,{\scriptsize\color{black!55}3.5} & 1.28\,{\scriptsize\color{black!55}3.2} & 1.38\,{\scriptsize\color{black!55}3.6} & 1.37 & 1.64\,{\scriptsize\color{black!55}4.1} & 1.73\,{\scriptsize\color{black!55}4.3} \\
DFlash & 1.57\,{\scriptsize\color{black!55}3.2} & 1.60\,{\scriptsize\color{black!55}3.0} & 1.51\,{\scriptsize\color{black!55}2.9} & 1.64\,{\scriptsize\color{black!55}3.3} & 1.58 & \textbf{2.55}\,{\scriptsize\color{black!55}4.8} & \textbf{2.85}\,{\scriptsize\color{black!55}5.3} \\
\METHOD (ours) & \textbf{1.96}\,{\scriptsize\color{black!55}6.0} & \textbf{2.29}\,{\scriptsize\color{black!55}6.9} & \textbf{1.93}\,{\scriptsize\color{black!55}5.8} & \textbf{2.17}\,{\scriptsize\color{black!55}6.6} & \textbf{2.08} & 2.49\,{\scriptsize\color{black!55}7.8} & 2.75\,{\scriptsize\color{black!55}8.7} \\
\midrule
\multicolumn{8}{@{}l}{\textbf{DiffusionGemma-26B-A4B$^\dagger$} {\scriptsize (NVFP4 experts, FP8 attention and MLP; AR 481 tok/s)}} \\
Native diffusion (lossy) & \textbf{3.88}\,{\scriptsize\color{black!55}12.9} & \textbf{3.32}\,{\scriptsize\color{black!55}8.6} & \textbf{2.42}\,{\scriptsize\color{black!55}6.6} & 1.86\,{\scriptsize\color{black!55}5.1} & \textbf{2.76} & \textbf{4.47}\,{\scriptsize\color{black!55}15.1} & \textbf{4.93}\,{\scriptsize\color{black!55}16.6} \\
\METHOD (ours) & 2.19\,{\scriptsize\color{black!55}6.9} & 2.76\,{\scriptsize\color{black!55}8.4} & 2.21\,{\scriptsize\color{black!55}6.8} & \textbf{3.03}\,{\scriptsize\color{black!55}9.4} & 2.52 & 2.92\,{\scriptsize\color{black!55}9.4} & 3.42\,{\scriptsize\color{black!55}10.9} \\
\midrule
\multicolumn{8}{@{}l}{\textbf{Nemotron-3.5-Lightning} {\scriptsize (NVFP4 experts, BF16 attention; AR 714 tok/s)}} \\
DSpark & 1.42\,{\scriptsize\color{black!55}2.9} & 1.13\,{\scriptsize\color{black!55}2.4} & 1.23\,{\scriptsize\color{black!55}2.6} & 1.43\,{\scriptsize\color{black!55}3.0} & 1.30 & 1.77\,{\scriptsize\color{black!55}3.6} & 1.76\,{\scriptsize\color{black!55}3.6} \\
\METHOD (ours) & \textbf{1.86}\,{\scriptsize\color{black!55}4.2} & \textbf{2.03}\,{\scriptsize\color{black!55}4.9} & \textbf{1.81}\,{\scriptsize\color{black!55}4.4} & \textbf{1.84}\,{\scriptsize\color{black!55}4.6} & \textbf{1.88} & \textbf{1.98}\,{\scriptsize\color{black!55}4.5} & \textbf{1.91}\,{\scriptsize\color{black!55}4.4} \\
\bottomrule
\end{tabular}
\par\smallskip\parbox{\linewidth}{\scriptsize Parentheses: target precision on GB300 and AR tokens/s; Gemma-4-31B runs as shipped (NVFP4 MLP, BF16 attention); otherwise as Table~\ref{tab:main}.}
\end{table}

%% file: tables/tab_spark.tex
\begin{table}[!htbp]
\centering
\caption{Speedup over AR at temperature~1 on DGX Spark (GB10), per set; Mean over 16K, 32K, and 128K as in Table~\ref{tab:main}. Coding (the 71 coding prompts of Qual) is not in the Mean.}
\label{tab:spark}
\footnotesize
\setlength{\tabcolsep}{3.6pt}\renewcommand{\arraystretch}{0.94}
\begin{tabular}{@{}lrrrrr@{}}
\toprule
 & \multicolumn{5}{c}{DGX Spark} \\
\cmidrule(lr){2-6}
Method & Coding & 16K & 32K & 128K & Mean \\
\midrule
\multicolumn{6}{@{}l}{\textbf{Qwen3.8-27B} {\scriptsize (NVFP4; AR 9.9 tok/s; one-pass: earlier checkpoint)}} \\
MTP & 3.00\,{\scriptsize\color{black!55}5.0} & 2.24\,{\scriptsize\color{black!55}3.8} & 1.90\,{\scriptsize\color{black!55}3.3} & 2.53\,{\scriptsize\color{black!55}4.9} & 2.21 \\
DFlash2 & 4.83\,{\scriptsize\color{black!55}6.8} & 2.71\,{\scriptsize\color{black!55}3.8} & 2.55\,{\scriptsize\color{black!55}3.5} & 3.54\,{\scriptsize\color{black!55}4.7} & 2.90 \\
DSpark & 3.06\,{\scriptsize\color{black!55}4.0} & 2.19\,{\scriptsize\color{black!55}2.9} & 1.92\,{\scriptsize\color{black!55}2.5} & 2.35\,{\scriptsize\color{black!55}3.2} & 2.15 \\
\METHOD (ours) & 4.49\,{\scriptsize\color{black!55}10.1} & 3.40\,{\scriptsize\color{black!55}7.6} & 2.77\,{\scriptsize\color{black!55}6.2} & \textbf{3.89}\,{\scriptsize\color{black!55}7.1} & 3.32 \\
\METHOD one-pass & \textbf{5.51}\,{\scriptsize\color{black!55}6.6} & \textbf{3.92}\,{\scriptsize\color{black!55}4.7} & \textbf{3.20}\,{\scriptsize\color{black!55}3.9} & 3.88\,{\scriptsize\color{black!55}5.0} & \textbf{3.65} \\
\midrule
\multicolumn{6}{@{}l}{\textbf{Qwen3.6-35B-A3B} {\scriptsize (NVFP4 experts, FP8 attention; AR 64.6 tok/s)}} \\
MTP & 1.65\,{\scriptsize\color{black!55}3.9} & 1.38\,{\scriptsize\color{black!55}2.7} & 1.28\,{\scriptsize\color{black!55}2.8} & 1.53\,{\scriptsize\color{black!55}3.0} & 1.39 \\
DFlash & 1.88\,{\scriptsize\color{black!55}5.8} & 1.20\,{\scriptsize\color{black!55}2.8} & 1.21\,{\scriptsize\color{black!55}2.8} & 1.55\,{\scriptsize\color{black!55}3.1} & 1.31 \\
\METHOD (ours) & \textbf{2.13}\,{\scriptsize\color{black!55}8.1} & \textbf{1.44}\,{\scriptsize\color{black!55}5.5} & \textbf{1.37}\,{\scriptsize\color{black!55}4.2} & \textbf{1.79}\,{\scriptsize\color{black!55}6.5} & \textbf{1.52} \\
\midrule
\multicolumn{6}{@{}l}{\textbf{Gemma-4-31B} {\scriptsize (NVFP4; AR 11.1 tok/s)}} \\
MTP & 3.54\,{\scriptsize\color{black!55}5.3} & 2.65\,{\scriptsize\color{black!55}3.7} & 2.26\,{\scriptsize\color{black!55}3.2} & 2.52\,{\scriptsize\color{black!55}4.0} & 2.47 \\
DFlash & 4.45\,{\scriptsize\color{black!55}6.0} & 2.29\,{\scriptsize\color{black!55}3.1} & 2.12\,{\scriptsize\color{black!55}2.9} & 2.80\,{\scriptsize\color{black!55}3.9} & 2.39 \\
\METHOD (ours) & 3.87$^\circ$\,{\scriptsize\color{black!55}9.0} & 2.89$^\circ$\,{\scriptsize\color{black!55}6.9} & 2.37$^\circ$\,{\scriptsize\color{black!55}5.7} & 2.94$^\circ$\,{\scriptsize\color{black!55}7.1} & 2.72$^\circ$ \\
\METHOD one-pass & \textbf{5.37}\,{\scriptsize\color{black!55}6.8} & \textbf{4.20}\,{\scriptsize\color{black!55}5.5} & \textbf{3.14}\,{\scriptsize\color{black!55}4.2} & \textbf{3.93}\,{\scriptsize\color{black!55}5.2} & \textbf{3.73} \\
\midrule
\multicolumn{6}{@{}l}{\textbf{Gemma-4-26B-A4B} {\scriptsize (NVFP4 experts and MLP, FP8 attention; AR 57.3 tok/s)}} \\
MTP & 1.29\,{\scriptsize\color{black!55}4.4} & 1.21\,{\scriptsize\color{black!55}2.9} & 1.14\,{\scriptsize\color{black!55}2.7} & 1.39\,{\scriptsize\color{black!55}3.0} & 1.24 \\
DFlash & 1.53\,{\scriptsize\color{black!55}4.5} & 1.19\,{\scriptsize\color{black!55}2.7} & 1.14\,{\scriptsize\color{black!55}2.5} & 1.54\,{\scriptsize\color{black!55}3.0} & 1.28 \\
\METHOD (ours) & \textbf{1.89}\,{\scriptsize\color{black!55}7.2} & \textbf{1.61}\,{\scriptsize\color{black!55}5.8} & \textbf{1.52}\,{\scriptsize\color{black!55}5.2} & \textbf{1.96}\,{\scriptsize\color{black!55}5.8} & \textbf{1.69} \\
\midrule
\multicolumn{6}{@{}l}{\textbf{DiffusionGemma-26B-A4B$^\dagger$} {\scriptsize (NVFP4 experts and MLP, FP8 attention; AR 57.3 tok/s)}} \\
Native diffusion (lossy) & \textbf{2.79}\,{\scriptsize\color{black!55}18.8} & 1.75\,{\scriptsize\color{black!55}11.6} & 1.21\,{\scriptsize\color{black!55}6.4} & 1.28\,{\scriptsize\color{black!55}5.7} & 1.39 \\
\METHOD (ours) & 2.25\,{\scriptsize\color{black!55}8.7} & \textbf{1.92}\,{\scriptsize\color{black!55}7.0} & \textbf{1.58}\,{\scriptsize\color{black!55}5.5} & \textbf{2.13}\,{\scriptsize\color{black!55}6.3} & \textbf{1.86} \\
\midrule
\multicolumn{6}{@{}l}{\textbf{Nemotron-3.5-Lightning} {\scriptsize (NVFP4 experts, BF16 attention; AR 79.2 tok/s)}} \\
DSpark & 1.51\,{\scriptsize\color{black!55}4.3} & 1.02\,{\scriptsize\color{black!55}2.1} & 1.06\,{\scriptsize\color{black!55}2.6} & 1.32\,{\scriptsize\color{black!55}3.1} & 1.13 \\
\METHOD (ours) & \textbf{1.63}\,{\scriptsize\color{black!55}5.5} & \textbf{1.26}\,{\scriptsize\color{black!55}4.0} & \textbf{1.41}\,{\scriptsize\color{black!55}4.5} & \textbf{1.47}\,{\scriptsize\color{black!55}4.6} & \textbf{1.38} \\
\bottomrule
\end{tabular}
\par\smallskip\parbox{\linewidth}{\scriptsize Parentheses: target precision and AR tokens/s (geometric mean over 16K, 32K, and 128K); otherwise as Table~\ref{tab:main}.}
\end{table}

%% file: tables/tab_t0.tex
\begin{table}[!htbp]
\centering
\caption{Greedy decoding (temperature~0): GB300 in detail, the other GPUs as means where complete. DiffusionGemma's native decoder ignores the temperature, so its cells reuse the temperature-1 runs.}
\label{tab:t0}
\footnotesize
\setlength{\tabcolsep}{3.6pt}\renewcommand{\arraystretch}{0.94}
\begin{tabular}{@{}lrrrrrrrrr@{}}
\toprule
 & \multicolumn{5}{c}{GB300} & \multicolumn{2}{c}{thinking on} & \multicolumn{2}{c}{mean} \\
\cmidrule(lr){2-6}\cmidrule(lr){7-8}\cmidrule(l){9-10}
Method & Qual & 16K & 32K & 128K & Mean & GPQA & LCB & RTX & Spark$^\ddagger$ \\
\midrule
\multicolumn{10}{@{}l}{\textbf{Qwen3.8-27B} {\scriptsize (FP8; AR 136 tok/s)}} \\
MTP & 1.84\,{\scriptsize\color{black!55}3.9} & 2.10\,{\scriptsize\color{black!55}4.7} & 1.80\,{\scriptsize\color{black!55}3.9} & 2.41\,{\scriptsize\color{black!55}5.4} & 2.02 & 1.56\,{\scriptsize\color{black!55}3.5} & 1.42\,{\scriptsize\color{black!55}3.1} & 2.21 & -- \\
DFlash2 & 2.40\,{\scriptsize\color{black!55}4.3} & 2.37\,{\scriptsize\color{black!55}4.1} & 2.23\,{\scriptsize\color{black!55}3.7} & 2.89\,{\scriptsize\color{black!55}4.6} & 2.46 & 1.91\,{\scriptsize\color{black!55}3.8} & 1.79\,{\scriptsize\color{black!55}3.5} & 2.82 & 3.35 \\
DSpark & 1.60\,{\scriptsize\color{black!55}2.6} & 2.08\,{\scriptsize\color{black!55}3.4} & 1.79\,{\scriptsize\color{black!55}2.9} & 2.26\,{\scriptsize\color{black!55}3.6} & 1.92 & 1.77\,{\scriptsize\color{black!55}2.9} & 1.66\,{\scriptsize\color{black!55}2.7} & 2.28 & -- \\
\METHOD (ours) & \textbf{2.69}\,{\scriptsize\color{black!55}6.0} & \textbf{2.84}\,{\scriptsize\color{black!55}8.8} & \textbf{2.42}\,{\scriptsize\color{black!55}6.4} & \textbf{3.15}\,{\scriptsize\color{black!55}7.8} & \textbf{2.76} & \textbf{1.97}\,{\scriptsize\color{black!55}5.3} & \textbf{1.87}\,{\scriptsize\color{black!55}5.0} & \textbf{3.61} & \textbf{4.38} \\
\midrule
\multicolumn{10}{@{}l}{\textbf{Qwen3.6-35B-A3B} {\scriptsize (NVFP4 experts, FP8 attention; AR 466 tok/s)}} \\
MTP & 1.36\,{\scriptsize\color{black!55}3.8} & 1.51\,{\scriptsize\color{black!55}4.1} & 1.30\,{\scriptsize\color{black!55}3.5} & \textbf{1.92}\,{\scriptsize\color{black!55}5.2} & \textbf{1.51} & 1.30\,{\scriptsize\color{black!55}4.5} & 1.65\,{\scriptsize\color{black!55}4.6} & 1.51 & -- \\
DFlash & \textbf{1.57}\,{\scriptsize\color{black!55}3.4} & 1.46\,{\scriptsize\color{black!55}3.3} & \textbf{1.32}\,{\scriptsize\color{black!55}3.1} & 1.34\,{\scriptsize\color{black!55}4.0} & 1.42 & \textbf{1.85}\,{\scriptsize\color{black!55}4.9} & \textbf{2.04}\,{\scriptsize\color{black!55}5.5} & 1.44 & -- \\
\METHOD (ours) & 1.42\,{\scriptsize\color{black!55}5.8} & \textbf{1.56}\,{\scriptsize\color{black!55}6.5} & \textbf{1.32}\,{\scriptsize\color{black!55}5.6} & 1.56\,{\scriptsize\color{black!55}7.8} & 1.46 & 1.73\,{\scriptsize\color{black!55}6.9} & 1.86\,{\scriptsize\color{black!55}7.5} & \textbf{1.82} & -- \\
\midrule
\multicolumn{10}{@{}l}{\textbf{Gemma-4-31B} {\scriptsize (NVFP4 MLP, BF16 attention; AR 118 tok/s)}} \\
MTP & 2.89\,{\scriptsize\color{black!55}3.9} & 2.91\,{\scriptsize\color{black!55}4.1} & 2.56\,{\scriptsize\color{black!55}3.6} & 3.38\,{\scriptsize\color{black!55}4.9} & 2.92 & 4.05\,{\scriptsize\color{black!55}5.5} & 4.27\,{\scriptsize\color{black!55}5.9} & 2.39 & -- \\
DFlash & 2.89\,{\scriptsize\color{black!55}3.5} & 2.64\,{\scriptsize\color{black!55}3.3} & 2.43\,{\scriptsize\color{black!55}3.0} & 3.28\,{\scriptsize\color{black!55}4.2} & 2.79 & 4.97\,{\scriptsize\color{black!55}6.2} & 5.49\,{\scriptsize\color{black!55}6.9} & 2.47 & 2.50 \\
\METHOD (ours) & \textbf{3.35}\,{\scriptsize\color{black!55}6.9} & \textbf{3.70}\,{\scriptsize\color{black!55}8.0} & \textbf{2.99}\,{\scriptsize\color{black!55}6.6} & \textbf{4.40}\,{\scriptsize\color{black!55}9.9} & \textbf{3.58} & \textbf{5.31}\,{\scriptsize\color{black!55}11.4} & \textbf{5.82}\,{\scriptsize\color{black!55}12.4} & \textbf{2.95} & \textbf{2.92} \\
\midrule
\multicolumn{10}{@{}l}{\textbf{Gemma-4-26B-A4B} {\scriptsize (NVFP4 experts, FP8 attention and MLP; AR 497 tok/s)}} \\
MTP & 1.47\,{\scriptsize\color{black!55}3.5} & 1.37\,{\scriptsize\color{black!55}3.7} & 1.32\,{\scriptsize\color{black!55}3.4} & 1.43\,{\scriptsize\color{black!55}3.8} & 1.40 & 2.04\,{\scriptsize\color{black!55}4.9} & 2.11\,{\scriptsize\color{black!55}5.0} & 1.16 & -- \\
DFlash & 1.75\,{\scriptsize\color{black!55}3.3} & 1.76\,{\scriptsize\color{black!55}3.2} & 1.64\,{\scriptsize\color{black!55}2.9} & 1.84\,{\scriptsize\color{black!55}3.5} & 1.75 & \textbf{3.42}\,{\scriptsize\color{black!55}6.6} & \textbf{3.84}\,{\scriptsize\color{black!55}7.3} & 1.37 & -- \\
\METHOD (ours) & \textbf{2.02}\,{\scriptsize\color{black!55}6.3} & \textbf{2.38}\,{\scriptsize\color{black!55}7.2} & \textbf{2.09}\,{\scriptsize\color{black!55}6.2} & \textbf{2.33}\,{\scriptsize\color{black!55}7.1} & \textbf{2.20} & 3.39\,{\scriptsize\color{black!55}10.6} & 3.74\,{\scriptsize\color{black!55}11.7} & \textbf{1.73} & -- \\
\midrule
\multicolumn{10}{@{}l}{\textbf{DiffusionGemma-26B-A4B$^\dagger$} {\scriptsize (NVFP4 experts, FP8 attention and MLP; AR 497 tok/s)}} \\
Native diffusion (lossy) & \textbf{3.68}\,{\scriptsize\color{black!55}12.9} & 3.19\,{\scriptsize\color{black!55}8.6} & 2.39\,{\scriptsize\color{black!55}6.6} & 1.83\,{\scriptsize\color{black!55}5.1} & 2.67 & \textbf{4.33}\,{\scriptsize\color{black!55}15.1} & \textbf{4.79}\,{\scriptsize\color{black!55}16.6} & 1.34 & -- \\
\METHOD (ours) & 2.34\,{\scriptsize\color{black!55}7.3} & \textbf{3.34}\,{\scriptsize\color{black!55}10.2} & \textbf{2.56}\,{\scriptsize\color{black!55}7.7} & \textbf{3.40}\,{\scriptsize\color{black!55}10.2} & \textbf{2.87} & 3.96\,{\scriptsize\color{black!55}12.6} & 4.23\,{\scriptsize\color{black!55}13.4} & \textbf{2.08} & -- \\
\midrule
\multicolumn{10}{@{}l}{\textbf{Nemotron-3.5-Lightning} {\scriptsize (NVFP4 experts, BF16 attention; AR 740 tok/s)}} \\
DSpark & 1.09\,{\scriptsize\color{black!55}3.2} & 1.16\,{\scriptsize\color{black!55}2.7} & 1.11\,{\scriptsize\color{black!55}3.0} & 1.66\,{\scriptsize\color{black!55}3.8} & 1.24 & 1.66\,{\scriptsize\color{black!55}4.0} & \textbf{1.73}\,{\scriptsize\color{black!55}4.0} & 1.25 & -- \\
\METHOD (ours) & \textbf{1.88}\,{\scriptsize\color{black!55}4.2} & \textbf{1.92}\,{\scriptsize\color{black!55}4.5} & \textbf{1.67}\,{\scriptsize\color{black!55}4.6} & \textbf{1.75}\,{\scriptsize\color{black!55}5.3} & \textbf{1.80} & \textbf{1.71}\,{\scriptsize\color{black!55}4.7} & 1.63\,{\scriptsize\color{black!55}4.6} & \textbf{1.45} & -- \\
\bottomrule
\end{tabular}
\par\smallskip\parbox{\linewidth}{\scriptsize Layout as Table~\ref{tab:main}; adapters as in the GB300 rows of Table~\ref{tab:main}, with the exceptions marked in Table~\ref{tab:adapters}. For Qwen3.8, Qwen3.6, Gemma-4-31B, Gemma-4-26B, and DiffusionGemma, the \METHOD cells run with LiteTree on RTX and on GB300 (on GB300 not the GPQA and LCB cells of Qwen3.8 and Qwen3.6) and without it on DGX Spark.}
\end{table}

%% file: tables/tab_head_abl.tex
\begin{table}[!htbp]
\centering
\caption{LiteTree at temperature~1: change of the decode speed and of AL (\%) when LiteTree is added to the \METHOD configuration, as the ratio of the means (Mean of Table~\ref{tab:main}) of the cells with and without it on each GPU, and on 150 agentic prompts of 131K to 191K tokens on GB300. Head: parameters of its tree head.}
\label{tab:head_abl}
\footnotesize
\setlength{\tabcolsep}{4pt}
\begin{tabular}{@{}lrrrrrrrrr@{}}
\toprule
 & & \multicolumn{2}{c}{RTX} & \multicolumn{2}{c}{GB300} & \multicolumn{2}{c}{DGX Spark} & \multicolumn{2}{c}{GB300, 128K} \\
\cmidrule(lr){3-4}\cmidrule(lr){5-6}\cmidrule(lr){7-8}\cmidrule(l){9-10}
Target & Head & Speed & AL & Speed & AL & Speed & AL & Speed & AL \\
\midrule
Qwen3.8-27B (FP8) & 8.3M & +4.8 & +4.6 & +8.6 & +9.0 & +11.3 & +11.7 & +5.2 & +5.1 \\
Qwen3.6-35B-A3B & 3.5M & +7.2 & +7.5 & +7.2 & +7.7 & +6.2 & +6.3 & +12.4 & +13.4 \\
Gemma-4-31B & 8.7M & +5.2 & +5.3 & +3.1 & +3.7 & -- & -- & +8.6 & +9.0 \\
Gemma-4-26B-A4B & 4.7M & +5.9 & +5.0 & +6.4 & +7.6 & +7.6 & +6.3 & +10.7 & +12.2 \\
DiffusionGemma$^\dagger$ & 4.7M & +9.7 & +8.0 & +8.6 & +10.4 & +2.3 & +0.9 & +12.4 & +13.6 \\
Gemma-4-31B one-pass & 8.7M & +1.2 & +1.6 & +2.9 & +4.6 & +2.0 & +3.6 & +7.7 & +9.0 \\
\bottomrule
\end{tabular}
\end{table}

%% file: tables/tab_selfdraft.tex
\begin{table}[!htb]
\centering
\caption{Per-set results of Fig.~\ref{fig:selfdraft} (RTX, our runtime, batch size one): speedup over AR, with the accepted length in gray, on the prompts on which neither method loops. Mean: geometric mean over the sets of the target; prompts: number kept at temperature 1 / 0. Qwen3-8B: 16K answers capped at 1,024 tokens instead of 4,096.}
\label{tab:selfdraft}
\footnotesize
\setlength{\tabcolsep}{3.6pt}
\begin{tabular}{@{}llrrrrr@{}}
\toprule
Temp. & Method & Qual & 16K & 32K & 128K & Mean \\
\midrule
\multicolumn{7}{@{}l}{\textbf{Qwen3.6-35B-A3B} {\scriptsize (128K: the 11 prompts that fit Clover's context)}} \\
1 & Clover & 1.01\,{\scriptsize\color{black!55}3.6} & 1.47\,{\scriptsize\color{black!55}5.5} & 1.13\,{\scriptsize\color{black!55}4.2} & 0.98\,{\scriptsize\color{black!55}4.8} & 1.13\,{\scriptsize\color{black!55}4.5} \\
 & \METHOD & \textbf{1.50}\,{\scriptsize\color{black!55}5.1} & \textbf{1.49}\,{\scriptsize\color{black!55}5.1} & \textbf{1.34}\,{\scriptsize\color{black!55}4.9} & \textbf{1.56}\,{\scriptsize\color{black!55}5.8} & \textbf{1.47}\,{\scriptsize\color{black!55}5.2} \\
0 & Clover & 1.22\,{\scriptsize\color{black!55}4.6} & 1.69\,{\scriptsize\color{black!55}6.7} & 1.28\,{\scriptsize\color{black!55}5.0} & 1.59\,{\scriptsize\color{black!55}8.2} & 1.43\,{\scriptsize\color{black!55}6.0} \\
 & \METHOD & \textbf{1.50}\,{\scriptsize\color{black!55}5.3} & \textbf{1.79}\,{\scriptsize\color{black!55}6.6} & \textbf{1.35}\,{\scriptsize\color{black!55}5.2} & \textbf{1.99}\,{\scriptsize\color{black!55}7.6} & \textbf{1.64}\,{\scriptsize\color{black!55}6.1} \\
 & {\scriptsize prompts} & {\scriptsize 709 / 706} & {\scriptsize 61 / 54} & {\scriptsize 138 / 123} & {\scriptsize 10 / 9} & \\
\midrule
\multicolumn{7}{@{}l}{\textbf{Qwen3-8B} {\scriptsize (\METHOD: rank 128 after SVD, NVFP4 draft weights)}} \\
1 & Uno & 1.52\,{\scriptsize\color{black!55}4.1} & 1.60\,{\scriptsize\color{black!55}4.2} & 1.65\,{\scriptsize\color{black!55}4.3} & -- & 1.59\,{\scriptsize\color{black!55}4.2} \\
 & \METHOD & \textbf{2.12}\,{\scriptsize\color{black!55}4.4} & \textbf{2.03}\,{\scriptsize\color{black!55}4.3} & \textbf{2.17}\,{\scriptsize\color{black!55}4.7} & -- & \textbf{2.11}\,{\scriptsize\color{black!55}4.5} \\
0 & Uno & 1.66\,{\scriptsize\color{black!55}4.3} & 1.82\,{\scriptsize\color{black!55}4.8} & 1.85\,{\scriptsize\color{black!55}4.8} & -- & 1.78\,{\scriptsize\color{black!55}4.6} \\
 & \METHOD & \textbf{2.54}\,{\scriptsize\color{black!55}5.0} & \textbf{2.72}\,{\scriptsize\color{black!55}5.6} & \textbf{2.66}\,{\scriptsize\color{black!55}5.6} & -- & \textbf{2.64}\,{\scriptsize\color{black!55}5.4} \\
 & {\scriptsize prompts} & {\scriptsize 709 / 692} & {\scriptsize 64 / 54} & {\scriptsize 137 / 119} & -- & \\
\bottomrule
\end{tabular}
\end{table}

%% file: tables/tab_params.tex
\begin{table}[!htb]
\centering
\caption{Drafter parameters in millions, as served. \METHOD: LoRA factors at the served rank (trained $\to$ after SVD), without the 2.5--8.7M head; Qwen3.8 and Gemma-4-31B: two-pass / one-pass; Inkling-2-Mini (Sec.~\ref{sec:looped}): the seven attention projections of each layer. Released drafters: full checkpoints.}
\label{tab:params}
\footnotesize
\setlength{\tabcolsep}{4pt}
\begin{tabular}{@{}llcrrrr@{}}
\toprule
Target & LoRA on & Rank & \METHOD & DFlash & DSpark & MTP \\
\midrule
Qwen3.8-27B & o + GDN out / qkvo + GDN out & 512 $\to$ 128 / 336 & 92 / 402 & 1{,}924 & 1{,}359 & 425 \\
Qwen3.6-35B-A3B & qkvo + GDN & 512 $\to$ 256 & 260 & 386 & -- & 845 \\
Gemma-4-31B & qkvo & 128 / 160 $\to$ 128 & 360 & 1{,}536 & -- & 470 \\
Gemma-4-26B-A4B & qkvo & 512 $\to$ 128 & 92 & 430 & -- & 420 \\
DiffusionGemma & qkvo & 128 & 92 & -- & -- & -- \\
Nemotron-3.5 & qkvo + Mamba & 512 $\to$ 256 & 146 & -- & 968 & -- \\
Inkling-2-Mini & qkvo + r, gate, sink & 768 $\to$ 256 & 171 & -- & 318 & -- \\
\bottomrule
\end{tabular}
\end{table}

%% file: tables/tab_config.tex
\begin{table}[h]
\centering
\caption{Serving configuration on RTX of the Table~\ref{tab:main} cells and of Inkling-2-Mini (Sec.~\ref{sec:looped}). Block: draft block size $\BL$, verified as a tree of as many nodes; Inkling-2-Mini drafts 16 rows with one of its three loops and verifies a 12-node tree. Extra draft precision: draft-copy quantization beyond the target. Sparse attention: sink tile, top tiles from the previous verify pass, and the last 2{,}048 keys (verification stays dense). Draft experts: draft routing (verification is native). Carry: the verifier's top-$k$.}
\label{tab:config}
\scriptsize
\setlength{\tabcolsep}{3.5pt}
\begin{tabular}{@{}lllllll@{}}
\toprule
Target & Sets & Block & Extra draft precision & Sparse attention & Draft experts & Carry \\
\midrule
Qwen3.8-27B & Qual, 16K, 32K & 32 & NVFP4: attention, GDN & -- & dense & top-8 \\
 & 128K & 16 & NVFP4: attention, GDN & 64 tiles $\times$ 64 & dense & top-8 \\
Qwen3.6-35B-A3B & Qual, 16K, 32K & 16 & -- & -- & block-shared, 8 of 256 & top-10 \\
 & 128K & 16 & -- & 64 tiles $\times$ 64 & block-shared, 8 of 256 & top-10 \\
Gemma-4-31B & Qual & 32 & NVFP4: attention & -- & dense & top-10 \\
 & 16K, 32K, 128K & 32 & NVFP4: attention & 128 tiles $\times$ 32 & dense & top-10 \\
Gemma-4-26B-A4B & Qual & 16 & -- & -- & top-4 of 128 & top-10 \\
and DiffusionGemma & 16K, 32K, 128K & 16 & -- & 128 tiles $\times$ 32 & top-4 of 128 & top-10 \\
Nemotron-3.5 & Qual, 16K, 32K & 8 & FP8: attention & -- & block-shared, 6 of 128 & top-8 \\
 & 128K & 8 & FP8: attention & 128 tiles $\times$ 32 & block-shared, 6 of 128 & top-8 \\
Inkling-2-Mini & Qual & 16 / 12 & FP8: attention, LM head & -- & block-shared, 8 of 128 & top-8 \\
 & 16K, 32K, 128K & 16 / 12 & FP8: attention, LM head & 128 tiles $\times$ 32 & block-shared, 8 of 128 & top-8 \\
\bottomrule
\end{tabular}
\end{table}

\noindent\textbf{Other GPUs.} GB300 and DGX Spark use the block size, tree size, sparse-attention setting, and draft-only precision that are fastest on each GPU; DGX Spark runs Coding instead of Qual.

\noindent\textbf{LiteTree.} The \METHOD rows of Tables~\ref{tab:main}, \ref{tab:gb300}, and~\ref{tab:spark} build their trees with LiteTree (Sec.~\ref{sec:head}; top 20 candidates per position, top 8 for one-pass Qwen3.8), except the rows marked in those tables and the GPQA and LCB cells of Nemotron-3.5. A head is trained on the trees logged on one GPU and serves unchanged on the others, except for the FP8 Qwen3.8 cells of GB300. The hedge ($w{=}0.5$) runs for the two-pass rows of the Qwen targets and Gemma-4-31B on every GPU, for Gemma-4-26B on RTX, and for DiffusionGemma on RTX and GB300.

\noindent\textbf{Draft weights.} On RTX, the Nemotron-3.5 cells of Table~\ref{tab:main} load the merged drafter as a full second copy of the target (20.1~GB next to the 20.6~GB target) rather than as a copy of the adapted projections only.

\noindent\textbf{Baselines.} Every baseline runs in the setting that is fastest for it on each set and GPU: MTP with 3 to 9 draft steps, DFlash with blocks of 8, 12, or 16, and DSpark with draft lengths of 2 to 7. We also give each baseline the kernel and scheduler settings that are fastest for it and leave its algorithm unchanged: the attention backend of the target and of the drafter, the number of key splits of the attention over the cached keys, and the removal of host synchronizations from the block. Every baseline runs with SGLang's overlap scheduler, except the FP8 Qwen3.8 DFlash2 cells of GB300 on GPQA and LCB and a few DGX Spark cells where it changes the block time by under 2\%. DiffusionGemma's native decoder runs NVIDIA's NVFP4 release with canvases of 64 to 256 tokens and up to 48 denoising passes, at a temperature falling from 0.8 to 0.4.

\noindent The per-cell settings behind every table, on all three GPUs, are listed in a separate file released with our code.

\begin{table}[h]
\centering
\caption{LoRA adapters. Two-pass adapters of the targets of Table~\ref{tab:main} and the adapter of Inkling-2-Mini (Sec.~\ref{sec:looped}); the one-pass adapters are described in Sec.~\ref{sec:results}. Think-mix adapters see thinking-on rollouts for half of the prompts, the others thinking off only. Rank $r$ with $\alpha = 2r$; params: LoRA factors. $^\ast$EL loss (Eq.~\ref{eq:el}), block-shared draft routing, a checkpoint average over the last 16K steps, and 10\% public tool-calling and agent prompts disjoint from the 128K prompts. $^\dagger$Some cells of this target use a second adapter trained with the other thinking setting; the released configuration file lists them. $^\ddagger$EL loss (Eq.~\ref{eq:el}) and block-shared draft routing.}%
\label{tab:adapters}
\scriptsize
\setlength{\tabcolsep}{2.6pt}
\begin{tabular}{@{}llllrl@{}}
\toprule
Target & Adapter & Rank & LoRA on & Params & Steps \\
\midrule
Qwen3.8-27B & thinking off$^\dagger$ & 512 & $W_o$, GDN out & 369M & 50K \\
Qwen3.6-35B-A3B & block-shared & 512 & $W_{q,k,v,o}$, all GDN & 520M & 260K$^\ast$ \\
Gemma-4-31B & think-mix$^\dagger$ & 128 & $W_{q,k,v,o}$ & 360M & 30K \\
Gemma-4-26B-A4B & thinking off & 512 & $W_{q,k,v,o}$ & 368M & 10K \\
DiffusionGemma & think-mix$^\dagger$ & 128 & $W_{q,k,v,o}$ & 92M & 30K \\
Nemotron-3.5 & thinking off & 512 & $W_{q,k,v,o}$, Mamba & 293M & 70K \\
Inkling-2-Mini & think-mix & 768 & $W_{q,k,v,o,r}$, gate, sink & 512M & 60K$^\ddagger$ \\
\bottomrule
\end{tabular}
\end{table}

%% file: tables/tab_train_abl_v2.tex
\begin{table}[t]
\centering
\caption{Training ablations on Qwen3.5-9B, one change at a time: paired geometric-mean accepted length relative to the reference ($W_o$ and the GDN output projection at rank 128, TV + CE, verifier carry, think-mix data, greedy targets; 572 prompt cells per column). Bold: the 95\% interval excludes 1 and the value lies outside the reference seed band. $^\dagger$Full recipe: all attention and GDN projections at rank 512.}
\label{tab:train_abl}
\footnotesize
\setlength{\tabcolsep}{5pt}
\begin{tabular}{@{}lcc@{}}
\toprule
Change (Qwen3.5-9B) & thinking off & thinking on \\
\midrule
\multicolumn{3}{@{}l}{\textit{Objective (reference: TV + CE)}} \\
CE only & \textbf{0.95} & \textbf{0.94} \\
TV only & \textbf{0.94} & \textbf{0.95} \\
KL + CE (weights 1.0 / 4.0) & \textbf{0.97} & \textbf{0.96} \\
EL + CE & 1.00 & 1.00 \\
EL + CE, full recipe$^\dagger$ & \textbf{1.03} & \textbf{1.03} \\
loss also on the rejected tail & \textbf{0.71} & \textbf{0.73} \\
\midrule
\multicolumn{3}{@{}l}{\textit{Carry (reference: verifier top-8)}} \\
no carry (mask tokens) & \textbf{0.96} & \textbf{0.98} \\
the drafter's own distributions & \textbf{0.97} & \textbf{0.99} \\
\midrule
\multicolumn{3}{@{}l}{\textit{Data (reference: think-mix, greedy targets)}} \\
no reasoning traces & 0.99 & \textbf{0.96} \\
prompts $\le$ 1,024 tokens & 0.99 & 1.00 \\
temperature-1 verifier targets & \textbf{0.97} & \textbf{0.98} \\
\bottomrule
\end{tabular}
\end{table}

%% file: tables/tab_infer_abl_v2.tex
\begin{table}[tb]
\centering
\footnotesize
\setlength{\tabcolsep}{5pt}
\caption{Inference ablations on RTX, one change to the Table~\ref{tab:main} setting at a time (greedy; Qwen3.8: FP8 checkpoint): change of the accepted length (AL) on Coding and of the throughput on Coding / 16K, paired per prompt (base AL 9.84 for Qwen3.8, 5.45 for Nemotron-3.5). $^a$FP8 instead of NVFP4 draft copies (Qwen3.8), BF16 instead of FP8 draft attention (Nemotron-3.5). $^b$AL at 128K, throughput at 32K / 128K (Nemotron-3.5: none at 32K). Nemotron-3.5 at 16K: against the mean of four base runs.}
\label{tab:infer_abl}
\begin{tabular}{@{}lcccc@{}}
\toprule
& \multicolumn{2}{c}{Qwen3.8} & \multicolumn{2}{c}{Nemotron-3.5} \\
\cmidrule(lr){2-3}\cmidrule(l){4-5}
Change & AL & Throughput & AL & Throughput \\
\midrule
Chain instead of tree & $-$12\% & $-$12\% / $-$16\% & $-$4\% & $-$4\% / $-$7\% \\
Verify width 16 instead of 32 & $-$15\% & $-$9\% / $-$1\% & -- & -- \\
Draft copies at verifier precision$^a$ & +2\% & $-$11\% / $-$9\% & $-$1\% & $-$3\% / $-$7\% \\
No carry & $-$3\% & $-$4\% / $-$2\% & $-$2\% & $-$2\% / 0\% \\
Per-token draft routing (MoE) & -- & -- & +3\% & $-$15\% / $-$13\% \\
No sparse draft attention$^b$ & +7\% & $-$5\% / $-$15\% & +3\% & -- / $-$9\% \\
\bottomrule
\end{tabular}
\end{table}